\pdfoutput=1
\documentclass[twoside]{article}

\usepackage[preprint]{aistats2027}
\usepackage[round]{natbib}

\usepackage{amssymb}
\usepackage[utf8]{inputenc}
\usepackage{hyperref}
\usepackage{url}
\usepackage{booktabs}
\usepackage{array}
\usepackage{tabularx}
\usepackage{amsfonts}
\usepackage{nicefrac}
\usepackage{graphicx}
\usepackage{subcaption}
\usepackage{amsmath}
\usepackage{bm}
\usepackage{xcolor}
\usepackage{enumitem}
\newenvironment{proof}[1][Proof]{\paragraph{#1:}}{\hfill$\square$\par}

\newcommand{\R}{\mathbb{R}}

\newcommand{\Z}{\mathbb{Z}}

\newcommand{\Cov}{\mathrm{Cov}}       % covariance

\newcommand{\diag}{\operatorname{diag}}

\newcommand{\op}{\mathrm{op}}          % operator-norm subscript

\newcommand{\eps}{\varepsilon}

\newcommand{\Ds}{D^{s}}                       % symmetric part
\newcommand{\Pp}[1]{P^{\perp}_{#1}}           % tangential projection at #1
\newcommand{\Sph}{\mathcal{S}}                % the sphere
\newcommand{\PSph}{\mathcal{P}(\mathcal{S})}  % probability measures on the sphere
\newcommand{\Vf}{\mathcal{V}}                 % velocity field

\makeatletter
\def\@begintheorem#1#2{\trivlist\item[]{\bfseries #1\ #2}\ \itshape}
\def\@opargbegintheorem#1#2#3{\trivlist\item[]{\bfseries #1\ #2\ (#3)}\ \itshape}
\makeatother
\newtheorem{theorem}{Theorem}
\newtheorem{proposition}[theorem]{Proposition}
\newtheorem{lemma}[theorem]{Lemma}
\newtheorem{corollary}[theorem]{Corollary}
\newtheorem{definition}[theorem]{Definition}
\newtheorem{assumption}[theorem]{Assumption}

\newtheorem{observation}[theorem]{Observation}

\hypersetup{
pdftitle={From Rest to Rotation: Antisymmetric Attention Creates Rotating Steady States in Mean-Field Transformer Dynamics},
pdfauthor={Muyi Lin, William Chang},
pdfsubject={Mean-field self-attention dynamics},
pdfkeywords={self-attention, mean-field, gradient flow, asymptotic gradient flow, rotating steady states, non-reciprocal interactions},
}

\begin{document}

% Short running title (used only in the camera-ready / preprint versions).
\runningtitle{From Rest to Rotation: Rotating Steady States from Antisymmetric Attention}
\runningauthor{Muyi Lin, William Chang}

\twocolumn[

\aistatstitle{From Rest to Rotation: Antisymmetric Attention Creates\\ Rotating Steady States in Mean-Field Transformer Dynamics}

\aistatsauthor{ Muyi Lin \And William Chang }

\aistatsaddress{ Independent \And University of California, Los Angeles } ]

\begin{abstract}
Mean-field models of self-attention treat tokens as particles on a sphere that move under each other's influence. When the query--key interaction matrix is symmetric, this motion typically lowers an energy and the tokens come to rest, often in clusters. Trained interaction matrices, however, are far from symmetric, and we ask what the antisymmetric part does in unmasked self-attention. We show that the antisymmetric part leaves the energy unchanged at first order but changes the motion: it adds a rotation that no energy can produce, with any mobility, so resting states give way to rotating ones. When the value matrix pushes tokens apart, we describe these states explicitly: a rotating uniform distribution, and a metastable rotating ring that breaks up into a locally attracting rotating triangle of three clusters. When the value matrix pulls, or is matched to the interaction matrix, these rotating states do not form, and the tokens collapse into clusters or come to rest. In trained GPT-2 and BERT heads, the antisymmetric part accounts for about half of the instantaneous token velocity ($0.43$ under GPT-2's causal mask), and removing it from all heads of the full GPT-2 network raises the next-token loss by $1.7$ nats on average, seven times the effect of a random antisymmetric part of the same size. Most heads also pull and eventually collapse the tokens, which is why clustering theory still applies to them, while the few heads that only push keep their tokens moving.
\end{abstract}

% =====================================================================
\section{Introduction}\label{sec:intro}
% =====================================================================
At the heart of every transformer is self-attention, a mechanism that lets each element of a sequence dynamically attend to every other element and update itself accordingly. A growing body of work treats attention as a continuous-time dynamical system: one stacks many attention layers, takes the step size to zero, and asks what the token representations do over time. Each token is a point on a sphere, attention couples them, and normalization keeps them there, which turns the transformer into a flow on probability measures. This flow has been studied with tools from mean-field theory, optimal transport, and gradient flows \citep{geshkovski2023emergence, geshkovski2025mathematical, burger2025analysis}. A recurring conclusion is \emph{clustering}: tokens collapse onto a small number of points, a continuum analogue of the empirical observation that deep transformers homogenize their representations.

The sharpest of these results rely on a \emph{gradient-flow structure}. Here a head scores a pair of tokens by $x_i^\top Dx_j$, with \emph{interaction matrix} $D=W_QW_K^\top/\sqrt{d_h}$ built from its query and key weights (we reserve ``attention matrix'' for the softmax output). For isotropic interaction ($D=\beta\,\mathrm{Id}$) the token dynamics are the gradient flow of an interaction energy \citep{geshkovski2023emergence,geshkovski2025mathematical}, and \citet{burger2025analysis} extend this to a general symmetric $D$ when the value matrix is chosen as $V=\pm D$. The energy then decreases monotonically, dissipation controls the long-time behavior, and the system converges to a stationary configuration.

The symmetry assumption, however, does not hold in practice. In real transformers the query and key matrices are learned separately, so the interaction matrix is generically nonsymmetric; causal masking destroys any remaining reciprocity. Measurements on trained models confirm this \citep{saponati2025underlying}: in eleven trained models, from GPT-2 and BERT to Qwen3 and OLMo-2, the antisymmetric part of the median head is $0.87$--$0.98$ times the size of the symmetric part (Appendices~\ref{app:qk} and~\ref{app:modern}). In the nonsymmetric case the energy argument breaks down, and \citet{burger2025analysis} flag this case as natural and leave it as future work. The basic question is then: \emph{what happens to the token dynamics when the interaction matrix is nonsymmetric---does the system still cluster, and if not, what does it do instead?}

That asymmetric couplings remove the energy (Lyapunov) structure of a dynamical system, destabilize its fixed points and can replace them by persistent motion, while strongly attracting states survive, is classical for spin systems and Hopfield networks \citep{crisanti1987dynamics,singh1995fixed,chengxiang2000retrieval,hwang2019number}. We study what this mechanism does in mean-field self-attention, where the interaction is a deterministic bilinear form inside a softmax and the state is a distribution of tokens on a sphere.

We answer the question perturbatively, for the repulsive value matrix $V=-\mathrm{Id}$ and unmasked (encoder-style) attention, the setting of the mean-field theory we build on. Decomposing $D=\Ds+\eps A$ into its symmetric and antisymmetric parts, we find that the antisymmetric part does \emph{not} affect the energy at first order---it cancels by symmetry---but it \emph{does} affect the velocity field, through a rotation that cannot be the gradient of any energy. Instead of coming to rest, the tokens circulate. Two settings show this. For isotropic $\Ds$ the unperturbed flow is an exact gradient flow, and the antisymmetric part breaks it at every $\eps\neq0$: the energy minimizer spins. For a $\Ds$ with a preferred axis, the unperturbed flow rests on a continuous family of rings, and the antisymmetric part turns these static rings into rotating ones, which last for times of order $1/\eps^2$ before breaking into a rotating triangle. This is the mean-field analogue of milling in non-reciprocal swarming \citep{d2006self} and of chiral states in non-reciprocal phase transitions \citep{fruchart2021non}; what is new is its exact origin in self-attention and the stability of the states it creates.

Perturbation analysis isolates how antisymmetry enters the dynamics. Several results hold at every $\eps$ (Corollary~\ref{cor:any-eps}, Propositions~\ref{prop:kgon} and~\ref{prop:kstab}), and our simulations reach the asymmetry of trained heads. The other simplifications, and how we test beyond each, are listed in Table~\ref{tab:scope}.

\begin{table}[t]
\caption{Simplifications of the model, the results that use them, and the experiments that go beyond them.}\label{tab:scope}
\centering\footnotesize\setlength{\tabcolsep}{2.5pt}
\begin{tabular}{@{}>{\raggedright\arraybackslash}p{2.2cm}>{\raggedright\arraybackslash}p{1.75cm}>{\raggedright\arraybackslash}p{3.65cm}@{}}
\toprule
Simplification & Used in & Tested beyond it \\
\midrule
One head; no MLP, biases or positions & all theorems & full GPT-2 networks (Sec.~\ref{sec:value}, App.~\ref{app:fullnet}) \\
No causal mask & all theorems & masked single heads (App.~\ref{app:mask}); full GPT-2 \\
$V=-\mathrm{Id}$ & Thm.~\ref{thm:ghost}; Secs.~\ref{sec:limitcycles}--\ref{sec:global} & other $V$ (Sec.~\ref{sec:value}, App.~\ref{app:value-sims}); trained $V_h$ (App.~\ref{app:trained}) \\
$\Ds=\diag(0,0,\beta)$ on $S^2$ & ring, triangle & $S^4$ (App.~\ref{app:highdim}) \\
\bottomrule
\end{tabular}
\end{table}

\paragraph{Our contributions.}
\begin{itemize}[leftmargin=1.2em,itemsep=1pt,topsep=1pt]
  \item \textbf{The energy cannot detect the antisymmetric part.}
  Existing analyses explain clustering through an energy that the tokens lower until
  they come to rest. Writing $D=\Ds+\eps A$ with $A$ antisymmetric, we show that this
  energy is even in $\eps$: to first order it equals the energy of the symmetric part
  alone, and its minimizers do not move (Theorem~\ref{thm:energy-even},
  Proposition~\ref{prop:uniform}). An energy-based analysis therefore predicts no
  effect of the asymmetry.
  \item \textbf{The motion does detect it, and the energy picture breaks down.}
  We compute the first-order change in the token velocity explicitly: it is a
  covariance under the attention weights, and it rotates the tokens
  (Theorem~\ref{thm:ghost}). A rotation cannot come from lowering any energy, with
  any choice of mobility, so the dynamics are not even approximately a gradient
  flow: they are not an asymptotic gradient flow at order $\eps$, in any dimension
  for $\Ds=0$ and in the ring setting below (Theorem~\ref{thm:obstruction},
  Corollary~\ref{cor:ring-agf}), and for isotropic $\Ds$ they are not a
  gradient flow at any $\eps\neq0$ (Corollary~\ref{cor:any-eps}). The standard tool
  for proving that tokens converge thus does not apply in these settings.
  \item \textbf{The tokens keep moving instead of coming to rest.}
  We describe explicitly what replaces the resting states. For isotropic $\Ds$ the
  energy minimizer, the uniform distribution, spins
  (Proposition~\ref{prop:iso-rot}). When $\Ds$ prefers an axis, the resting set is
  a continuous family of rings, and the antisymmetric part sets the ring rotating at
  a rate proportional to $\eps$; the ring is metastable, holding its shape for times
  of order $1/\eps^2$ (Proposition~\ref{prop:drift}, Theorem~\ref{thm:limitcycle}).
  On the ring the flow reduces exactly to a repulsive, non-reciprocal
  Kuramoto-type phase model (Proposition~\ref{prop:phase-model}). The ring then
  breaks into three groups that rotate together as an equilateral triangle
  (Corollary~\ref{cor:m3-fastest}). We prove that this triangle is spectrally stable
  and locally attracting, while four or more groups are unstable, and give an explicit
  stability condition for unequal groups (Propositions~\ref{prop:kgon},
  \ref{prop:kstab}, \ref{prop:unequal} and~\ref{prop:local-attr}). That it attracts
  generic data is observed, not proved: all $860$ of our simulations end in three
  rotating groups, which form a tight triangle except where no split is stable
  (Observation~\ref{prop:triangle-selection}). Every predicted rate matches
  simulations of the full flow to within $0.5\%$ (Section~\ref{sec:experiments}).
  \item \textbf{Whether the rotation lasts depends on the value matrix.}
  The value matrix decides whether a token moves toward the tokens it attends to
  (pulling, the setting of the clustering literature) or away from them (pushing).
  Our results use the pushing choice $V=-\mathrm{Id}$, and we show that it is needed.
  With pulling, $V=+\mathrm{Id}$, the tokens collapse into one cluster and stop. With
  the matched choice $V=\pm D$ of \citet{burger2025analysis} the velocity stays a
  gradient, so a uniform ring cannot rotate (Proposition~\ref{prop:VD}), and with
  $V=-D$ the tokens come to rest. Pushing is needed only within the plane of the
  ring, but a single pulling direction out of that plane makes the tokens collapse
  (Section~\ref{sec:value}).
  \item \textbf{What this means for trained transformers.}
  In GPT-2 and BERT the antisymmetric part of each head is nearly as large as the
  symmetric part, and the same holds in seven recent models. Running the flow with
  each head's own weights shows that it is a large force: it accounts for about half
  of the instantaneous token motion, twice as much as a random antisymmetric part of
  the same size, also under GPT-2's causal mask. The full network relies on it:
  removing it from every head of GPT-2, with all MLPs and the mask kept, raises the
  next-token loss by $1.73$ nats on average, against $0.26$ for a random antisymmetric part, and
  removing it in the few heads our theory singles out costs more than in any whole
  layer. Nearly every head ($96\%$) also pulls in some direction, and almost all of
  these collapse the tokens with or without the antisymmetric part. This explains why
  clustering theory still describes trained heads even though their interaction
  matrices are far from symmetric. The $4\%$ of heads that only push keep the tokens
  moving, about nine times faster than with the antisymmetric part removed, as our
  rotating states predict; this sustained rotation needs two-way interaction and
  does not survive a causal mask (Section~\ref{sec:value}, Appendices~\ref{app:trained}--\ref{app:scratch}).
\end{itemize}

\paragraph{Related work.}
The interacting-particle view of transformers originates with \citet{geshkovski2023emergence, geshkovski2025mathematical} (overview: \citet{rigollet2026mean}), who establish clustering for the symmetric flow on the sphere; for a symmetric kernel, attention is a Wasserstein gradient flow \citep{sander2022sinkformers}, and \citet{castin2025unified} treat many variants, including masked and multi-head attention, as mean-field Vlasov equations. \citet{burger2025analysis} build the mean-field energy framework we start from, and \citet{bruna2017asymptotic} introduce the asymptotic gradient flow (AGF) structures in which our negative result is phrased. Symmetric dynamics can linger in multi-cluster states for very long times \citep{geshkovski2024dynamic, bruno2025emergence}; our rotating ring is a non-gradient long-lived state. Asymmetry has entered the theory in other ways. Causal masking makes the dynamics non-gradient, yet tokens still collapse to one cluster \citep{karagodin2024clustering}, so non-gradient structure alone does not prevent convergence. Rotary position embeddings remove the natural Lyapunov energy, with Bessel-type spectra on resonant rings \citep{ye2026self}. \citet{altafini2026multistability} classify equilibria for a symmetric value matrix and observe numerically that a complex principal eigenvalue of $V$ can lead to a limit cycle. \citet{tomihari2026recurrent} analyze recurrent self-attention through its Jacobian rather than an energy, and \citet{dovonon2024setting} show that the sign of the value spectrum decides between smoothing and sharpening.
The symmetric--antisymmetric split of $QK^\top$ is not new: \citet{saponati2025underlying} study how training objectives produce symmetric or directional structure, \citet{jamil2026routing} read the two parts as filtering and routing across pretrained heads, and \citet{cho2026balancing} take a Hopfield energy from the symmetric part and use the circulation from the antisymmetric part to trade fidelity for diversity in diffusion models. \citet{d2024self} write self-attention as the gradient of local energies, the identity behind our Proposition~\ref{prop:VD}. We instead follow the joint evolution of the token distribution under repeated self-attention, construct the rotating states the antisymmetric part creates, and prove their stability. On the ring the dynamics are a Kuramoto-type phase model, connecting to phase-lagged \citep{sakaguchi1986soluble,vukadinovic2025traveling} and frustrated sphere models \citep{ha2021constants}, to cluster states selected by higher harmonics \citep{okuda1993variety,hansel1993clustering,watanabe1994constants}, and to synchronization with the exponential kernel \citep{criscitiello2026synchronization}; Section~\ref{sec:limitcycles} explains what is specific to attention.

% =====================================================================
\section{Preliminaries}\label{sec:prelim}
% =====================================================================

\paragraph{Self-attention as a particle flow on the sphere.}
Let $\Sph = S^{n-1}\subset\R^n$ be the unit sphere and let $X = (X_1,\dots,X_N)$, $X_i\in\Sph$, denote $N$ tokens (unit vectors after layer normalization). Given an interaction matrix $D\in\R^{n\times n}$, the (single-head) attention weights are
\[
a_{ij}(X) \;=\; \frac{\exp(X_i\cdot D X_j)}{\sum_{k=1}^N \exp(X_i\cdot D X_k)}\,,
\]
and one normalized layer, in its time-continuous limit (stacking layers with shared parameters and sending the step size to zero), gives the projected flow
\begin{equation}\label{eq:particle-ode}
\dot X_i \;=\; \Pp{X_i}\!\Big(\sum_{j=1}^N a_{ij}(X)\, V X_j\Big),
\end{equation}
where $\Pp{x}(z) := z - (x\cdot z)\,x$ projects onto $T_x\Sph$ and $V$ is the value matrix. Writing $\mu^N_t = \tfrac1N\sum_i \delta_{X_i(t)}$ for the empirical measure, the mean-field limit is the continuity equation
\begin{equation}\label{eq:continuity}
\partial_t \mu_t + \operatorname{div}_{\Sph}\!\big(\Vf[\mu_t]\,\mu_t\big) = 0,
\end{equation}
with velocity field
\[
\Vf[\mu](x) \;=\; \Pp{x}\frac{\int_{\Sph} e^{x\cdot Dy}\,V y\,d\mu(y)}{\int_{\Sph} e^{x\cdot Dy}\,d\mu(y)}\,,
\]
on $\PSph$, the Borel probability measures on $\Sph$, endowed with the narrow topology.

\paragraph{Energy and gradient-flow structure.}
When $D$ is symmetric and $V = -D$, \citet{burger2025analysis} show \eqref{eq:continuity} is the gradient flow of the interaction energy
\begin{equation}\label{eq:energy}
\mathcal{E}_D(\mu) \;=\; \tfrac12 \int_{\Sph}\!\!\int_{\Sph} e^{x\cdot Dy}\, d\mu(x)\, d\mu(y)
\end{equation}
in the transport metric $W_{m,2}$ weighted by $m_\mu(x)=\int_\Sph e^{x\cdot Dy}\,d\mu(y)$: the velocity is $\Vf[\mu]=-m_\mu^{-1}\nabla_\Sph\tfrac{\delta\mathcal{E}_D}{\delta\mu}$, so the mobility, the factor multiplying the gradient, is $m_\mu^{-1}$. For $V=+D$ the sign is reversed: the flow ascends $\mathcal{E}_D$, i.e.\ descends $-\mathcal{E}_D$. Along the $V=-D$ flow
\begin{equation}\label{eq:dissipation}
\frac{d}{dt}\mathcal{E}_D(\mu_t) = -\!\iint e^{x\cdot Dy}\|\Vf[\mu_t](x)\|^2 d\mu_t(x)\,d\mu_t(y)\le0,
\end{equation}
with equality only at stationary points. In particular $\mathcal{E}_D$ is a Lyapunov function and every trajectory converges (narrowly, along subsequences) to a stationary measure. The same structure holds for isotropic interaction with the value matrix $V=-\mathrm{Id}$ used in this paper: for $D=\beta\,\mathrm{Id}$ with $\beta>0$, since $\Pp{x}\big(e^{\beta x\cdot y}y\big)=\beta^{-1}\nabla_{\Sph,x}\,e^{\beta x\cdot y}$, the field in \eqref{eq:continuity} is $\Vf[\mu]=-(\beta\,m_\mu)^{-1}\nabla_{\Sph}\tfrac{\delta\mathcal{E}_D}{\delta\mu}$, the gradient flow of $\mathcal{E}_D$ with mobility $(\beta m_\mu)^{-1}$ (the sign-reversed model of \citet{geshkovski2023emergence}). For an anisotropic symmetric $D$ this identity fails, and with $V=-\mathrm{Id}$ the flow is no longer a gradient flow of $\mathcal{E}_D$.

\paragraph{Stationary states.}
For symmetric $D$ and $V=\pm D$, a Dirac mass at $z$ is stationary iff $z$ is an eigenvector of $D$ (under $V=\pm\mathrm{Id}$, by contrast, every single Dirac mass is stationary, for every $D$); the uniform measure minimizes $\mathcal{E}_D$ iff $D=\lambda\,\mathrm{Id}$ with $\lambda\ge0$; and when $D\succeq0$ has a nontrivial kernel, the minimizers are exactly the measures supported on $\ker D\cap\Sph$ (\citealp[Lem.~4.5, Cor.~4.11 and Thm.~3.4]{burger2025analysis}).
The key structural point for us is \emph{degeneracy}: when $\Ds$ has a repeated eigenvalue or a continuous symmetry, its stationary configurations come in continuous families (group orbits). For $D=\diag(0,0,1)$ on $S^2$, every equatorial direction is an eigenvector, so the equator is a circle of Dirac-stationary points, and every measure on the equator minimizes $\mathcal{E}_D$.

% =====================================================================
\section{Main Results}\label{sec:main}
% =====================================================================

We track two objects as the antisymmetric part is switched on: the interaction energy, and the velocity field. The subsections up to Section~\ref{sec:value} hold for any symmetric part $\Ds$; Sections~\ref{sec:limitcycles}--\ref{sec:global} fix a $\Ds$ with a preferred axis, so that the tokens settle on a ring, and describe what the motion does instead of converging.

\subsection{Setup: the antisymmetric perturbation}
We decompose $D$ into its symmetric and antisymmetric parts,
\begin{equation}\label{eq:decomp}
\begin{gathered}
D = \Ds + \eps A,\qquad A^\top=-A,\\
\Ds := \tfrac12(D+D^\top),\qquad \eps A := \tfrac12(D-D^\top),
\end{gathered}
\end{equation}
where $\eps\ge 0$ measures the strength of the asymmetry, taken small. We write $K_\eps(x,y)=e^{x\cdot Dy}$, $K_0(x,y)=e^{x\cdot \Ds y}$, and
\[
a^0_\mu(x,y) \;:=\; \frac{K_0(x,y)}{\int_\Sph K_0(x,y')\,d\mu(y')}
\]
for the symmetric softmax weights, a probability density in $y$. We write $\langle f\rangle^{0}_{\mu,x} = \int_\Sph f(y)\,a^0_\mu(x,y)\,d\mu(y)$ for the corresponding average and $\Cov^0_{\mu,x}(f,g) = \langle fg\rangle^0 - \langle f\rangle^0\langle g\rangle^0$ for the covariance.

\begin{assumption}[Value matrix]\label{ass:value}
We take $V=-\mathrm{Id}$ in \eqref{eq:continuity}, the repulsive sign, under which the equator attracts and the poles repel (Lemma~\ref{lem:Ldot} and the \hyperref[calc:poles]{polar calculation}). This is the sign-reversed counterpart of the clustering flow of \citet{geshkovski2023emergence,geshkovski2025mathematical}, who take $V=+\mathrm{Id}$. For isotropic $\Ds=\beta\,\mathrm{Id}$ the unperturbed flow is then an exact gradient flow of $\mathcal{E}_0$ (Section~\ref{sec:prelim}); for an anisotropic $\Ds$, which we need to obtain a ring, it is not a gradient flow of $\mathcal{E}_0$, and whether it is the gradient flow of some other functional is open. There $\mathcal{E}_\eps$ serves only as a comparison functional, and we prove rest at $\eps=0$ directly, with a height function (Section~\ref{sec:limitcycles}).
\end{assumption}

\subsection{The energy is blind to antisymmetry at first order}

We first expand the interaction energy in the perturbation parameter. Symmetry under exchange of the two tokens makes the energy even in $\eps$.

\begin{theorem}[Energy is even in $\eps$]\label{thm:energy-even}
The energy admits the expansion
\[
\mathcal{E}_\eps(\mu) = \mathcal{E}_0(\mu) + \eps^2\,\mathcal{E}^{(2)}(\mu) + O(\eps^4),
\qquad
\mathcal{E}^{(1)}(\mu) \equiv 0,
\]
where $\mathcal{E}^{(2)}(\mu)=\tfrac14\iint e^{x\cdot \Ds y}(x\cdot Ay)^2\,d\mu\,d\mu$.
\end{theorem}

In fact $\mathcal{E}_{-\eps}=\mathcal{E}_\eps$, so every odd term vanishes: swapping $x\leftrightarrow y$ flips the sign of $x\cdot Ay$ and leaves $d\mu\,d\mu$ unchanged. The first variation is even as well, so the gradient flow of $\mathcal{E}_\eps$ carries no first-order motion (Appendices~\ref{app:energy} and~\ref{app:variation}). Moreover $\sup_\mu|\mathcal{E}_\eps-\mathcal{E}_0|\le C\eps^2$, so minimizers of $\mathcal{E}_\eps$ converge to those of $\mathcal{E}_0$ (Proposition~\ref{prop:uniform}), and at order $\eps^2$ the antisymmetric part raises the energy (Appendix~\ref{app:energy}). The energy therefore cannot account for the persistent motion of Section~\ref{sec:limitcycles}.

We next expand the velocity field in the same parameter. Unlike the energy, the velocity generally has a nonzero first-order correction.

\begin{theorem}[First-order velocity field]\label{thm:ghost}
Under Assumption~\ref{ass:value}, the mean-field velocity field expands as
\[
\Vf_\eps[\mu](x) = \Vf_0[\mu](x) + \eps\,\Vf_1[\mu](x) + O(\eps^2),
\]
where $\Vf_0$ is the symmetric attention field and
\begin{equation}\label{eq:V1}
\begin{aligned}
\Vf_1[\mu](x) &= -\Pp{x}\,\Cov^0_{\mu,x}\!\big(x^\top A y,\; y\big)\\
&= -\Pp{x}\Big(\langle (x^\top Ay)\,y\rangle^0_{\mu,x}\\
&\qquad\quad - \langle x^\top Ay\rangle^0_{\mu,x}\,\langle y\rangle^0_{\mu,x}\Big).
\end{aligned}
\end{equation}
\end{theorem}

So $\Vf_1$ is exactly the gap, at order $\eps$, between the true field and the gradient flow of $\mathcal{E}_\eps$: the first variation symmetrizes the kernel, so its $O(\eps)$ terms cancel, while the attention field uses $e^{x\cdot Dy}$ itself (Appendix~\ref{app:V1}).

\subsection{A non-gradient obstruction}
Whether the gradient structure survives is measured by \emph{asymptotic gradient flows} \citep{bruna2017asymptotic}.
\begin{definition}[Asymptotic gradient flow structure]\label{def:agf}
Let $\Vf_\eps[\mu]=\Vf_0[\mu]+\eps\Vf_1[\mu]+\cdots+\eps^k\Vf_k[\mu]+O(\eps^{k+1})$ be the velocity field of the continuity equation $\partial_t\mu+\operatorname{div}_\Sph(\Vf_\eps[\mu]\,\mu)=0$. The family is an \emph{asymptotic gradient flow at order $\eps^k$} if there exist an energy $E(\mu;\eps)$ and a mobility $M_\mu(x;\eps)$, either a positive scalar or a symmetric positive-definite map of $T_x\Sph$, with expansions $\tfrac{\delta E}{\delta\mu}(\mu;\eps)=\varphi_0+\eps\varphi_1+\dots+\eps^k\varphi_k+O(\eps^{k+1})$, $\varphi_i\in C^1(\Sph)$, and $M=M_0+\eps M_1+\dots+O(\eps^{k+1})$, $M_0$ continuous and uniformly positive definite, such that
\[
\Vf_\eps[\mu] \;=\; -M_\mu\,\nabla_\Sph \frac{\delta E}{\delta \mu}(\mu;\eps) + O(\eps^{k+1})\quad\text{for every }\mu.
\]
\end{definition}
This is the velocity form of the flux condition of \citet{bruna2017asymptotic} (flux $F=-\mu\Vf_\eps$, mobility $M=m/\mu$).

We now show that $\Vf_1$ cannot be the gradient of \emph{any} energy with \emph{any} mobility---not merely of $\mathcal{E}_\eps$---so, for the symmetric parts we study, the dynamics are not even an asymptotic gradient flow at order $\eps$.
\begin{theorem}[$\Vf_1$ is non-gradient; the dynamics are not an AGF at order $\eps$]\label{thm:obstruction}
Let $A\neq0$. There exist a symmetric part $\Ds$ and a measure $\mu$ at which $\Vf_1[\mu]$ is divergence-free on $\Sph$ and has nonzero circulation around a closed geodesic. Concretely, for $\Ds=0$ and $\mu=\sigma$ the uniform measure on $\Sph=S^{n-1}$,
\[
\Vf_1[\sigma](x) \;=\; \tfrac1n\,\Pp{x}(A x) \;=\; \tfrac1n\,Ax,
\]
the Killing (rotation) field generated by $A$, with circulation $2\pi\theta/n\neq0$ around the great circle in any plane that $A$ rotates at rate $\theta\neq0$ (on $S^2$: $Ax=\omega\times x$, the great circle $\perp\omega$, $\theta=|\omega|$). A gradient times a positive scalar or symmetric positive-definite mobility cannot point forward all along a closed curve, so for $\Ds=0$ there is no energy $E$ and mobility $M$ with $\Vf_\eps = -M\,\nabla\tfrac{\delta E}{\delta\mu} + O(\eps^2)$: the family $D=\eps A$ is not an asymptotic gradient flow at order $\eps$ (Definition~\ref{def:agf}), in any dimension, and likewise for $V=+\mathrm{Id}$. The same conclusion holds for every symmetric $\Ds$ that admits a witness, a measure $\mu$ and a closed curve along which $\Vf_0[\mu]=0$ and $\Vf_1[\mu]$ is a nonzero multiple of the tangent of one sign, such as $\Ds=\beta\,\mathrm{Id}$ (Corollary~\ref{cor:any-eps}) and $\Ds=\diag(0,0,\beta)$ (Corollary~\ref{cor:ring-agf}).
\end{theorem}
The proof is in Appendix~\ref{app:obstruction}. One witness suffices, because AGF structure requires a gradient at \emph{every} measure. For a general anisotropic $\Ds$, where $\Vf_0[\mu]$ need not vanish along any closed loop, the cross term $M_1\nabla\varphi_0$ need not vanish, and the argument does not apply as it stands.

What replaces the gradient flow is explicit in the isotropic case, where $\eps=0$ is an exact gradient flow whose energy minimizer is the uniform measure $\sigma$ \citep[Prop.~3.11]{burger2025analysis}.
\begin{proposition}[The isotropic minimizer rotates]\label{prop:iso-rot}
Let $D=\beta\,\mathrm{Id}+\eps A$ with $\beta>0$, $V=-\mathrm{Id}$, and write $\rho_n(r)=I_{n/2}(r)/I_{n/2-1}(r)$. For every $\eps$,
\[
\Vf_\eps[\sigma](x)=\eps\,\frac{\rho_n(r_\eps(x))}{r_\eps(x)}\,Ax,
\]
where $r_\eps(x)=\sqrt{\beta^2+\eps^2|Ax|^2}$.
This field is divergence-free, so $\sigma$ is a stationary measure of \eqref{eq:continuity} for every $\eps$, and for $\eps A\neq0$ it is nonzero. On $S^2$, $\rho_3(r)=\coth r-1/r$, and every point turns about $\omega$ at angular rate $\eps|\omega|\rho_3(\beta)/\beta+O(\eps^3)$.
\end{proposition}
A gradient flow cannot do this: by \eqref{eq:dissipation} its stationary measures have $\Vf=0$ on their support. Since the formula holds at every $\eps$, so does the obstruction:
\begin{corollary}[Not a gradient flow at any $\eps$]\label{cor:any-eps}
Let $D=\beta\,\mathrm{Id}+\eps A$ with $\beta>0$, $A\neq0$, and $V=-\mathrm{Id}$. For every $\eps\neq0$ there is no energy $E$ and mobility $M$ (positive scalar or symmetric positive-definite) with $\Vf_\eps[\mu]=-M_\mu\nabla_\Sph\tfrac{\delta E}{\delta\mu}$ for every $\mu$.
\end{corollary}
The circulation argument of Theorem~\ref{thm:obstruction} applies to $\Vf_\eps[\sigma]$ itself (Appendix~\ref{app:iso}). We prove that $\sigma$ is stationary, not that it attracts; numerically, tokens started at random settle near it and spin at its predicted rate (Table~\ref{tab:validation}).

\subsection{The role of the value matrix}\label{sec:value}
The value matrix decides what a token does with the average it attends to: $V=+\mathrm{Id}$ moves it toward that average (attraction, clustering), $V=-\mathrm{Id}$ moves it away (repulsion), and the choice $V=\pm D$ of \citet{burger2025analysis} makes the symmetric flow a gradient flow for every symmetric $D$. The three respond to the antisymmetric part very differently (Table~\ref{tab:value}).

\begin{proposition}[Matched value matrix: the velocity is a gradient]\label{prop:VD}
Let $D\in\R^{n\times n}$ be arbitrary, not necessarily symmetric, and write $m^D_\mu(x)=\int_\Sph e^{x\cdot Dy}\,d\mu(y)$. If $V=-D$, then for every $\mu\in\PSph$
\[
\Vf[\mu](x)=-\nabla_\Sph\log m^D_\mu(x),
\]
and if $V=+D$ the sign is reversed. Hence $\Vf[\mu]$ has zero circulation around every closed curve, for every $\mu$ and every $\eps$. In particular, for $\Ds=\diag(0,0,\beta)$ and $\omega=e_3$, the uniform measure on the equator is stationary with $\Vf\equiv0$ on its support for every $\eps$: under $V=\pm D$ the ring cannot rotate.
\end{proposition}
The proof is one line, $\nabla_{\Sph,x}e^{x\cdot Dy}=e^{x\cdot Dy}\,\Pp{x}(Dy)$ (Appendix~\ref{app:VD}); the same identity writes each token's update as the gradient of a local log-sum-exp energy in \citet{d2024self}.
Mass can still move as the potential moves: for $\Ds=\beta\,\mathrm{Id}$ and $V=+D$ a single cluster at $z$ travels with velocity $\eps Az$. The potential $\log m^D_\mu$ is not in general the first variation of a functional of $\mu$, since its $O(\eps)$ kernel $e^{x\cdot\Ds y}\,x\cdot Ay$ is antisymmetric, so Proposition~\ref{prop:VD} does not make $V=\pm D$ a gradient flow; whether it is an asymptotic gradient flow is a measure-level question that we leave open. Under $V=+\mathrm{Id}$ the obstruction of Theorem~\ref{thm:obstruction} holds with reversed rotation, but the tokens collapse to a single cluster, which is stationary for every $D$, so the antisymmetric part changes how they collapse but not where they end \citep{karagodin2024clustering}. Persistent rotation is thus specific to the repulsive sign.

\begin{table}[t]
\caption{What depends on the value matrix.}\label{tab:value}
\centering\footnotesize\setlength{\tabcolsep}{2.5pt}
\begin{tabular}{@{}>{\raggedright\arraybackslash}p{2.35cm}>{\raggedright\arraybackslash}p{1.6cm}>{\raggedright\arraybackslash}p{1.6cm}>{\raggedright\arraybackslash}p{2.05cm}@{}}
\toprule
 & $V=-\mathrm{Id}$ & $V=+\mathrm{Id}$ & $V=\pm D$ \\
\midrule
Energy even in $\eps$ (Thm.~\ref{thm:energy-even}) & yes & yes & yes \\
Circulation of $\Vf_1$ (Thm.~\ref{thm:obstruction}) & yes & reversed & none (Prop.~\ref{prop:VD}) \\
$\sigma$ rotates (Prop.~\ref{prop:iso-rot}) & yes & yes, unstable & no \\
Long-time state & rotating ring, then triangle & one cluster, at rest & at rest ($-D$); a cluster may drift ($+D$) \\
\bottomrule
\end{tabular}
\end{table}

In simulations of the ring setting (Appendix~\ref{app:value-sims}) only $V=-\mathrm{Id}$ keeps moving; under $V=+\mathrm{Id}$, $V=+D$ and $V=-D$ the tokens come to rest (residual spin ${\le}\,3\times10^{-4}$). The push is needed only within the plane in which the tokens settle: with $V=\diag(-1,-1,c)$ the ring rotates at the same rate for every $c$, but it is held in place only for $c\le0$, and any pull out of the plane ($c>0$) collapses the tokens (Appendix~\ref{app:value-sims}).
\paragraph{Trained heads.} In a trained head the value--output map $W_{V,h}W_{O,h}$ plays the role of $V$ \citep{elhage2021mathematical}. Running \eqref{eq:particle-ode} with the weights of all $288$ heads of GPT-2 and BERT, from real token states (Appendix~\ref{app:trained}), and testing the full network (Appendix~\ref{app:fullnet}), we draw four conclusions.
(i)~\emph{The antisymmetric part is a large, structured force.} It accounts for a median $0.47$--$0.50$ of each head's instantaneous token velocity, against $0.21$--$0.27$ for a random antisymmetric part of the same norm ($0.43$ against $0.29$ under GPT-2's causal mask).
(ii)~\emph{The value map decides the long run, as predicted.} $96\%$ of the heads pull in some direction and collapse the tokens with or without the antisymmetric part; the $4\%$ that only push keep the tokens moving, about nine times faster than with it removed. Under a causal mask the pulling heads still collapse, but the push-only heads slowly come to rest: sustained rotation needs the two-way interaction of unmasked attention (Appendix~\ref{app:mask}).
(iii)~\emph{The full network relies on it.} In GPT-2 with all heads, MLPs, biases, positions and the causal mask kept, removing the antisymmetric part of every head raises the next-token loss by $1.73$ nats on average over $10$ passages ($1.11$--$2.24$), against $0.26$ ($0.14$--$0.36$) for a random antisymmetric part of equal norm; in GPT-2 medium the averages are $2.30$ and $0.18$.
(iv)~\emph{The heads our theory singles out matter most.} Removing it only in GPT-2's $9$ push-only heads costs $0.073$ nats, more than in $9$ random other heads ($0.028$ on average over $5$ draws, at most $0.041$) and more than in any whole layer of $12$ heads.
Push-only heads may keep token representations distinct, in line with the negative heads of \citet{mcdougall2024copy}. The same picture holds in seven recent models, and training from scratch with a symmetric interaction matrix makes tokens cluster more and slightly raises the loss (Appendices~\ref{app:modern} and~\ref{app:scratch}).

\subsection{Rotating rings: drift, stability, and geometry}
\label{sec:limitcycles}

In the isotropic case the antisymmetric part only sets the uniform measure rotating. An anisotropic $\Ds$ confines the tokens to a ring, on which the rotation can bunch and buckle them. Here the $\eps=0$ flow is not known to be a gradient flow, so what follows is not the breaking of a gradient flow but of a degenerate manifold of equilibria into rotating relative equilibria: rest at $\eps=0$ is proved directly with a height function, and rotation at $\eps>0$ again excludes every gradient structure (Corollary~\ref{cor:ring-agf}). When $\Ds$ has a continuous symmetry, its resting set is a whole orbit $\mathcal{M}_0$ of stationary configurations with a free rotational phase: motion across the orbit is damped, motion along it is neutral, and $\eps\Vf_1$ acts exactly along it, turning static equilibria into rotating relative equilibria. Many perturbations of the symmetric ring are neutral at linear order. The height calculation and the finite-time estimate in Appendix~\ref{app:drift} describe their behavior.

\begin{figure*}[t]
    \centering
    \begin{minipage}[t]{0.28\textwidth}
        \centering
        \includegraphics[width=\textwidth]{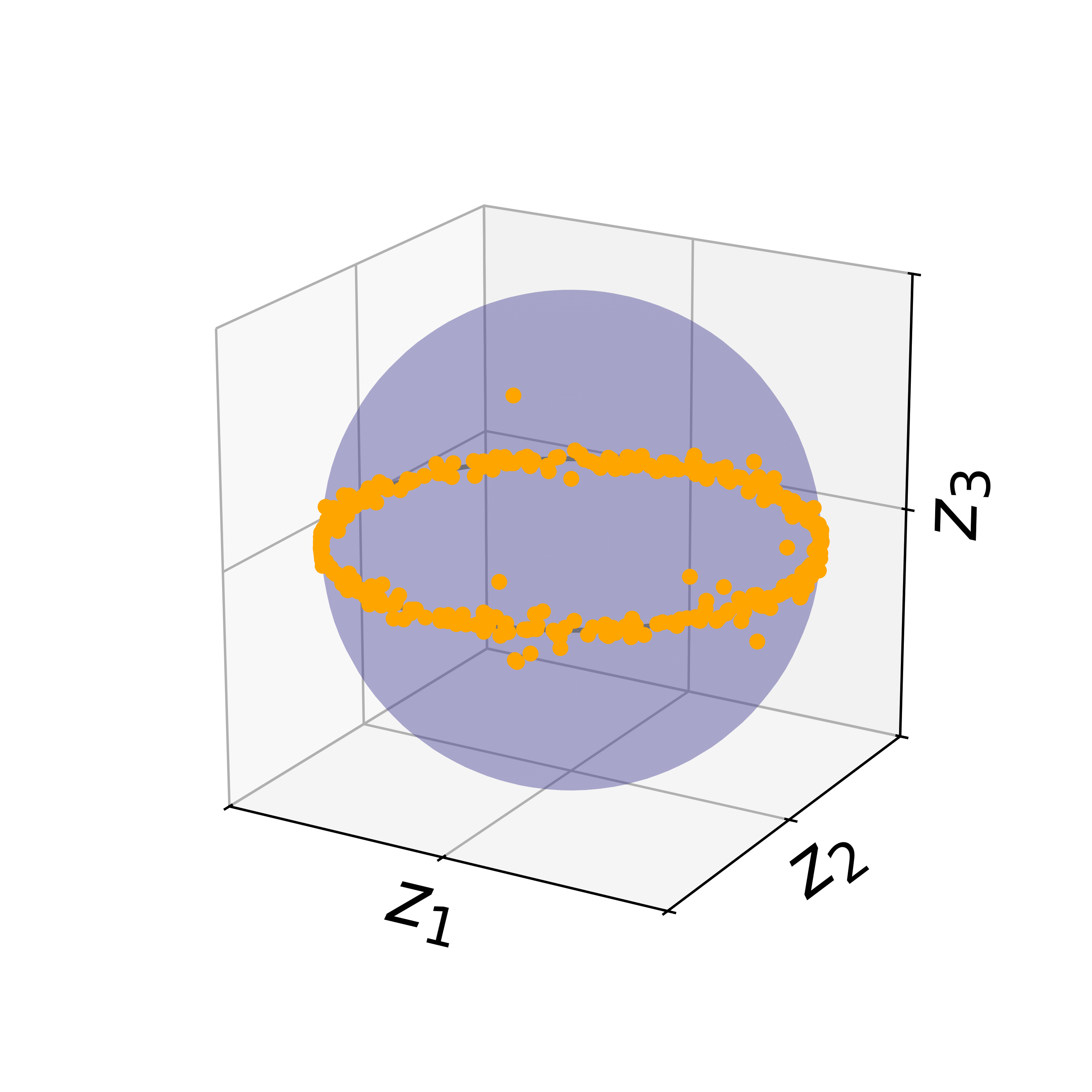}
        \subcaption{Symmetric, $\eps=0$: \emph{static} equatorial ring.}
        \label{fig:symmetric}
    \end{minipage}\hfill
    \begin{minipage}[t]{0.28\textwidth}
        \centering
        \includegraphics[width=\textwidth]{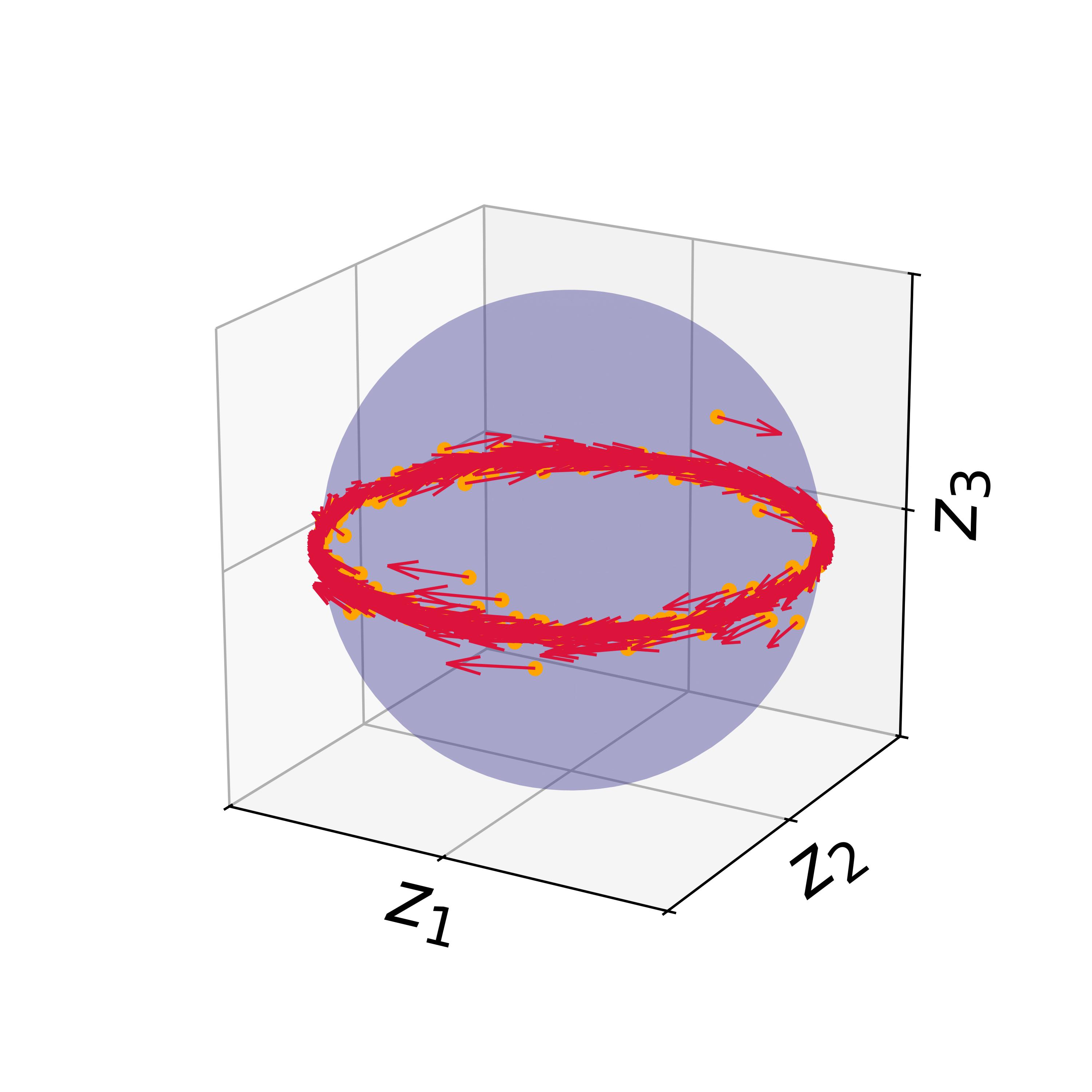}
        \subcaption{Sparse $A$ ($\omega=e_3$): \emph{rotating} equatorial ring.}
        \label{fig:sparse}
    \end{minipage}\hfill
    \begin{minipage}[t]{0.28\textwidth}
        \centering
        \includegraphics[width=\textwidth]{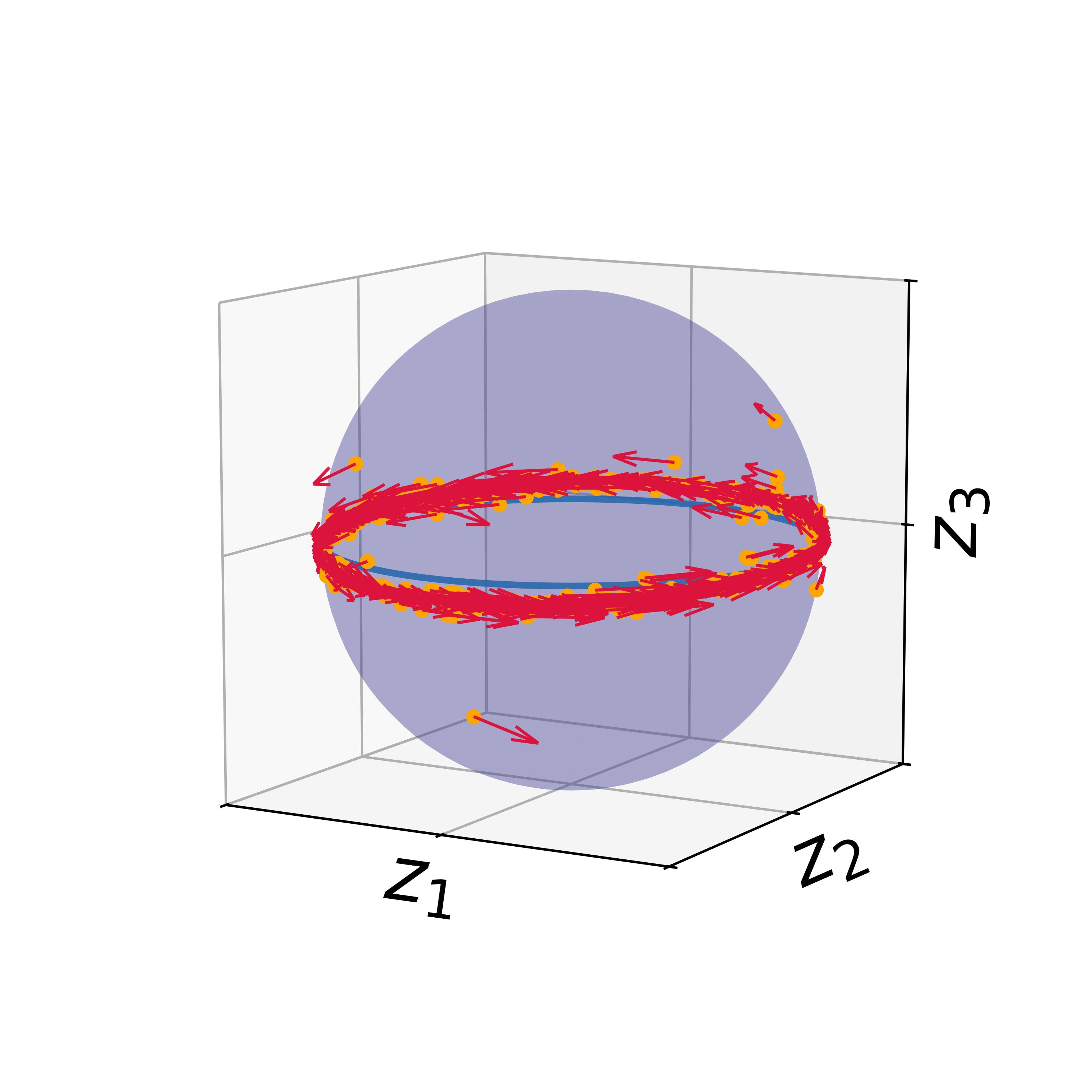}
        \subcaption{Skewed $A$ ($\omega$ on a $45^\circ$ diagonal): rotating ring slightly \emph{tilted}.}
        \label{fig:skewed}
    \end{minipage}
    \caption{The true self-attention flow on $S^2$ ($\Ds=\diag(0,0,1)$, $N=400$; arrows: tangential velocity). \textbf{(a)} $\eps=0$: the tokens settle on the equator and \emph{stop}. \textbf{(b)} Sparse $A$ ($\omega=e_3$): the \emph{same} ring, now \emph{circulating} at rate $O(\eps)$. \textbf{(c)} Skewed $A$: a flat ring tilted by $O(\eps)$ toward $\omega\times e_3$ (Corollary~\ref{cor:geometry}); blue: the $e_3$-equator, gray: the token plane.}
    \label{fig:limitcycles}
\end{figure*}

\begin{proposition}[Reduced drift along the symmetry orbit]\label{prop:drift}
Let $\Ds=\operatorname{diag}(0,0,\beta)$ with symmetry axis $e_3$, let $A$ be
antisymmetric with dual axis $\omega$ (i.e. $Ax=\omega\times x$), and let $\mathcal{M}_0$ be
the orbit of uniform equatorial rings, parametrized by the free phase $\theta$
(rotation about $e_3$). Under the flow with $D=\Ds+\eps A$ and $V=-\mathrm{Id}$,
the projection of $\eps \Vf_1$ onto the tangent of $\mathcal{M}_0$ is a constant drift
\[
\dot\theta=c\,\eps+O(\eps^2),
\qquad
c=\tfrac12\,(\omega\cdot e_3),
\]
and $\eps \Vf_1$ has no component normal to $\mathcal{M}_0$. Hence the drift is nonzero
exactly when the dual axis of $A$ is not orthogonal to the symmetry axis of $\Ds$;
for the aligned sparse matrix of Section~\ref{sec:experiments} ($\omega=e_3$) it is
$c=\tfrac12$.
\end{proposition}

Since the ring is at rest at $\eps=0$ and moves forward all the way around itself at order $\eps$, the circulation argument of Theorem~\ref{thm:obstruction} applies to it.
\begin{corollary}[The ring setting is not an AGF]\label{cor:ring-agf}
Let $\Ds=\diag(0,0,\beta)$ with $\beta>0$, let $A\neq0$ have dual axis $\omega$ with $\omega\cdot e_3\neq0$, and let $V=\pm\mathrm{Id}$. Then the family $D=\Ds+\eps A$ is not an asymptotic gradient flow at order $\eps$.
\end{corollary}
In words: a gradient flow always moves downhill, so it cannot travel forward all the way around a closed loop, since it would come back lower than it started; the antisymmetric part produces exactly such a loop (proof in Appendix~\ref{app:ring-agf}).

\begin{theorem}[The rotating ring is a metastable relative equilibrium]\label{thm:limitcycle}
Let $\Ds=\diag(0,0,\beta)$ with $\beta>0$, $V=-\mathrm{Id}$, and let $A$ have dual axis
$\omega$ with $\omega\cdot e_3\ne0$. At $\eps=0$ the equally spaced equatorial rings
with $N\ge3$ are stationary configurations. For small $\eps>0$:
\begin{enumerate}[leftmargin=2.2em,itemsep=1pt,topsep=2pt]
\item[(i)] The equally spaced ring rotates with angular velocity
$\dot\theta=\tfrac12\eps(\omega\cdot e_3)+O(\eps^2)$.
\item[(ii)] In the aligned case $\omega=e_3$, a sufficiently small rigid latitude
shift relaxes exponentially. For every $\tau>0$, there exist $c_\tau,C>0$ such
that a perturbation $Y(0)$ of size $|Y(0)|\le c_\tau\eps^2$ satisfies
\[
 |Y(t)|\le 2e^{C\tau}|Y(0)|,\qquad 0\le t\le\tau/\eps^2,
\]
where $Y(t)$ measures the deviation from the uniformly rotating ring in the
co-rotating frame.
\item[(iii)] At the level of measures, the uniform equatorial measure is
stationary and carries nonzero tangential probability flux.
\end{enumerate}
\end{theorem}

The proof is in Appendix~\ref{app:drift}. The quantitative bound in (ii) is for
the aligned finite-particle system. For tilted rings and nearby measures,
the appendix gives a leading-order description of the geometry and discusses
the limits of the height argument; a comparable nonlinear persistence estimate
is open. The bound does not imply asymptotic stability: in the mean-field
spectrum, the in-plane $m=3$ instability grows faster than the out-of-plane
$m=2$ instability for small $\kappa=\eps(\omega\cdot e_3)$. Its linear growth
time is $1/\mu_3\sim16/(3\kappa^2)$, giving the linear prediction
$\mu_3^{-1}\log(1/a_0)$ for the time for a growing mode of initial amplitude
$a_0$ to reach order one (Section~\ref{sec:beyond}).
The stationary measure in (iii) is the ring analogue of Proposition~\ref{prop:iso-rot} (Appendix~\ref{app:persistence}).

\begin{corollary}[Geometry of the rotating ring]\label{cor:geometry}
The supporting plane of the orbit is selected by $\Ds$: the orbit concentrates
near the great circle orthogonal to the relevant eigen-axis of $\Ds$, which is the
equator $\perp\omega$ when $A$ and $\Ds$ share an axis. When the axis of $A$ is
tilted relative to the eigenframe of $\Ds$, the ring, attracting for rigid latitude
shifts on time scales $t\ll1/\eps^2$, has normal $\nu_\eps=e_3+O(\eps)$. The tilt is
imprinted while the ring forms and then frozen, since every great circle is
invariant (Proposition~\ref{prop:planar-invariance}); numerically its direction is
$\omega\times e_3$ and its size depends on the initial data (\hyperref[rem:tilt]{tilt measurements} in Appendix~\ref{app:drift}).
\end{corollary}

Stability rests on the height function $L=\langle(e_3\cdot x)^2\rangle$, which the symmetric part contracts and the rotation conserves: a rigid latitude shift relaxes as $e^{-2t}$, but a zero-sum ripple only as $\dot L=-2\beta L^2$ (Lemma~\ref{lem:Ldot}), which lets the slow buckle of Section~\ref{sec:beyond} take hold.

On the ring itself the flow is a phase model of a familiar kind.
\begin{proposition}[The ring as a phase model]\label{prop:phase-model}
Let $V=-\mathrm{Id}$, $\Ds=\diag(0,0,\beta)$, let $A$ have dual axis $\omega$, and put $\kappa=\eps(\omega\cdot e_3)$. Tokens $X_i=(\cos\phi_i,\sin\phi_i,0)$ on the equator stay there for all time, and their phases obey exactly
\[
\dot\phi_i=\frac{\sum_je^{\kappa\sin\phi_{ij}}\sin\phi_{ij}}{\sum_je^{\kappa\sin\phi_{ij}}},\qquad \phi_{ij}=\phi_i-\phi_j ,
\]
a repulsive, non-reciprocal Kuramoto-type model with softmax weights.
\end{proposition}
Expanding, $e^{\kappa\sin\psi}\sin\psi=\sin\psi+\tfrac\kappa2-\tfrac\kappa2\cos2\psi+O(\kappa^2)$: the antisymmetric part adds a constant, the drift of Proposition~\ref{prop:drift}, and a second harmonic, rather than the first-harmonic phase lag of the Sakaguchi--Kuramoto model \citep{sakaguchi1986soluble,vukadinovic2025traveling}. That higher harmonics select the number of clusters is known for phase oscillators \citep{okuda1993variety,hansel1993clustering}; what is specific here is that self-attention produces this exact kernel, with the closed-form spectra and stability results below (proof in Appendix~\ref{app:phase-model}).

\subsection{Beyond the ring: instability and coarsening}\label{sec:beyond}
The rotating ring is not where the flow ends up. Expanding the linearization at the uniform rotating ring in azimuthal modes $e^{\mathrm{i}m\phi}$ gives closed-form spectra, independent of $\beta$ and driven by $\kappa=\eps\,(\omega\cdot e_3)$ (Propositions~\ref{prop:oop-spectrum} and~\ref{prop:inplane-spectrum}).

\begin{corollary}[The flat ring is transversally unstable for every $\eps\neq0$]
\label{cor:no-threshold}
The lowest unstable mode is $m=2$, with growth rate
\begin{equation}\label{eq:lam2}
\lambda_2(\eps)=\frac{I_2(\kappa)}{I_0(\kappa)}=\frac{\kappa^{2}}{8}+O(\kappa^{4}),
\qquad \kappa=\eps\,(\omega\cdot e_3).
\end{equation}
Hence $\lambda_2>0$ whenever $\eps\neq0$ and $\omega\cdot e_3\neq0$: there is no
critical $\eps_c>0$ below which the flat ring is transversally stable. The drift
(Proposition~\ref{prop:drift}) and this instability switch on together, both
scaled by the projection $\omega\cdot e_3$.
\end{corollary}
Since $1/\lambda_2\sim8/\kappa^2$, on shorter horizons the tokens rotate on a flat ring while a slow warp grows underneath; apparent thresholds in finite-time simulations are artefacts of the observation window (Appendix~\ref{app:buckle-window}).

\begin{corollary}[The fastest instability is in-plane with three-fold symmetry]\label{cor:m3-fastest}
Comparing the in-plane rate $\mu_3=\tfrac{3}{16}\kappa^2+O(\kappa^4)$ with the out-of-plane rate
$\lambda_2=\tfrac18\kappa^2+O(\kappa^4)$ of Corollary~\ref{cor:no-threshold},
$\mu_3/\lambda_2\to\tfrac32$ as $\kappa\to0$; in the mean-field limit even in-plane modes never grow
(Proposition~\ref{prop:inplane-spectrum}); at small odd $N$, such as $N=5$, aliasing can give them a real part of order $\kappa^2$. The dominant linear instability of
the rotating ring is thus the in-plane mode $m=3$: a generic perturbation
develops a three-fold density modulation fastest.
\end{corollary}
Measured growth rates match $\mu_3$ to $0.1\%$ and $\lambda_2$ to $0.04\%$ with a fourth-order integrator (Appendix~\ref{app:growth}).

\subsection{The observed long-time state: a rotating cluster state}\label{sec:global}

\begin{figure}[t]
    \centering
    \includegraphics[width=\linewidth]{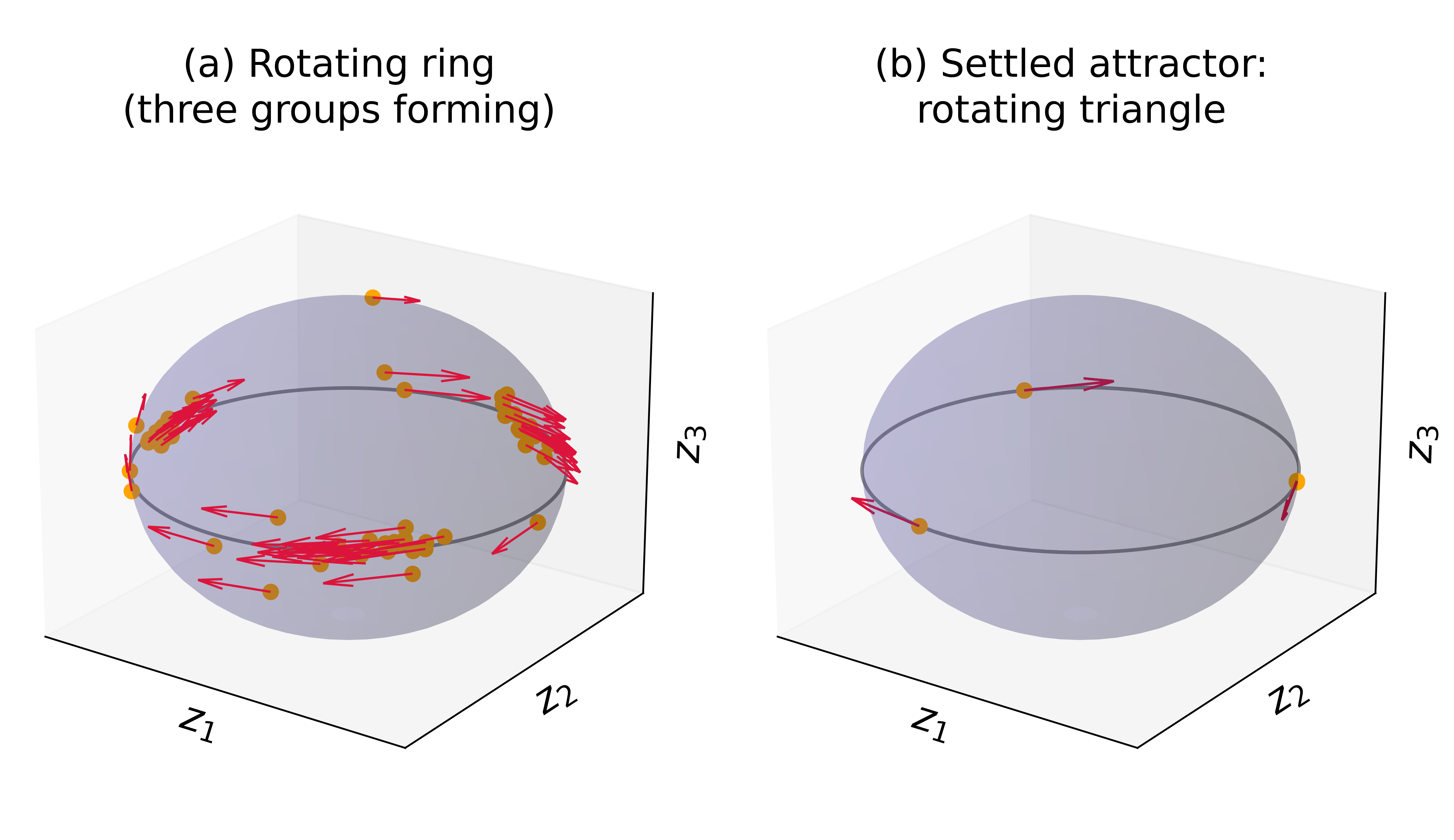}
    \caption{\textbf{The rotating ring coarsens into a rotating triangle} (true flow, $\Ds=\diag(0,0,1)$, sparse $A$, $\eps=0.6$, $N=60$, random start). \textbf{(a)} The ring has formed, and the $m=3$ instability (Corollary~\ref{cor:m3-fastest}) is bunching it into three groups. \textbf{(b)} Three equal clusters at the vertices of an equilateral triangle rotate rigidly about $e_3$ at rate $\Omega_3$ (Proposition~\ref{prop:kgon}).}
    \label{fig:triangle}
\end{figure}

\begin{proposition}[Rotating $k$-cluster relative equilibria]\label{prop:kgon}
Let $\Ds=\operatorname{diag}(0,0,\beta)$, $V=-\mathrm{Id}$, and let $A$ have dual
axis $\omega=e_3$. For every integer $k\ge2$ and every $N$ divisible by $k$, the configuration of $N$ tokens
partitioned into $k$ equal groups placed at the vertices of a regular $k$-gon
inscribed in the equatorial great circle,
\[
X^{(k)}_r=\big(\cos(\tfrac{2\pi r}{k}+\Omega_k t),\,
\sin(\tfrac{2\pi r}{k}+\Omega_k t),\,0\big),
\]
$r=0,\dots,k-1$, is an exact relative equilibrium of \eqref{eq:particle-ode}: it rotates rigidly
about $e_3$ at a single angular rate $\Omega_k$, preserving its shape. Explicitly,
with $\theta_r=2\pi r/k$,
\[
\Omega_k=-\frac{\sum_{r}e^{-\eps\sin\theta_r}\sin\theta_r}{\sum_{r}e^{-\eps\sin\theta_r}},
\]
so $\Omega_2=0$ (the antipodal pair is a \emph{static} equilibrium), while
$\Omega_k=\tfrac{\eps}{2}+O(\eps^3)$ for $k\ge3$, the drift rate of the ring
(Proposition~\ref{prop:drift}).
\end{proposition}
The proof is a symmetry argument (Appendix~\ref{app:kgon}).

\begin{proposition}[Linear stability of the cluster states]\label{prop:kstab}
In the setting of Proposition~\ref{prop:kgon}, let $\eps>0$, let $N$ be divisible by $k$, and linearize \eqref{eq:particle-ode} about the $k$-cluster state in the frame rotating at rate $\Omega_k$.
\begin{enumerate}[leftmargin=2.2em,itemsep=1pt,topsep=2pt]
\item[(i)] $k=3$: apart from the rotation phase (eigenvalue $0$) and a tilt of the plane of the triangle (eigenvalues $\pm\mathrm{i}\Omega_3$), every eigenvalue has negative real part, for every $\eps>0$ and every $N$. The triangle is thus spectrally stable: no eigenvalue has positive real part, and those on the imaginary axis come from the rotation phase and from tilting the plane, along which every great circle is invariant (Proposition~\ref{prop:planar-invariance}). All rates are explicit (Appendix~\ref{app:kstab}).
\item[(ii)] $k\ge4$: the out-of-plane mode with cluster heights $z_c\propto\cos(2\theta_c)$ grows at rate $\eps^2/8+O(\eps^4)$ ($\eps^2/4+O(\eps^4)$ for $k=4$), so the $k$-cluster state is linearly unstable for small $\eps>0$.
\item[(iii)] $k=2$: all eigenvalues except two equal to $-1$ are zero, so the antipodal pair is linearly neutral.
\end{enumerate}
\end{proposition}
The proof (Appendix~\ref{app:kstab}) diagonalizes the linearization by discrete Fourier transforms. Two further results go beyond equal clusters and beyond linear order (proofs in Appendix~\ref{app:unequal}).

\begin{proposition}[Unequal clusters]\label{prop:unequal}
In the setting of Proposition~\ref{prop:kgon}, let $k$ clusters with mass fractions $p_r$ sit at equatorial angles $\theta_r$ and rotate rigidly at rate $\Omega$, and write $\theta_{rs}=\theta_r-\theta_s$, $g_{rs}=e^{\kappa\sin\theta_{rs}}$, $Z_r=\sum_sp_sg_{rs}$ and $\kappa=\eps$.
\begin{enumerate}[leftmargin=2.2em,itemsep=1pt,topsep=2pt]
\item[(i)] Zero-sum displacements inside cluster $r$ are eigenvectors of the linearization in the rotating frame, with eigenvalues
\[
\begin{aligned}
c_r&=\textstyle\sum_sp_sg_{rs}\cos\theta_{rs}/Z_r,\\
\mu_r&=\textstyle\sum_sp_sg_{rs}\cos\theta_{rs}\,(1+\kappa\sin\theta_{rs}-\kappa\Omega)/Z_r
\end{aligned}
\]
out of and in the plane. The rotation phase ($0$) and the tilt ($\pm\mathrm{i}\Omega$) are eigenvalues for every split, and the other $2k-3$ are those of two explicit $k\times k$ matrices.
\item[(ii)] For $k=3$ and $p_r=\tfrac13+\delta_r$, with $r+1$ the next cluster in the direction of rotation,
\[
\begin{aligned}
c_r={}&-\tfrac{\kappa^2}{8}+\tfrac{3\sqrt3}{2}\,\kappa\,(\delta_{r+1}-\delta_{r-1})\\
&+O(\kappa^4+\kappa^2|\delta|+\kappa|\delta|^2),
\end{aligned}
\]
and $\mu_r=-\tfrac{3\kappa^2}{8}+\tfrac{9\sqrt3}{4}\kappa(\delta_{r+1}-\delta_{r-1})+\dots$, so there is $C>0$ such that, for small $\kappa$ and $|\delta|=O(\kappa)$, a split is stable if $\max_r(\delta_{r+1}-\delta_{r-1})<\kappa/(12\sqrt3)-C\kappa^2$ and unstable if $\max_r(\delta_{r+1}-\delta_{r-1})>\kappa/(12\sqrt3)+C\kappa^2$.
\end{enumerate}
\end{proposition}
The twist ($\kappa^2$) holds a cluster together, and an imbalance between its two neighbours ($\kappa\delta$) pulls it apart. For $N\not\equiv0\pmod 3$ the imbalance is at least $1/N$, so to leading order no split is stable for $\kappa\lesssim12\sqrt3/N$, which is why the clusters keep breaking up at $N=61$, $\eps=0.1$ (Appendix~\ref{app:sweep}). At the $\kappa$ of our simulations the higher-order terms shift the switch points, which (i) gives exactly (Appendix~\ref{app:unequal}).

\begin{proposition}[Local attraction of the triangle]\label{prop:local-attr}
In the setting of Proposition~\ref{prop:kgon} with $k=3$ and $\eps>0$, every solution that starts close enough to the rotating triangle converges exponentially, at rate close to $(\cosh(\tfrac{\sqrt3}{2}\eps)-1)/(1+2\cosh(\tfrac{\sqrt3}{2}\eps))\approx\eps^2/8$, to a periodic three-cluster state on a fixed great circle near the equator, possibly tilted.
\end{proposition}

\begin{observation}[Observed selection of the rotating triangle]\label{prop:triangle-selection}
Among the relative equilibria of Proposition~\ref{prop:kgon}, only $k=3$ is
observed to attract random initial data:
\begin{enumerate}[leftmargin=2.2em,itemsep=1pt,topsep=2pt]
\item[(i)] $k=2$, linearly neutral (Proposition~\ref{prop:kstab}(iii)), is unstable:
small perturbations carry it to a rotating state;
\item[(ii)] $k\ge4$, linearly unstable (Proposition~\ref{prop:kstab}(ii)), coarsen:
generic perturbations merge clusters until three remain;
\item[(iii)] the rotating equilateral triangle $k=3$ is the observed endpoint of
the flow from random initial data.
\end{enumerate}
The selection of $k=3$ is the nonlinear outcome of the ring's fastest-growing mode $m=3$
(Corollary~\ref{cor:m3-fastest}), whose three-fold symmetry the attractor inherits. Near the triangle, attraction is proved (Proposition~\ref{prop:local-attr}). That the triangle is reached from generic data is numerical: all $780$ runs of a sweep over $\eps$, $N$ (including $N$ not divisible by $3$), $\beta$ and random, cap, polar and near-ring starts, and all $80$ further long runs, ended in three dominant rotating clusters, often slightly unequal as Proposition~\ref{prop:unequal} allows; where no split is stable ($N=61$, $\eps=0.1$) the three groups persist but keep breaking up and re-forming (Appendix~\ref{app:sweep}). A global proof, and a description of the basin, remain open; Theorem~\ref{thm:obstruction} rules out the usual energy argument.
\end{observation}

% =====================================================================
\section{Numerical validation}\label{sec:experiments}
% =====================================================================
We integrate the \emph{true} flow \eqref{eq:particle-ode} (full exponential kernel, $V=-\mathrm{Id}$) for $N=48$--$1000$ tokens on $S^2$ ($N=400$ in Figures~\ref{fig:limitcycles} and~\ref{fig:persistence}) by projected Euler (step $0.02$--$0.1$, fixed seeds; every setting is listed in Appendix~\ref{app:settings}), with $\Ds=\diag(0,0,1)$ unless stated and
\[
A_{\mathrm{sparse}}=\begin{pmatrix}0&-1&0\\1&0&0\\0&0&0\end{pmatrix},\;
A_{\mathrm{skewed}}=\begin{pmatrix}0&-3&0\\3&0&-3\\0&3&0\end{pmatrix},
\]
with dual axes $\omega=e_3$ and $\omega=(3,0,3)$. The runs at $\eps=0.6$ and $1.0$ have the asymmetry ratio $r=\|\eps A\|_F/\|\Ds\|_F\approx0.85$ and $1.41$ that we measure on trained heads (median $0.87$--$0.98$, Appendix~\ref{app:qk}). Table~\ref{tab:validation} compares each closed-form prediction with the simulations.

\begin{table}[t]
\caption{Predictions versus simulations of the true flow ($\Ds=\diag(0,0,1)$, sparse $A$, unless stated).}\label{tab:validation}
\centering\footnotesize\setlength{\tabcolsep}{3pt}
\begin{tabular}{@{}llll@{}}
\toprule
Quantity & $\eps$ & Predicted & Measured \\
\midrule
Ring drift (Prop.~\ref{prop:drift}) & $0.05$ & $0.0250$ & $0.0249$ \\
 & $0.1$ & $0.0500$ & $0.0498$ \\
Isotropic spin (Prop.~\ref{prop:iso-rot}) & $0.05$ & $0.01565$ & $0.01565$ \\
 & $0.1$ & $0.03129$ & $0.03129$ \\
$\lambda_2$ (Cor.~\ref{cor:no-threshold}) & $0.3$ & $0.01108$ & $0.01108^{a}$ \\
$\mu_3$ (Cor.~\ref{cor:m3-fastest}) & $0.3$ & $0.01641$ & $0.01640$ \\
$\Omega_3$ (Prop.~\ref{prop:kgon}) & $0.6$ & $0.2872$ & $0.2872$ \\
Cluster spectra (Prop.~\ref{prop:kstab}) & ${\le}1$ & exact & ${\pm}10^{-8}$ \\
Ripple $1/L$ slope (Lem.~\ref{lem:Ldot}) & $0$ & $2\beta$ & $2.00\beta$ \\
\bottomrule
\end{tabular}

\smallskip
{\footnotesize $^{a}$With RK4 at $dt=0.05$; forward Euler at the same step reads $5\%$ low (Appendix~\ref{app:growth}).}
\end{table}

At $\eps=0$ the tokens settle on a static ring (Figure~\ref{fig:symmetric}); for $\eps>0$ they circulate on it (Figure~\ref{fig:sparse}), and their kinetic energy plateaus at $O(\eps^2)$ instead of decaying (Appendix~\ref{app:persistence}). The skewed $A$ tilts the ring by $4$--$5^\circ$ at $\eps=0.04$, toward $\omega\times e_3$ in every run (Figure~\ref{fig:skewed}); at larger $\eps$ the ring coarsens into the triangle (Figure~\ref{fig:triangle}). On $S^4$ the ring and the triangle spin at the predicted rates to within $0.5\%$ (Appendix~\ref{app:highdim}).

% =====================================================================
\section{Conclusion}\label{sec:conclusion}
% =====================================================================
The antisymmetric part of the interaction matrix is invisible to the energy at first order but adds a rotation to the velocity, so, for the symmetric parts we study, the dynamics are not even an asymptotic gradient flow, and resting states become rotating ones: a rotating uniform measure, a metastable rotating ring, and finally a locally attracting rotating triangle. This is the classical effect of asymmetric couplings \citep{crisanti1987dynamics}, made explicit for mean-field self-attention. The motion persists only for a repulsive value matrix and unmasked attention. For machine learning, this explains why clustering theory describes trained heads even though their interaction matrices are far from symmetric: a single pulling direction of the value map makes the tokens collapse anyway, and almost every trained head has one. Where a head only pushes, the antisymmetric part keeps the tokens apart and moving, as our rotating states describe.

\paragraph{Limitations.} Not proved are the global form of the latitude stability, a quantitative mean-field persistence, that the rotating triangle attracts generic data (we prove only local attraction), and whether the $\eps=0$ flow of the ring setting is the gradient flow of some functional. The theory is for a single unmasked head without MLPs, biases or positions. The rotating states require a value map with no pulling direction, which only $4$--$10\%$ of the trained heads we examined have, and their sustained rotation does not survive a causal mask (Appendix~\ref{app:mask}). The full-network experiments show that GPT-2 relies on the antisymmetric part, not that it rotates its tokens. The ring-and-triangle picture is proved on $S^2$; simulations on $S^4$ show the same states and rates (Appendix~\ref{app:highdim}), but a theory for $n>3$ and for unstructured trained $\Ds$ is open. The energy results and the obstruction hold in every dimension.

\paragraph{Future directions.} The most pressing item is a global proof that the rotating triangle attracts generic initial data, for which an amplitude equation for the $m=3$ mode of the ring is a natural route. Others are whether $V=\pm D$ is an asymptotic gradient flow for nonsymmetric $D$, layers that mix pulling and pushing heads, multi-head and time-dependent $D$, and a quantitative link to active matter \citep{d2006self,fruchart2021non}.

% Acknowledgements appear only in the camera-ready version (anonymity):
% \acknowledgments{...}

\bibliography{references}
\bibliographystyle{abbrvnat}

\clearpage
\appendix
\thispagestyle{empty}

% Supplementary material: single-column format, as required.
\onecolumn
\aistatstitle{From Rest to Rotation: Antisymmetric Attention Creates\\
Rotating Steady States in Mean-Field Transformer Dynamics:\\
Supplementary Materials}

\section{Proofs}
% =====================================================================

\subsection{The energy is even in \texorpdfstring{$\eps$}{epsilon}, and the second-order cost}\label{app:energy}
\begin{proof}[Proof of Theorem~\ref{thm:energy-even}]
To see where antisymmetry first enters the energy, pair each interaction $(x,y)$ with its reverse $(y,x)$. Their symmetric scores agree and their antisymmetric scores have opposite signs.
Write $s=x\cdot\Ds y$, $g=x\cdot Ay$, and $F(x,y)=e^s g$. Exchanging the two points gives
\begin{equation}\label{eq:F-antisym}
F(y,x)=-F(x,y).
\end{equation}
The product measure is unchanged by this exchange, so the coefficient of the linear term is
\begin{equation}\label{eq:E1-zero}
\mathcal E^{(1)}(\mu)=\tfrac12\iint F(x,y)\,d\mu(x)\,d\mu(y)=0.
\end{equation}
Pairing the full kernels gives the exact identity
\begin{equation}\label{eq:E-even}
\mathcal E_\eps(\mu)
=\tfrac12\iint e^s\cosh(\eps g)\,d\mu(x)\,d\mu(y)
=\mathcal E_{-\eps}(\mu).
\end{equation}
Since $|g|\le\|A\|_{\op}$ on the sphere, the Taylor remainder for $\cosh(\eps g)$ is uniform in $x,y$ near $\eps=0$. Thus
\[
\mathcal E_\eps(\mu)=\mathcal E_0(\mu)
+\frac{\eps^2}{4}\iint e^s g^2\,d\mu(x)\,d\mu(y)+O(\eps^4),
\]
as claimed.

\emph{The second-order cost.}
The coefficient $\mathcal E^{(2)}(\mu)$ is a weighted square with a strictly positive weight.
It is therefore nonnegative, and it vanishes exactly when $x\cdot Ay=0$ for
$\mu\otimes\mu$-almost every $(x,y)$. To compute its value at the uniform measure
$\sigma$ when $\Ds=0$, use $\int yy^\top\,d\sigma(y)=I/n$ and then average over $x$:
\[
\iint (x^\top Ay)^2\,d\sigma(x)\,d\sigma(y)
=\frac1n\int x^\top AA^\top x\,d\sigma(x)
=\frac{\operatorname{tr}(AA^\top)}{n^2}.
\]
Hence $\mathcal E^{(2)}(\sigma)=\|A\|_F^2/(4n^2)$.
The first term of the energy that detects antisymmetry is thus a nonnegative
quadratic correction.
\end{proof}

\subsection{Uniform convergence of the energy}\label{app:uniform}
\begin{proposition}[Uniform convergence and stability of minimizers]\label{prop:uniform}
There is $C<\infty$ (depending only on $\Ds,A$) such that $\sup_{\mu\in\PSph}|\mathcal{E}_\eps(\mu)-\mathcal{E}_0(\mu)|\le C\eps^2$ for $\eps$ near $0$ (symmetrizing in $x\leftrightarrow y$ gives $\mathcal{E}_\eps-\mathcal{E}_0=\tfrac12\iint e^{x\cdot\Ds y}\big(\cosh(\eps\,x\cdot Ay)-1\big)\,d\mu\,d\mu$). Consequently $\mathcal{E}_\eps\to\mathcal{E}_0$ uniformly, hence $\mathcal{E}_\eps\xrightarrow{\Gamma}\mathcal{E}_0$ on $(\PSph,\rightharpoonup)$, and every narrow limit of minimizers of $\mathcal{E}_\eps$ minimizes $\mathcal{E}_0$.
\end{proposition}

\begin{proof}
To pass from energies to minimizers, we need one error bound that works for every measure. Pairing the kernel with its transpose gives the bound, which we can then use in the minimizing inequality.
By definition,
\[
\mathcal{E}_\eps(\mu)
=
\frac12
\iint_{\Sph\times\Sph}
e^{x\cdot(\Ds+\eps A)y}\,d\mu(x)\,d\mu(y),
\qquad
\mathcal{E}_0(\mu)
=
\frac12
\iint_{\Sph\times\Sph}
e^{x\cdot\Ds y}\,d\mu(x)\,d\mu(y).
\]
Since $x,y\in\Sph$, we have the uniform bounds
\[
|x\cdot \Ds y|\le \|\Ds\|_{\op},
\qquad
|x\cdot Ay|\le \|A\|_{\op}.
\]
Swapping $x\leftrightarrow y$ maps $e^{x\cdot\Ds y}e^{\eps x\cdot Ay}$ to
$e^{x\cdot\Ds y}e^{-\eps x\cdot Ay}$, because $\Ds$ is symmetric and $A$ is
antisymmetric, while $d\mu\,d\mu$ is unchanged. Averaging the two expressions,
\[
\mathcal{E}_\eps(\mu)-\mathcal{E}_0(\mu)
=
\frac12
\iint
e^{x\cdot\Ds y}
\big(\cosh(\eps\,x\cdot Ay)-1\big)
\,d\mu(x)\,d\mu(y).
\]
Comparing Taylor series term by term gives
\[
0\le\cosh t-1\le \tfrac{t^2}{2}\cosh t ,
\]
so
\[
0\le
\mathcal{E}_\eps(\mu)-\mathcal{E}_0(\mu)
\le
\frac14\,
e^{\|\Ds\|_{\op}}
\cosh\!\big(\eps\|A\|_{\op}\big)\,
\|A\|_{\op}^2\,\eps^2 .
\]
The right-hand side is independent of $\mu$, so for $|\eps|\le\eps_0$
\[
\sup_{\mu\in\PSph}
\left|\mathcal{E}_\eps(\mu)-\mathcal{E}_0(\mu)\right|
\le
C\eps^2,
\qquad
C=\tfrac14\,e^{\|\Ds\|_{\op}}\cosh(\eps_0\|A\|_{\op})\,\|A\|_{\op}^2,
\]
where $C$ depends only on $\Ds$ and $A$. Hence
\[
\mathcal{E}_\eps\to \mathcal{E}_0
\]
uniformly on $\PSph$.

We next show that this uniform convergence implies
\[
\mathcal{E}_\eps \xrightarrow{\Gamma} \mathcal{E}_0
\qquad
\text{on }(\PSph,\rightharpoonup).
\]
First, $\mathcal{E}_0$ is narrowly continuous: its kernel
\[
(x,y)\mapsto e^{x\cdot\Ds y}
\]
is continuous and bounded on the compact space $\Sph\times\Sph$. Hence, if
$\mu_k\rightharpoonup\mu$, then
\[
\mu_k\otimes\mu_k\rightharpoonup \mu\otimes\mu
\]
and therefore
\[
\mathcal{E}_0(\mu_k)\to \mathcal{E}_0(\mu).
\]

Let now $\eps_k\to 0$ and $\mu_k\rightharpoonup\mu$. By the uniform estimate,
\[
\mathcal{E}_{\eps_k}(\mu_k)
=
\mathcal{E}_0(\mu_k)+o(1),
\]
where the error is uniform in $\mu_k$. Passing to the limit gives the liminf
inequality
\[
\liminf_{k\to\infty}\mathcal{E}_{\eps_k}(\mu_k)
\ge
\mathcal{E}_0(\mu).
\]
For the recovery sequence, simply take the constant sequence $\mu_k=\mu$.
Then again by uniform convergence,
\[
\mathcal{E}_{\eps_k}(\mu)
\to
\mathcal{E}_0(\mu).
\]
Thus $\mathcal{E}_\eps\xrightarrow{\Gamma}\mathcal{E}_0$ with respect to
narrow convergence.

Finally, let $\eps_k\to 0$ and let $\mu_k$ be a minimizer of
$\mathcal{E}_{\eps_k}$. Suppose that, along a subsequence,
\[
\mu_k\rightharpoonup \mu_*.
\]
We show that $\mu_*$ minimizes $\mathcal{E}_0$. Fix any $\nu\in\PSph$. Since
$\mu_k$ minimizes $\mathcal{E}_{\eps_k}$,
\[
\mathcal{E}_{\eps_k}(\mu_k)
\le
\mathcal{E}_{\eps_k}(\nu).
\]
Let
\[
\omega_k:=
\sup_{\mu\in\PSph}
\left|\mathcal{E}_{\eps_k}(\mu)-\mathcal{E}_0(\mu)\right|.
\]
Then $\omega_k\to 0$, and the previous inequality implies
\[
\mathcal{E}_0(\mu_k)
\le
\mathcal{E}_{\eps_k}(\mu_k)+\omega_k
\le
\mathcal{E}_{\eps_k}(\nu)+\omega_k
\le
\mathcal{E}_0(\nu)+2\omega_k.
\]
Passing to the limit and using the narrow continuity of $\mathcal{E}_0$ gives
\[
\mathcal{E}_0(\mu_*)
\le
\mathcal{E}_0(\nu).
\]
Since $\nu\in\PSph$ was arbitrary, $\mu_*$ is a minimizer of
$\mathcal{E}_0$.
\end{proof}

\subsection{The first variation of the energy is even in \texorpdfstring{$\eps$}{epsilon}}\label{app:variation}

\begin{proof}
To carry the energy symmetry over to its first variation, differentiate the symmetry identity along a curve of measures.
By Theorem~\ref{thm:energy-even} we have the evenness identity
$\mathcal{E}_{-\eps}(\mu)=\mathcal{E}_\eps(\mu)$ for every $\mu\in\PSph$,
that is \eqref{eq:E-even}. Let $\mu_t$ be any admissible variation of $\mu$,
for instance one generated by a Lipschitz tangent vector field through the
continuity equation \eqref{eq:continuity}. The same identity then holds along
the whole curve,
\[
\mathcal{E}_{-\eps}(\mu_t)=\mathcal{E}_\eps(\mu_t)
\qquad\text{for all } t.
\]
Differentiating with respect to $t$ at $t=0$ gives
\begin{equation}\label{eq:dE-even}
\mathrm{d}\mathcal{E}_{-\eps}(\mu;\cdot)=\mathrm{d}\mathcal{E}_{\eps}(\mu;\cdot),
\end{equation}
so the first variation is even in $\eps$; in particular its coefficient of
order $\eps$ vanishes.
\end{proof}

\subsection{The first-order velocity field}\label{app:V1}

\begin{proof}
We want the change in token velocity caused by a small change in the interaction scores. Expanding both the weighted sum of token positions and its softmax denominator gives the covariance in the first-order term.
Under Assumption~\ref{ass:value}, the value matrix is $V=-\mathrm{Id}$.
Therefore the mean-field velocity field is
\[
\Vf_\eps[\mu](x)
=
-\Pp{x}
\frac{\int_\Sph K_\eps(x,y)y\,d\mu(y)}
{\int_\Sph K_\eps(x,y)\,d\mu(y)},
\qquad
K_\eps(x,y)=e^{x\cdot(\Ds+\eps A)y}.
\]
Fix $x\in\Sph$ and write
\[
g(x,y):=x^\top Ay.
\]
Then
\[
K_\eps(x,y)
=
K_0(x,y)e^{\eps g(x,y)}.
\]
Since $\Sph$ is compact, $g$ is uniformly bounded on
$\Sph\times\Sph$. Hence, for $|\eps|$ small,
\[
e^{\eps g(x,y)}
=
1+\eps g(x,y)+O(\eps^2),
\]
with an error uniform in $x,y\in\Sph$.

Define the numerator and denominator
\[
N_\eps(x):=\int_\Sph K_\eps(x,y)y\,d\mu(y),
\qquad
Z_\eps(x):=\int_\Sph K_\eps(x,y)\,d\mu(y).
\]
Using the expansion of $K_\eps$, we obtain
\[
N_\eps(x)
=
N_0(x)+\eps N_1(x)+O(\eps^2),
\qquad
Z_\eps(x)
=
Z_0(x)+\eps Z_1(x)+O(\eps^2),
\]
where
\[
N_0(x)=\int_\Sph K_0(x,y)y\,d\mu(y),
\qquad
N_1(x)=\int_\Sph K_0(x,y)g(x,y)y\,d\mu(y),
\]
and
\[
Z_0(x)=\int_\Sph K_0(x,y)\,d\mu(y),
\qquad
Z_1(x)=\int_\Sph K_0(x,y)g(x,y)\,d\mu(y).
\]
Since $K_0>0$ and $\mu$ is a probability measure, $Z_0(x)>0$ for every
$x\in\Sph$. Therefore the quotient may be expanded by the quotient rule:
\begin{equation}\label{eq:quotient}
\frac{N_\eps(x)}{Z_\eps(x)}
=
\frac{N_0(x)}{Z_0(x)}
+
\eps
\left(
\frac{N_1(x)}{Z_0(x)}
-
\frac{N_0(x)Z_1(x)}{Z_0(x)^2}
\right)
+
O(\eps^2).
\end{equation}
The mean-subtraction in \eqref{eq:quotient} is exactly the effect of the
softmax denominator $Z_\eps$: differentiating the numerator alone would give
only $\langle g\,y\rangle^0_{\mu,x}$, and the $-N_0Z_1/Z_0^2$ term supplies the
subtracted mean that turns it into a covariance.
By the definition of the symmetric softmax average,
\[
\langle f\rangle^0_{\mu,x}
=
\frac{\int_\Sph f(y)K_0(x,y)\,d\mu(y)}
{\int_\Sph K_0(x,y)\,d\mu(y)},
\]
we have
\[
\frac{N_0(x)}{Z_0(x)}
=
\langle y\rangle^0_{\mu,x},
\qquad
\frac{N_1(x)}{Z_0(x)}
=
\langle g\,y\rangle^0_{\mu,x},
\qquad
\frac{Z_1(x)}{Z_0(x)}
=
\langle g\rangle^0_{\mu,x}.
\]
Thus
\[
\frac{N_\eps(x)}{Z_\eps(x)}
=
\langle y\rangle^0_{\mu,x}
+
\eps
\left(
\langle g\,y\rangle^0_{\mu,x}
-
\langle g\rangle^0_{\mu,x}\langle y\rangle^0_{\mu,x}
\right)
+
O(\eps^2).
\]
Applying the projection $-\Pp{x}$ gives
\[
\Vf_\eps[\mu](x)
=
\Vf_0[\mu](x)
+
\eps\,\Vf_1[\mu](x)
+
O(\eps^2),
\]
where
\[
\Vf_0[\mu](x)
=
-\Pp{x}\langle y\rangle^0_{\mu,x}
\]
and
\[
\Vf_1[\mu](x)
=
-\Pp{x}
\left(
\langle g\,y\rangle^0_{\mu,x}
-
\langle g\rangle^0_{\mu,x}\langle y\rangle^0_{\mu,x}
\right).
\]
Substituting back $g(x,y)=x^\top Ay$ yields
\[
\Vf_1[\mu](x)
=
-\Pp{x}
\left(
\langle (x^\top Ay)y\rangle^0_{\mu,x}
-
\langle x^\top Ay\rangle^0_{\mu,x}\langle y\rangle^0_{\mu,x}
\right)
=
-\Pp{x}\,\Cov^0_{\mu,x}(x^\top Ay,y),
\]
which is \eqref{eq:V1}.
\end{proof}

\subsection{The second-order velocity field}\label{app:V2}
To see what comes after the covariance term, we expand the normalized attention average to second order. Under Assumption~\ref{ass:value}, the mean-field velocity field expands as
\[
\Vf_\eps[\mu](x)
=
\Vf_0[\mu](x)
+
\eps\,\Vf_1[\mu](x)
+
\eps^2\,\Vf_2[\mu](x)
+
O(\eps^3),
\]
where, with $g(x,y)=x^\top Ay$ and
$\delta g=g-\langle g\rangle^0_{\mu,x}$,
$\delta y=y-\langle y\rangle^0_{\mu,x}$,
\begin{equation}\label{eq:V2}
\Vf_2[\mu](x)
=
-\tfrac12\,\Pp{x}\,
\big\langle (\delta g)^2\,\delta y \big\rangle^0_{\mu,x}.
\end{equation}

The fields \eqref{eq:V1}--\eqref{eq:V2} are the first terms of a single pattern.
The exact field is the Esscher, or exponentially tilted, average
\[
\Vf_\eps[\mu](x)
=
-\Pp{x}\,
\frac{\langle y e^{\eps g}\rangle^0}{\langle e^{\eps g}\rangle^0},
\]
whose $\eps$-expansion is generated by the joint cumulants of $(g,y)$ under
$a^0_\mu(x,\cdot)$:
\[
\Vf_0=-\Pp{x}\langle y\rangle^0,
\qquad
\Vf_1=-\Pp{x}\,\Cov^0_{\mu,x}(g,y),
\qquad
\Vf_2=-\tfrac12\,\Pp{x}\,\kappa^0_3(g,g,y),
\]
where $\kappa^0_3(g,g,y)=\langle\delta g^2\,\delta y\rangle^0$ is the third
joint cumulant. Thus the antisymmetric perturbation enters the dynamics through
the successive moments of the twist $g=x^\top Ay$ against position, even though
it enters the energy only at second order (Theorem~\ref{thm:energy-even}).

\paragraph{Derivation.}
To identify the quadratic correction to the velocity, we expand the same normalized attention average one order further. Centering the score and the token position collects the quadratic terms into a single moment.
Under Assumption~\ref{ass:value}, the value matrix is $V=-\mathrm{Id}$.
Hence the mean-field velocity field is
\[
\Vf_\eps[\mu](x)
=
-\Pp{x}
\frac{\int_\Sph e^{x\cdot(\Ds+\eps A)y}y\,d\mu(y)}
{\int_\Sph e^{x\cdot(\Ds+\eps A)y}\,d\mu(y)}.
\]
Fix $x\in\Sph$ and set
\[
g(x,y):=x^\top Ay.
\]
Then
\[
e^{x\cdot(\Ds+\eps A)y}
=
e^{x\cdot\Ds y}e^{\eps g(x,y)}.
\]
Since $\Sph$ is compact, $g$ is uniformly bounded on
$\Sph\times\Sph$, so the Taylor expansion of $e^{\eps g}$ may be used under
the integral:
\[
e^{\eps g}
=
1+\eps g+\frac{\eps^2}{2}g^2+O(\eps^3),
\]
with the remainder uniform in $y$.

For fixed $x$, introduce the symmetric softmax average
\[
\langle f\rangle^0_{\mu,x}
=
\frac{\int_\Sph f(y)e^{x\cdot\Ds y}\,d\mu(y)}
{\int_\Sph e^{x\cdot\Ds y}\,d\mu(y)}.
\]
Then the unprojected attention average can be written as
\[
M_\eps(x)
:=
\frac{\int_\Sph e^{x\cdot(\Ds+\eps A)y}y\,d\mu(y)}
{\int_\Sph e^{x\cdot(\Ds+\eps A)y}\,d\mu(y)}
=
\frac{\langle e^{\eps g}y\rangle^0_{\mu,x}}
{\langle e^{\eps g}\rangle^0_{\mu,x}}.
\]
Expanding the numerator and denominator gives
\[
\langle e^{\eps g}y\rangle^0_{\mu,x}
=
\langle y\rangle^0_{\mu,x}
+
\eps\langle gy\rangle^0_{\mu,x}
+
\frac{\eps^2}{2}\langle g^2y\rangle^0_{\mu,x}
+
O(\eps^3),
\]
and
\[
\langle e^{\eps g}\rangle^0_{\mu,x}
=
1
+
\eps\langle g\rangle^0_{\mu,x}
+
\frac{\eps^2}{2}\langle g^2\rangle^0_{\mu,x}
+
O(\eps^3).
\]
For readability, write
\[
m:=\langle y\rangle^0_{\mu,x},
\qquad
a:=\langle g\rangle^0_{\mu,x},
\qquad
b:=\frac12\langle g^2\rangle^0_{\mu,x}.
\]
Then
\[
\frac{1}{\langle e^{\eps g}\rangle^0_{\mu,x}}
=
1-\eps a+\eps^2(a^2-b)+O(\eps^3).
\]
Multiplying the numerator expansion by this inverse denominator yields
\[
\begin{aligned}
M_\eps(x)
&=
m
+
\eps\big(\langle gy\rangle^0_{\mu,x}-a m\big)  \\
&\quad
+
\eps^2
\left(
\frac12\langle g^2y\rangle^0_{\mu,x}
-
a\langle gy\rangle^0_{\mu,x}
+
(a^2-b)m
\right)
+
O(\eps^3).
\end{aligned}
\]
The coefficient of $\eps$ is
\[
\langle gy\rangle^0_{\mu,x}
-
\langle g\rangle^0_{\mu,x}\langle y\rangle^0_{\mu,x}
=
\langle (g-\langle g\rangle^0_{\mu,x})
(y-\langle y\rangle^0_{\mu,x})\rangle^0_{\mu,x},
\]
which is the covariance term from Theorem~\ref{thm:ghost}.

We now rewrite the coefficient of $\eps^2$ in centered form. Let
\[
\delta g:=g-\langle g\rangle^0_{\mu,x},
\qquad
\delta y:=y-\langle y\rangle^0_{\mu,x}.
\]
Then
\[
\begin{aligned}
\frac12\big\langle (\delta g)^2\delta y\big\rangle^0_{\mu,x}
&=
\frac12
\left\langle
(g-a)^2(y-m)
\right\rangle^0_{\mu,x} \\
&=
\frac12\langle g^2y\rangle^0_{\mu,x}
-
a\langle gy\rangle^0_{\mu,x}
+
a^2m
-
\frac12\langle g^2\rangle^0_{\mu,x}m.
\end{aligned}
\]
Since $b=\frac12\langle g^2\rangle^0_{\mu,x}$, this is exactly the
second-order coefficient found above:
\[
\frac12\langle g^2y\rangle^0_{\mu,x}
-
a\langle gy\rangle^0_{\mu,x}
+
(a^2-b)m
=
\frac12\big\langle (\delta g)^2\delta y\big\rangle^0_{\mu,x}.
\]
Therefore
\[
M_\eps(x)
=
\langle y\rangle^0_{\mu,x}
+
\eps
\big\langle \delta g\,\delta y\big\rangle^0_{\mu,x}
+
\frac{\eps^2}{2}
\big\langle (\delta g)^2\,\delta y\big\rangle^0_{\mu,x}
+
O(\eps^3).
\]

Finally, applying the tangent projection $-\Pp{x}$ gives
\[
\Vf_\eps[\mu](x)
=
-\Pp{x}M_\eps(x)
=
\Vf_0[\mu](x)
+
\eps\,\Vf_1[\mu](x)
+
\eps^2\,\Vf_2[\mu](x)
+
O(\eps^3),
\]
where
\[
\Vf_0[\mu](x)
=
-\Pp{x}\langle y\rangle^0_{\mu,x},
\]
\[
\Vf_1[\mu](x)
=
-\Pp{x}\big\langle \delta g\,\delta y\big\rangle^0_{\mu,x},
\]
and
\[
\Vf_2[\mu](x)
=
-\frac12\,\Pp{x}
\big\langle (\delta g)^2\,\delta y\big\rangle^0_{\mu,x}.
\]
This proves \eqref{eq:V2}.

\paragraph{Plane invariance, drift and density modulation.}\phantomsection\label{calc:V2-geom}
Let $\mu_{\mathrm{ring}}$ be the uniform measure on a great circle $\gamma$ with
unit normal $\nu$, corresponding to the rotating ring in
Theorem~\ref{thm:limitcycle}. We distinguish changes in the supporting plane, the circulation speed, and the density along the ring.

\emph{No out-of-plane forcing, at any order.} For a planar measure the
field is tangent to the plane at points of the plane, so the normal component of
$\Vf_\eps$ on a flat ring vanishes identically in $\eps$---not merely at
$O(\eps^2)$. This is the exact invariance of
Proposition~\ref{prop:planar-invariance}, of which the second-order statement is a
special case. The out-of-plane buckling is therefore not a forced deformation but
a loss of transverse stability (Corollary~\ref{cor:no-threshold}).

\emph{No second-order drift.}
The drift speed of the uniform equatorial ring is odd in $\eps$:
\[
\Omega(\eps)=\eps\,\Omega_1+O(\eps^3).
\]
Equivalently, on the uniform equator, the tangential average of $\Vf_2$ over $\gamma$ vanishes. This is
consistent with the fact that reversing $\eps$ reverses $A$ and hence reverses
the sense of rotation.

\emph{In-plane density modulation.}
The genuine $O(\eps^2)$ geometric effect is in-plane:
$\operatorname{div}_\gamma\Vf_2$ is nonconstant on $\gamma$ when the restriction
$\Ds|_{\nu^\perp}$ is anisotropic and $\omega\cdot\nu\neq0$ (for
$\Ds=\diag(0,0,\beta)$ this includes axes $\nu\in\operatorname{span}(e_1,e_2)$,
which are eigenvectors of $\Ds$). This produces a modulation of the ring
density. For the aligned ring, where $\nu=e_3$ and $\Ds|_{\nu^\perp}=0$,
this modulation vanishes and $\mu_{\mathrm{ring}}$ remains an exact uniform
rotating relative equilibrium. For a tilted ring the modulation is dominated by
the $m=2$ harmonic in the azimuthal angle. On the dynamically settled ring, whose
normal $\nu_\eps=e_3+O(\eps)$ makes an angle $\alpha=O(\eps)$ with $e_3$, the leading
$O(\eps^2)$ $m=2$ forcing comes from $\operatorname{div}_{\gamma}\Vf_0=\Theta(\beta\sin^2\alpha)$,
whereas $\eps^2\operatorname{div}_\gamma\Vf_2$ is only $O(\eps^4)$. Because an $m=2$ density
modulation is restored only at rate $O(\kappa)$, $\kappa=\eps(\omega\cdot\nu)$, a formal stationary
response is larger than the forcing: to leading order the density is
$(1-\tfrac{q}{\kappa}\sin2\phi)/(2\pi)$ with $q=\beta\sin^2\alpha$, a modulation of relative size
$O(\eps)$.

\begin{proposition}[Exact invariance of great-circle configurations]\label{prop:planar-invariance}
Let $V=-\mathrm{Id}$ and let $D\in\R^{n\times n}$ be arbitrary (in particular
$D=\Ds+\eps A$ for any $\eps\in\R$). Let $W\subset\R^n$ be a linear subspace, and
suppose that at some time every token lies on the great subsphere $\Sph\cap W$, with an
\emph{arbitrary} distribution of positions on it. Then $\dot X_i\in W$ for every $i$,
so the configuration remains on $\Sph\cap W$ for all time: every great subsphere, in
particular every great circle ($\dim W=2$; on $S^2$, $\gamma_\nu=\Sph\cap\nu^\perp$ with
$\nu\cdot\dot X_i=0$), is invariant, at every $\eps$, for every $\beta$, and
independently of the density on it.
\end{proposition}

\begin{proof}
The tokens will stay in their initial subspace if both the attention average and the tangent projection preserve it.
Each $X_j\in W$. With $V=-\mathrm{Id}$ the attention force
$F_i=\sum_ja_{ij}VX_j=-\sum_ja_{ij}X_j$ is the negative of a convex combination
($a_{ij}\ge0$, $\sum_ja_{ij}=1$) of vectors in the linear subspace $W$,
hence $F_i\in W$. The velocity $\dot X_i=\Pp{X_i}F_i=F_i-(X_i\cdot F_i)X_i$
then also lies in $W$ since both $F_i$ and $X_i$ do. No step used $\eps$, $\beta$,
or the positions on $\Sph\cap W$.
\end{proof}

\subsection{The non-gradient obstruction}\label{app:obstruction}

\begin{proof}
To rule out a gradient representation, we look for a closed orbit of the first-order field on which any candidate potential would have to decrease. At the uniform measure with $\Ds=0$, the second moment of the sphere gives such an orbit explicitly.
Take $\Ds=0$ and let $\mu=\sigma$ be the
uniform probability measure on $\Sph=S^{n-1}$. Then
\[
K_0(x,y)=e^{x\cdot \Ds y}=1,
\]
so the symmetric softmax average is simply integration against $\sigma$:
\[
\langle f\rangle^0_{\sigma,x}
=
\int_\Sph f(y)\,d\sigma(y).
\]
Moreover,
\[
\int_\Sph y\,d\sigma(y)=0,
\qquad
\int_\Sph yy^\top\,d\sigma(y)=\frac1n I.
\]
By the first-order formula \eqref{eq:V1}, with
\[
g(x,y)=x^\top Ay,
\]
we therefore obtain
\[
\begin{aligned}
\Vf_1[\sigma](x)
&=
-\Pp{x}
\left(
\int_\Sph (x^\top Ay)y\,d\sigma(y)
-
\int_\Sph x^\top Ay\,d\sigma(y)
\int_\Sph y\,d\sigma(y)
\right) \\
&=
-\Pp{x}
\int_\Sph (x^\top Ay)y\,d\sigma(y).
\end{aligned}
\]
The remaining integral is computed using the second-moment identity:
\[
\int_\Sph (x^\top Ay)y\,d\sigma(y)
=
\int_\Sph yy^\top A^\top x\,d\sigma(y)
=
\frac1n A^\top x.
\]
Since $A^\top=-A$, this gives
\[
\Vf_1[\sigma](x)
=
\frac1n\Pp{x}(Ax).
\]
But $A$ is antisymmetric, hence $x\cdot Ax=0$ for every $x\in\Sph$. Thus
$Ax$ is already tangent to the sphere at $x$, so $\Pp{x}(Ax)=Ax$. Therefore
\[
\Vf_1[\sigma](x)
=
\frac1n Ax.
\]

Now specialize to $S^2\subset\mathbb{R}^3$. Every antisymmetric matrix
$A\in\mathbb{R}^{3\times 3}$ is represented by a vector $\omega\in\mathbb{R}^3$
through
\[
Ax=\omega\times x.
\]
Hence
\begin{equation}\label{eq:killing}
\Vf_1[\sigma](x)
=
\frac1n(\omega\times x).
\end{equation}
This is the infinitesimal generator of rotations about the axis $\omega$.
Equivalently, it is a Killing field on $S^2$. Since rotations preserve the
round area measure, their infinitesimal generator has zero surface divergence:
\[
\operatorname{div}_{S^2}\Vf_1[\sigma]=0.
\]

Assume for the displayed circulation formula that $|\omega|=1$; otherwise the
same computation gives the value multiplied by $|\omega|$. Let
\[
\gamma_\omega=S^2\cap \omega^\perp
\]
be the great circle perpendicular to $\omega$. Choose an oriented
unit-speed parametrization $x(s)$, $0\le s\le 2\pi$, such that
\[
\dot x(s)=\omega\times x(s).
\]
Along this great circle,
\[
\Vf_1[\sigma](x(s))
=
\frac1n\dot x(s).
\]
Therefore
\begin{equation}\label{eq:circulation}
\begin{aligned}
\oint_{\gamma_\omega}\Vf_1[\sigma]\cdot d\ell
&=
\int_0^{2\pi}
\Vf_1[\sigma](x(s))\cdot \dot x(s)\,ds  \\
&=
\frac1n
\int_0^{2\pi}
|\dot x(s)|^2\,ds  \\
&=
\frac{2\pi}{n}.
\end{aligned}
\end{equation}
In particular, the circulation is nonzero.

This nonzero circulation rules out a surface-gradient representation. Indeed,
if a smooth tangent field were of the form $\nabla_{S^2}\varphi$, then for
every closed loop $\gamma$,
\[
\oint_\gamma \nabla_{S^2}\varphi\cdot d\ell=0.
\]
Equivalently, since $H^1(S^2)=0$, a closed one-form on $S^2$ is exact; thus a
surface field is a gradient precisely when all its loop circulations vanish.
The field $\Vf_1[\sigma]$ has nonzero circulation around $\gamma_\omega$, so it
cannot be a surface gradient.

This also obstructs an asymptotic gradient-flow structure at order $\eps$.
At the witness $(\Ds,\mu)=(0,\sigma)$, the zeroth-order field vanishes:
\[
\Vf_0[\sigma](x)
=
-\Pp{x}\int_{S^2} y\,d\sigma(y)=0.
\]
Thus any asymptotic gradient-flow representation
\[
\Vf_\eps
=
-M\,\nabla_{S^2}\frac{\delta E}{\delta\mu}
+
O(\eps^2)
\]
would force the first-order field $\Vf_1[\sigma]$ to be generated by the
order-$\eps$ gradient part of the energy, up to the admissible positive
mobility: writing $M=M_0+\eps M_1+O(\eps^2)$ and
$\tfrac{\delta E}{\delta\mu}=\varphi_0+\eps\varphi_1+O(\eps^2)$ as in Definition~\ref{def:agf}, the order-$\eps^0$ identity
$0=\Vf_0[\sigma]=-M_0\nabla_{S^2}\varphi_0$ with $M_0$ positive definite gives $\nabla_{S^2}\varphi_0=0$, and the
order-$\eps$ identity then reduces to $\Vf_1[\sigma]=-M_0\nabla_{S^2}\varphi_1$. In particular, at this order the motion would be gradient-like and
could not carry a nontrivial closed rotational orbit.

More explicitly, suppose
\[
\Vf_1[\sigma]= -M_0\nabla_{S^2}\varphi_1
\]
with an admissible mobility $M_0(x)$, a positive scalar or a symmetric
positive-definite map of $T_xS^2$. On the great circle
$\gamma_\omega$, we have $\Vf_1[\sigma]=\frac1n\dot x$. Hence
\[
\nabla_{S^2}\varphi_1
=
-\tfrac1n M_0^{-1}\dot x
\]
along $\gamma_\omega$, and therefore
\[
\frac{d}{ds}\varphi_1(x(s))
=
\nabla_{S^2}\varphi_1(x(s))\cdot \dot x(s)
=
-\tfrac1n\,\dot x(s)\cdot M_0^{-1}(x(s))\,\dot x(s).
\]
The right-hand side is strictly negative along the orbit, since $M_0^{-1}$ is
positive definite and $\dot x\neq0$. Integrating over one period gives
\[
\varphi_1(x(2\pi))-\varphi_1(x(0))<0,
\]
which is impossible because $x(2\pi)=x(0)$ and $\varphi_1$ is continuous ($M_0^{-1}$ is uniformly positive definite, so the integrand is bounded away from $0$). Thus no positive-definite mobility, scalar or
tensor, can produce the first-order field $\Vf_1[\sigma]$ from a gradient.

\emph{General dimension.} The computation of $\Vf_1[\sigma]=\tfrac1nAx$ above holds on
every $S^{n-1}$. Since $A\neq0$ is antisymmetric, there are orthonormal $u,v$ and
$\theta\neq0$ with $Au=\theta v$ and $Av=-\theta u$. On the great circle
$x(t)=\cos t\,u+\sin t\,v$ one has $Ax(t)=\theta\,\dot x(t)$, so the circulation is
$2\pi\theta/n\neq0$, and the argument above applies verbatim with $\tfrac1n$ replaced by
$\tfrac{\theta}{n}$.

Consequently, for $\Ds=0$ the nonsymmetric family $D=\eps A$ is not an asymptotic
gradient flow at order $\eps$ in the sense of Definition~\ref{def:agf}. The
antisymmetric perturbation produces a genuine rotational component at order
$\eps$, and that component is not generated by any energy dissipation
mechanism.
\end{proof}

\subsection{The ring setting is not an AGF}\label{app:ring-agf}
\begin{proof}[Proof of Corollary~\ref{cor:ring-agf}]
The uniform equatorial ring gives a closed orbit of the first-order field while the unperturbed velocity vanishes there. We follow the putative potential once around the ring to rule out an asymptotic gradient flow.
Take $V=-\mathrm{Id}$; for $V=+\mathrm{Id}$ every field below changes sign and the argument is
the same. Suppose $\Vf_\eps=-M\nabla\tfrac{\delta E}{\delta\mu}+O(\eps^2)$ with $E$ and $M$ as in
Definition~\ref{def:agf}, and take as witness $\mu=\mu_{\mathrm{ring}}$, the uniform measure
on the equator $\gamma$, parametrized at unit speed by $x(s)$, $s\in[0,2\pi]$, with
$\dot x(s)=e_3\times x(s)$. On $\gamma$ the symmetric scores $x\cdot\Ds y=\beta(e_3\cdot x)(e_3\cdot y)$
vanish, so the weights $a^0_\mu(x,\cdot)$ are uniform and the attended average is the centroid
of the ring, the origin: $\Vf_0[\mu]=0$ on $\gamma$. At order $\eps^0$, $0=-M_0\nabla\varphi_0$ on
$\gamma$, and since $M_0$ is positive definite, $\nabla\varphi_0=0$ there; this removes the cross
term $M_1\nabla\varphi_0$ at order $\eps$, which reduces to $\Vf_1[\mu]=-M_0\nabla\varphi_1$ on
$\gamma$. By the proof of Proposition~\ref{prop:drift}, $\Vf_1[\mu](x(s))=c\,\dot x(s)$ with
$c=\tfrac12\,\omega\cdot e_3\neq0$. Hence
\[
\frac{d}{ds}\varphi_1(x(s))=\nabla\varphi_1\cdot\dot x=-c\,\dot x\cdot M_0^{-1}\dot x ,
\]
which has the strict sign of $-c$ all along the closed curve $\gamma$, and integrating over
$s\in[0,2\pi]$ contradicts $x(2\pi)=x(0)$.
\end{proof}
The same argument applies to every symmetric $\Ds$ whose kernel contains a plane spanned by
orthonormal $u,v$ with $u\cdot Av\neq0$: on the uniform measure on that great circle the
weights are uniform, $\Vf_0=0$, and $\Vf_1=\tfrac12(v\cdot Au)\,\dot x$ is again a constant multiple
of the unit tangent. This covers the $S^4$ settings of Appendix~\ref{app:highdim}.

\section{Reduced drift and stability of the rotating ring}\label{app:drift}

The aim is to compute the rotation of the equatorial ring and understand how perturbations evolve near it. We first evaluate the drift, then analyze height dissipation at $\eps=0$ and finite-time stability for $\eps>0$.

\begin{proof}[Proof of Proposition~\ref{prop:drift}]
To find the angular velocity, we evaluate the first-order field on the uniform ring. Its second moment picks out the component of $\omega$ perpendicular to the equatorial plane.
On a uniform equatorial ring every height vanishes, $z_j=e_3\cdot X_j=0$, so all
symmetric scores $X_i\cdot \Ds X_j=\beta z_iz_j$ are zero and the symmetric softmax
weights are uniform: $a^0_{\mu_\star}(x,\cdot)\equiv$ the uniform law on the ring.
Write $\langle\,\cdot\,\rangle$ for this uniform average and let
$\mu_\star$ denote the ring measure. Two moments of $\mu_\star$ are needed:
\[
\langle y\rangle=\int y\,d\mu_\star=0,
\qquad
\langle yy^\top\rangle=\int yy^\top\,d\mu_\star=\operatorname{diag}\!
\bigl(\tfrac12,\tfrac12,0\bigr),
\]
the first because the ring centroid is the origin, the second because
$y=(\cos\phi,\sin\phi,0)$ gives $\langle\cos^2\phi\rangle=\langle\sin^2\phi\rangle=\tfrac12$
and $\langle\cos\phi\sin\phi\rangle=0$. Denote the ring second moment by
$M:=\operatorname{diag}(\tfrac12,\tfrac12,0)$.

\smallskip
\emph{The first-order field on the ring.}
By \eqref{eq:V1} with $g(x,y)=x^\top Ay$,
\[
\Vf_1[\mu_\star](x)
=-\Pp{x}\Bigl[\langle (x^\top Ay)\,y\rangle-\langle x^\top Ay\rangle\,\langle
y\rangle\Bigr]
=-\Pp{x}\,\langle (x^\top Ay)\,y\rangle,
\]
the mean-subtraction dropping out because $\langle y\rangle=0$. Since
$x^\top Ay=(A^\top x)\cdot y$ is linear in $y$,
\[
\langle (x^\top Ay)\,y\rangle=\langle y\,y^\top\rangle A^\top x=M A^\top x,
\]
so
\begin{equation}\label{eq:V1-ring}
\Vf_1[\mu_\star](x)=-\Pp{x}\,M A^\top x .
\end{equation}
This is the exact first-order field on the ring; it differs from the isotropic
form $\tfrac1n Ax$ of Theorem~\ref{thm:obstruction} precisely because the concentrated
ring has second moment $M=\operatorname{diag}(\tfrac12,\tfrac12,0)$ rather than the
sphere's $\tfrac1n I$.

\smallskip
\emph{No normal component; constant tangential drift.}
Take a ring point $x=(\cos\phi, \sin\phi,0)$, with unit tangent
$\xi_\theta=(-\sin\phi,\cos\phi,0)$ (the generator of the phase rotation) and unit
normal $e_3$. Using $A^\top=-A$ and $Ax=\omega\times x$,
\[
A^\top x=-\,\omega\times x
=-\bigl(\omega_2\cdot 0-\omega_3\sin\phi, \ \omega_3\cos\phi-\omega_1\cdot0,\
\omega_1\sin\phi-\omega_2\cos\phi\bigr).
\]
Applying $M=\operatorname{diag}(\tfrac12,\tfrac12,0)$ zeroes the third component
and halves the first two:
\[
M A^\top x=\tfrac12\bigl(\omega_3\sin\phi,\,-\omega_3\cos\phi,\,0\bigr)
=-\tfrac12\,\omega_3\,\xi_\theta.
\]
This vector is already tangent to the sphere at $x$ (it is a multiple of
$\xi_\theta$), so $\Pp{x}$ acts as the identity and, by \eqref{eq:V1-ring},
\[
\Vf_1[\mu_\star](x)=\tfrac12\,\omega_3\,\xi_\theta,
\qquad \omega_3=\omega\cdot e_3.
\]
Two consequences are immediate. First, the normal component vanishes identically,
\[
e_3\cdot \Vf_1[\mu_\star](x)=0\quad\text{for every }x\in \mathcal{M}_0,
\]
so $\eps \Vf_1$ never pushes tokens off the ring---this is the statement used in
the latitude-shift calculation below: $\eps \Vf_1$ is tangent on the equator. Second, the tangential component is the
same constant $\tfrac12\omega_3$ at every point of the ring, so projecting the
perturbation onto the orbit tangent gives a rigid rotation,
\[
\dot\theta
=\eps\, \frac{\langle \Vf_1[\mu_\star],\xi_\theta\rangle}{\langle\xi_\theta,
\xi_\theta\rangle}
+O(\eps^2)
=c\,\eps+O(\eps^2),
\qquad
c=\tfrac12\,(\omega\cdot e_3),
\]
constant in $\theta$. In particular $c\neq0$ iff $\omega\cdot e_3\neq0$, i.e. iff the
dual axis of $A$ is not orthogonal to the symmetry axis of $\Ds$; for the aligned
sparse matrix $\omega=e_3$ this gives $c=\tfrac12$. The breaking of phase
neutrality is thus explicit and computable, and its rate is fixed by the projection
of $A$'s dual axis onto the symmetry axis.
\end{proof}

\paragraph{Spectrum of the symmetric ring.}\phantomsection\label{calc:symmetric-spectrum}
Which displacements of the resting ring decay? A change in height alters the symmetric scores only at second order. We can therefore freeze the weights in the linearization and calculate the height and phase spectra separately.
Write each token in tangent coordinates at its ring position, splitting the
perturbation into an out-of-plane (latitude) part $z_k$ and an in-plane (azimuth)
part $\phi_k\mapsto\phi_k+\psi_k$:
\[
X_k=\Bigl(\sqrt{1-z_k^2}\,\cos(\phi_k+\psi_k),\ \sqrt{1-z_k^2}\,\sin(\phi_k+\psi_k),\
z_k\Bigr),
\]
so that $(\psi_k,z_k)$ are orthonormal tangent coordinates at the base point, with
$e^{\mathrm{azi}}_k=(-\sin\phi_k,\cos\phi_k,0)$ and $e^{\mathrm{lat}}_k=e_3$. We
linearize $\Vf_0(X)=-\,\Pp{X}\!\sum_ja_{kj}X_j$ in $(\psi,z)$ about
$\psi=z=0$.

\smallskip
\emph{The weights are constant at linear order.}
The scores are $X_k\cdot \Ds X_j=\beta\,z_kz_j$, quadratic in the heights, so
$a_{kj}=\tfrac1N+O(z^2)$. Thus to first order in the perturbation the softmax
weights may be replaced by the uniform value $1/N$, and the linearization of $\Vf_0$
comes entirely from the geometric factors $\Pp{X}$ and $\sum_jX_j$. This is why
the spectrum is independent of $\beta$.

\smallskip
\emph{Latitude block.}
Freeze the azimuths ($\psi\equiv0$) and perturb the heights. To first order
$X_j=(\cos\phi_j,\sin\phi_j,z_j)$, so
$\sum_ja_{kj}X_j=\tfrac1N\sum_j(\cos\phi_j,\sin\phi_j,z_j)=(0,0,\bar z)$ using
$\sum_j\cos\phi_j=\sum_j\sin\phi_j=0$, with $\bar z=\tfrac1N\sum_jz_j$. The
out-of-plane component of $-\Pp{X_k}(0,0,\bar z)$ is $-\bar z$ to first order
(the radial correction is $O(z^2)$), so
\[
\dot z_k=-\bar z=-\frac1N\sum_jz_j,
\qquad J^{\mathrm{lat}}_{kj}=-\frac1N.
\]
This block is the rank-one matrix $-\tfrac1N\mathbf{1}\mathbf{1}^\top$, with spectrum
$\{-1,0^{(N-1)}\}$: the uniform shift $z_k\equiv\bar z$ contracts at rate $1$, and
all zero-sum height ripples are neutral.

\smallskip
\emph{Azimuth block.}
Freeze the heights ($z\equiv0$) and perturb the in-plane phases. With
$X_j=(\cos(\phi_j+\psi_j),\sin(\phi_j+\psi_j),0)$ and uniform weights,
\[
\sum_ja_{kj}X_j=\frac1N\sum_j\bigl(\cos(\phi_j+\psi_j),\sin(\phi_j+\psi_j),0\bigr).
\]
The tangential (azimuthal) component of $-\Pp{X_k}$ of this vector, evaluated
at $X_k=(\cos\phi_k,\sin\phi_k,0)$, is its projection onto
$e^{\mathrm{azi}}_k=(-\sin\phi_k,\cos\phi_k,0)$:
\[
\dot\psi_k=-\frac1N\sum_j\bigl[-\sin\phi_k\cos(\phi_j+\psi_j)+\cos\phi_k\sin(\phi_j+\psi_j)
\bigr]
=-\frac1N\sum_j\sin(\phi_j+\psi_j-\phi_k).
\]
Linearizing in $\psi$ about $\psi=0$ and using $\sum_j\sin(\phi_j-\phi_k)=0$,
\[
\dot\psi_k=-\frac1N\sum_j\cos(\phi_j-\phi_k)\,\psi_j,
\qquad J^{\mathrm{azi}}_{kj}=-\frac1N\cos(\phi_k-\phi_j).
\]
This is a symmetric circulant with symbol
$-\tfrac1N\sum_{m}\cos(2\pi m/N)e^{-2\pi i \ell m/N}$, which is nonzero only for the
two Fourier modes $\ell=\pm1$, each giving eigenvalue $-\tfrac12$. Hence the azimuth
block has spectrum $\{-\tfrac12,-\tfrac12,0^{(N-2)}\}$: the two rigid in-plane
translations of the circle contract at rate $\tfrac12$, and the remaining $N-2$
azimuthal redistribution modes---including the free phase along $\mathcal{M}_0$---are neutral.

\smallskip
\emph{Decoupling and full spectrum.}
The latitude and azimuth blocks do not mix at linear order: a pure height
perturbation produces a velocity whose azimuthal component is $O(z^2)$, and a pure
in-plane perturbation keeps every $X_j$ in the equatorial plane, so its
out-of-plane velocity vanishes identically. The Jacobian is therefore
block-diagonal, and its spectrum is the union
\[
\{-1,0^{(N-1)}\}\cup\{-\tfrac12,-\tfrac12,0^{(N-2)}\}
=\{-1,\,-\tfrac12,\,-\tfrac12,\,0^{(2N-3)}\}.
\]
The three contraction rates $1,\tfrac12,\tfrac12$ are the rigid translations
of the supporting great circle (one out-of-plane, two in-plane); the $2N-3$ zero
eigenvalues are the free rotational phase along $\mathcal{M}_0$ together with the height- and
azimuth-redistribution modes. Thus the rigid displacement modes are damped, but many other perturbations are
neutral at linear order. The height calculation below describes the nonlinear
restoring terms for suitable latitude perturbations.
For $N=2$, the two first-harmonic azimuthal modes coincide, and the spectrum is $\{-1,-1,0,0\}$.

\begin{figure}[t]
    \centering
    \includegraphics[width=\linewidth]{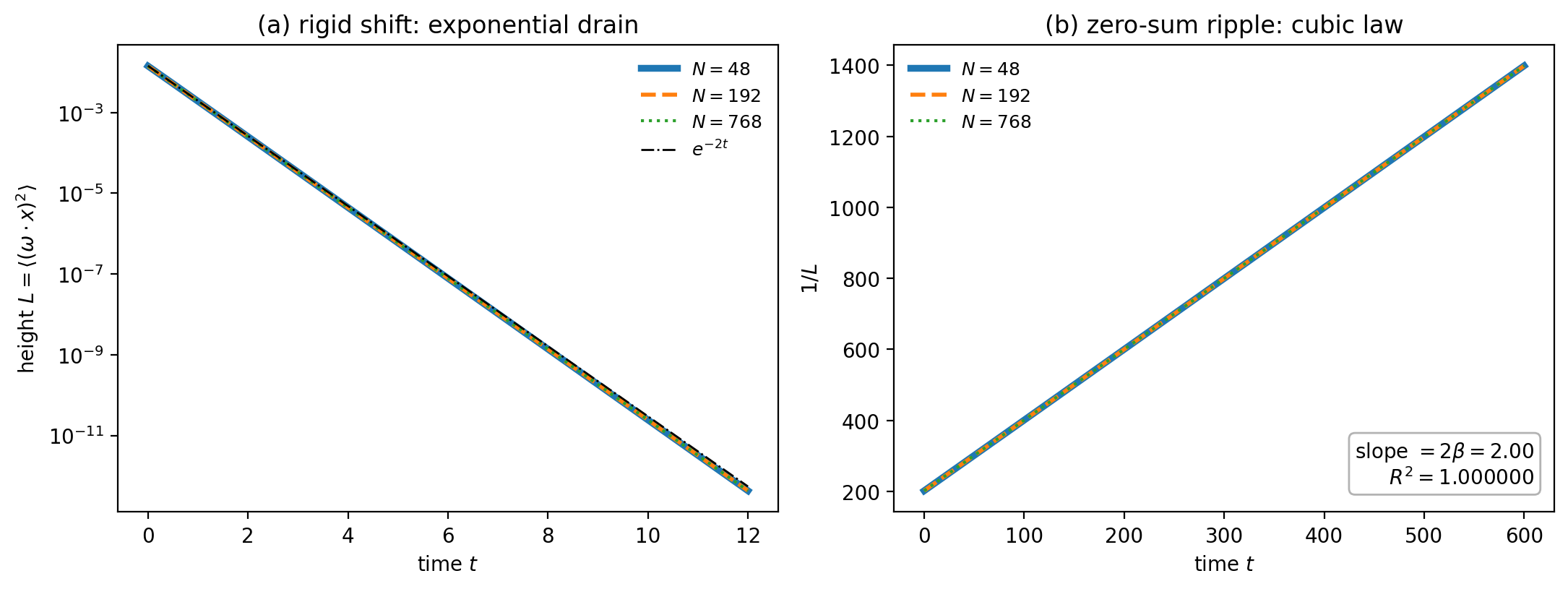}
    \caption{The height function $L=\langle(\omega\cdot x)^2\rangle$ drains to zero by the two mechanisms of Lemma~\ref{lem:Ldot} (aligned case, $\Ds=\operatorname{diag}(0,0,\beta)$, $V=-\mathrm{Id}$, $\eps=0$). \textbf{(a)} A rigid latitude shift relaxes \emph{exponentially}, $L\sim e^{-2t}$ (dash-dotted reference). \textbf{(b)} A zero-sum $m=2$ ripple relaxes \emph{algebraically} via the cubic law $\dot L=-2\beta L^2$, so $1/L$ is linear in $t$ with slope $2\beta$ (fit: slope$/\beta=2.00$, $R^2>0.9999$). The three token counts $N\in\{48,192,768\}$ (solid/dashed/dotted) collapse, confirming $N$-independence.}
    \label{fig:heightDecay}
\end{figure}

\begin{lemma}[Height dissipation for particles and measures]\label{lem:Ldot}
Take the aligned case $\omega=e_3$, $\Ds=\operatorname{diag}(0,0,\beta)$ with
inverse temperature $\beta>0$, value matrix $V=-\mathrm{Id}$, and $\eps=0$.
Write $z_i=\omega\cdot X_i$ for the height of token $i$,
$\bar z=\tfrac1N\sum_iz_i$ for the mean height, and
$L(X)=\tfrac1N\sum_iz_i^2$ for the height function. Then the flow
\eqref{eq:particle-ode} obeys the \emph{exact} identity
\begin{equation}\label{eq:Ldot-exact}
\dot L \;=\; -\frac{2}{N}\sum_{i,j} a_{ij}\,
\bigl[\,z_iz_j - z_i^2\,(X_i\cdot X_j)\,\bigr],
\end{equation}
with no near-ring approximation and no truncation of the softmax. The identity
uses only $V=-\mathrm{Id}$ and the tangential projection $\Pp{x}$, so it holds
verbatim for $L_\nu=\langle(\nu\cdot x)^2\rangle$ about any fixed axis $\nu$.

For uniformly spaced azimuths, two useful perturbations of the ring have the following decay laws:
\begin{itemize}
\item along a \emph{rigid latitude shift} (all $z_i=\delta$, so $L=\bar z^2$),
\eqref{eq:Ldot-exact} evaluates in closed form to
\begin{equation}\label{eq:Ldot-shift}
\dot L \;=\; -2\,L\,(1-L),
\end{equation}
so $L$ drains exponentially, $L\sim e^{-2t}$;
\item along a \emph{zero-sum height ripple} ($\bar z=0$) with no tilt component
($\sum_iz_i\cos\phi_i=\sum_iz_i\sin\phi_i=0$),
\eqref{eq:Ldot-exact} gives the cubic law with an $O(L^3)$ correction,
\begin{equation}\label{eq:Ldot-ripple}
\dot L \;=\; -2\beta\, L^2 \;-\; G \;+\; O(L^{3}),
\qquad G=\Bigl|\tfrac1N\textstyle\sum_iz_i^2e^{\mathrm{i}\phi_i}\Bigr|^2\ge0,
\end{equation}
where the geometric term $G$ vanishes for a single azimuthal mode
$z_i=a\cos(m\phi_i)$, $m\ge2$, $2m\not\equiv\pm1\pmod N$; then the leading-order decay law predicts a slope $2\beta$ for $1/L$. For the azimuthal mode
$z_i=A\cos(2\phi_i)$ tested in Figure~\ref{fig:heightDecay}, on a sufficiently resolved grid (for example, $N\ge16$), the harmonic cross
terms vanish identically and the correction reduces to $+3\beta L^3$, so the cubic law
gives the leading-order height decay. For the first-harmonic height profile $z_i=a\cos\phi_i$ on a sufficiently resolved grid, one obtains $\dot L=-\tfrac12\beta L^2+O(L^3)$. A configuration exactly supported on a tilted great circle stays in that plane (Proposition~\ref{prop:planar-invariance}).
\end{itemize}
For a configuration carrying both drift and ripple the two channels couple through
terms of order $L^2$. For configurations with no tilt component in a thin latitude strip,
$\zeta:=\max_i|z_i|\le\zeta_0$ with $\zeta_0$ small, whose horizontal centroid is
balanced, $|\tfrac1N\sum_i\Pp{\omega}X_i|\le\eta L$ for some $\eta<\beta/2$, one still has $\dot L\le 0$, with equality
iff every $z_i=0$, i.e.\ exactly on the equator. Without the strip and centroid conditions the sign can
fail arbitrarily close to $\mathcal{M}_0$ in $W_{m,2}$: a small mass at a pole has
$\dot L=0$ with $L>0$, and a small pair of tokens placed symmetrically above and below the
ring at the same azimuth has $\dot L>0$.

For the measure version, let $\mu_t$ solve the continuity equation \eqref{eq:continuity} for the aligned
symmetric field ($\omega=e_3$, $\Ds=\operatorname{diag}(0,0,\beta)$, $V=-\mathrm{Id}$,
$\eps=0$). Write $L[\mu]=\int_\Sph(\omega\cdot x)^2\,d\mu$ and
$\bar z=\int_\Sph(\omega\cdot x)\,d\mu$. Then $L[\mu_t]$ obeys the exact identity
\begin{equation}\label{eq:Ldot-mf-exact}
\frac{d}{dt}L[\mu_t]
=-2\int_\Sph z\,\bigl[\,w_3(x)-z\,(x\cdot w(x))\,\bigr]\,d\mu_t(x),
\qquad z=\omega\cdot x,
\end{equation}
where $w(x)$ is the symmetric softmax barycentre and $w_3=e_3\cdot w$ its height component,
\[
w(x)=\frac{\displaystyle\int_\Sph e^{\beta z(\omega\cdot y)}\,y\,d\mu_t(y)}
{\displaystyle\int_\Sph e^{\beta z(\omega\cdot y)}\,d\mu_t(y)}.
\]
For uniform azimuthal marginals, the same decay laws hold: along a rigid latitude shift $\dot L=-2L(1-L)$ and along a
zero-sum ripple with no tilt component $\dot L=-2\beta L^2-G+O(L^3)$, with $G=|\int_\Sph z^2e^{\mathrm{i}\phi}\,d\mu|^2\ge0$ ($\phi$ the azimuth). For measures with no tilt component supported in a thin latitude strip $|\omega\cdot x|\le\zeta_0$ whose horizontal centroid is balanced, $|\int_\Sph\Pp{\omega}x\,d\mu|\le\eta L$ with $\eta<\beta/2$, $\dot L\le0$, with
$\{\dot L=0\}$ exactly the set of equatorial measures ($z=0$ $\mu$-a.e.). Both conditions are needed: a $W_{m,2}$-neighbourhood of $\mathcal{M}_0$ contains measures with a small mass at the poles ($\dot L=0$, $L>0$) and with a small symmetric pair above and below the ring ($\dot L>0$).
\end{lemma}

\begin{proof}
We first compute the change in mean squared height exactly. Evaluating this identity on an evenly displaced ring and on a zero-mean ripple gives the two decay laws. We then bound the mixed terms under the strip, centroid and no-tilt hypotheses.
\emph{The exact identity.}
Differentiating $L=\tfrac1N\sum_iz_i^2$ along the flow and using the chain rule,
\[
\dot L=\frac{2}{N}\sum_iz_i\,\dot z_i,
\qquad
\dot z_i=\omega\cdot\dot X_i
=-\sum_ja_{ij}\,\bigl(\omega\cdot \Pp{X_i}X_j\bigr),
\]
where the sign is that of $V=-\mathrm{Id}$. Since
$\Pp{X_i}X_j=X_j-(X_i\cdot X_j)X_i$ and $\omega\cdot X_j=z_j$,
$\omega\cdot X_i=z_i$,
\[
\omega\cdot \Pp{X_i}X_j=z_j-(X_i\cdot X_j)\,z_i.
\]
Substituting gives \eqref{eq:Ldot-exact}. Nothing in this computation used the
value of $\omega$ beyond naming $z_i=\omega\cdot X_i$, nor any expansion of the
weights $a_{ij}$; hence the identity is exact and axis-independent.

\smallskip
\emph{Rigid-shift channel.}
Put all tokens on the latitude circle at height $\delta$, with uniform azimuths
$\phi_i=2\pi i/N$, so $L=\delta^2=\bar z^2$. The scores are
$X_i\cdot \Ds X_j=\beta\,\delta^2$ for every pair, so the softmax is exactly uniform,
$a_{ij}=1/N$, independently of $\beta$. Writing
$c_{ij}=\cos(\phi_i-\phi_j)$, the sphere geometry gives, exactly,
\[
X_i\cdot X_j=(1-\delta^2)\,c_{ij}+\delta^2.
\]
Because $\sum_jc_{ij}=0$ on the uniform ring, \eqref{eq:Ldot-exact} becomes
\[
\dot L
=-\frac{2}{N^2}\sum_{i,j}\Bigl[\delta^2-\delta^2\bigl((1-\delta^2)c_{ij}+\delta^2\bigr)
\Bigr]
=-2\bigl(\delta^2-\delta^4\bigr)
=-2\,L\,(1-L),
\]
which is \eqref{eq:Ldot-shift}, with no truncation of any kind. Near $L=0$ this
linearizes to $\dot L=-2L$, giving $L\sim e^{-2t}$: the net displacement is the
rate-$1$ contracting direction of the symmetric-ring spectrum, and it relaxes
exponentially.

\smallskip
\emph{Zero-sum ripple channel.}
Now let $\bar z=0$ with the tokens near the equator. Expanding the softmax to the
first correction, $e^{\beta z_iz_j}=1+\beta z_iz_j+O(z^4)$ and, since
$\sum_kz_k=N\bar z=0$, the normalization contributes only at $O(z^4)$, so
\[
a_{ij}=\frac1N\bigl(1+\beta z_iz_j\bigr)+O(z^4).
\]
Write $e_j=(\cos\phi_j,\sin\phi_j,0)$ and $r_j=\sqrt{1-z_j^2}=1-\tfrac12z_j^2+O(z^4)$, so
$X_j=r_je_j+z_je_3$. Since $\sum_je_j=0$, the centroid is
$\bar X=-\tfrac{1}{2N}\sum_jz_j^2e_j+O(z^4)$ at $\bar z=0$, and the uniform-weight part
of \eqref{eq:Ldot-exact} is
\[
Q_0=\frac{1}{N^2}\sum_{i,j}\bigl[z_iz_j-z_i^2\,X_i\cdot X_j\bigr]
=\bar z^2-\frac1N\sum_iz_i^2\,X_i\cdot\bar X
=\tfrac12\,G+O(z^6),
\qquad
G:=\Bigl|\frac1N\sum_iz_i^2e^{\mathrm{i}\phi_i}\Bigr|^2\ge0 .
\]
The weight correction, using $X_i\cdot X_j=c_{ij}+O(z^2)$, is
\[
Q_1=\frac{\beta}{N^2}\sum_{i,j}z_iz_j\bigl[z_iz_j-z_i^2c_{ij}\bigr]
=\frac{\beta}{N^2}\Bigl[\Bigl(\sum_iz_i^2\Bigr)^2-\sum_{i,j}z_i^3z_j\,c_{ij}\Bigr].
\]
The first sum is $(NL)^2$, contributing $\beta L^2$. In the second,
$\sum_jc_{ij}z_j=\cos\phi_i\sum_jz_j\cos\phi_j+\sin\phi_i\sum_jz_j\sin\phi_j$ vanishes
when the ripple has no tilt component; thus $\dot L=-2(Q_0+Q_1)=-2\beta L^2-G+O(L^3)$,
which is \eqref{eq:Ldot-ripple}. The geometric term $G$ is the squared first azimuthal
harmonic of $z^2$; it vanishes for a single mode $z_i=a\cos(m\phi_i)$, $m\ge2$, provided $2m\not\equiv\pm1\pmod N$, since $z^2$ has frequencies $0$ and $2m$ only. (For the first-harmonic profile $z_i=a\cos\phi_i$ on a sufficiently resolved grid, also $G=0$, and the second sum
equals $\tfrac{3}{16}N^2a^4=\tfrac34(NL)^2$, which gives $\dot L=-\tfrac12\beta L^2$.) For the tested mode $z_i=A\cos(2\phi_i)$ the harmonic cross
sum also vanishes,
\[
\sum_{i,j}z_i^3z_j\,c_{ij}=0,
\]
since $c_{ij}=\cos\phi_i\cos\phi_j+\sin\phi_i\sin\phi_j$ factorizes each term into
single-frequency ring averages $\sum_j\cos(k\phi_j)=0$ for
$k\not\equiv0\ (\mathrm{mod}\,N)$, and the average involving $z_j e_j$ vanishes for $N\ge4$. On a sufficiently resolved grid, for example $N\ge16$, the harmonics entering the next order do not alias; retaining that order gives
$\dot L=-2\beta L^2+3\beta L^3+O(L^4)$ for this mode. The correction carries the factor
$\beta$: at $\beta=0$ the weights are exactly uniform, the centroid of this profile vanishes to the order considered here. Since $L^3$ is negligible against
$L^2$ as $L\to0$, the leading-order decay law predicts a linear increase of $1/L$ with slope $2\beta$. This is the linearly neutral direction
of the symmetric-ring spectrum, with algebraic rather than exponential leading-order decay.

\smallskip
\emph{The general near-ring case.}
Here we use the two conditions of the statement. The thin strip $\zeta\le\zeta_0$ lets the
leading terms dominate the remainder below, and the balanced horizontal centroid is needed
because the uniform-weight part $Q_0$ contains the extra term
$-\bigl(\tfrac1N\sum_iz_i^2r_ie_i\bigr)\cdot\bar e$, $\bar e=\tfrac1N\sum_jr_je_j$, which has
no sign and contributes at most $2L|\bar e|\le2\eta L^2$ to $\dot L$; a bound $|\bar e|=O(L)$ alone is not
enough (for $z_i=a(\cos2t_i+\cos3t_i)$, $\phi_i=t_i-12a^2\sin t_i$, $\beta=1$, one finds
$|\bar e|\approx5.75L$ and $\dot L\approx+3.8L^2$). For a configuration with no tilt component but both $\bar z\ne0$ and nonzero spread, the same expansion, now with
$\bar X=\bar z\,e_3-\tfrac{1}{2N}\sum_jz_j^2e_j+O(z^4)$ and weights
$a_{ij}=\tfrac1N(1+\beta z_i(z_j-\bar z))+O(z^4)$, gives
\[
\dot L=-2\bar z^2+2\bar z\,\langle z^3\rangle-G-2\beta\,L\,(L-\bar z^2)+O(\zeta^2L^{2}),
\qquad \langle z^3\rangle=\tfrac1N\textstyle\sum_iz_i^3,\quad \zeta=\max_i|z_i| .
\]
On a rigid shift ($z_i\equiv\delta$) this is $-2L+2L^2$, the expansion of
\eqref{eq:Ldot-shift}, and at $\bar z=0$ it is \eqref{eq:Ldot-ripple}, where $\zeta^2$ is of order $L$. The only term
that can be positive is $2\bar z\langle z^3\rangle\le2|\bar z|\,\zeta L\le\bar z^2+\zeta^2L^2$, so
\[
\dot L\le-\bar z^2-2\beta\,L\,(L-\bar z^2)+O(\zeta^2L^2).
\]
If $\bar z^2\ge L/2$ the first term is at most $-L/2$; otherwise $L-\bar z^2\ge L/2$ and the
second is at most $-\beta L^2$, which exceeds the centroid term $2\eta L^2$ since $\eta<\beta/2$. Either way the negative part dominates once $\zeta\le\zeta_0$ is small,
so $\dot L\le0$ in the strip, with equality precisely when every $z_i=0$, i.e. on the
equator.

\medskip\noindent\textbf{Mean-field calculation.}
For measures, we test the continuity equation against squared height and then replace the discrete averages by integrals.
\emph{The exact identity.}
Let $\ell(x)=(\omega\cdot x)^2=z^2$, so $L[\mu_t] =\int_\Sph\ell\,d\mu_t$. Along the
continuity equation \eqref{eq:continuity} the chain rule gives
\[
\frac{d}{dt}L[\mu_t]=\int_\Sph\nabla_{\!\Sph}\ell\cdot \Vf_0[\mu_t]\,d\mu_t,
\]
with $\Vf_0[\mu_t](x)=-\Pp{x}\,w(x)$ the aligned symmetric field ($V=-\mathrm{Id}$),
whose barycentre is $w(x)$ above (the softmax weight is $a^0_{\mu_t}(x,y)\propto
e^{x\cdot \Ds y}=e^{\beta z(\omega\cdot y)}$). The surface gradient of $\ell$ is
$\nabla_{\!\Sph}\ell=\Pp{x}(2z\,e_3)$. Since $\Pp{x}$ is an orthogonal projection,
\[
\nabla_{\!\Sph}\ell\cdot \Vf_0
=\Pp{x}(2z\,e_3)\cdot(-\Pp{x} w)
=-2z\,(\Pp{x}e_3)\cdot w
=-2z\,\bigl[w_3-z\,(x\cdot w)\bigr],
\]
where the last step uses $\Pp{x}e_3=e_3-z\,x$ so
$(\Pp{x}e_3)\cdot w=w_3-z\,(x\cdot w)$. Integrating against $\mu_t$ yields the identity. No
near-equator expansion has been used, and only $V=-\mathrm{Id}$ and the projection
$\Pp{x}$ enter, so \eqref{eq:Ldot-mf-exact} holds verbatim for
$L_\nu[\mu]=\int_\Sph(\nu\cdot x)^2\,d\mu$ about any fixed axis $\nu$.

\smallskip
\emph{The two channels.}
The near-equator expansion repeats the finite-$N$ computation above with the empirical sums replaced by $\mu_t$-integrals. Writing
$\bar z=\int z\,d\mu_t$ and expanding the barycentre weight
$e^{\beta z(\omega\cdot y)}=1+\beta z(\omega\cdot y)+O(z^2)$:

\emph{(i) Rigid shift.} If $\mu_t$ is the uniform law on the latitude circle at
height $\delta$, then $z\equiv\delta$, $\bar z=\delta$, $L=\delta^2$, and the weight
is constant ($a^0$ uniform), so $w$ is the circle centroid $(0,0,\delta)$ and
$x\cdot w=\delta z=\delta^2$. Then \eqref{eq:Ldot-mf-exact} gives
\[
\dot L=-2\int\delta\bigl[\delta-\delta\cdot\delta^2\bigr]\,d\mu_t
=-2\delta^2(1-\delta^2)=-2L(1-L),
\]
exponential drain $L\sim e^{-2t}$---identical to the finite-$N$ shift channel.

\emph{(ii) Zero-sum ripple.} If $\bar z=0$, the uniform-weight part of
\eqref{eq:Ldot-mf-exact} reduces, as above, to the geometric term
$-G$, and the $O(\beta)$ weight correction gives $-2\beta L^2$, so
$\dot L=-2\beta L^2-G+O(L^3)$ when the profile has a uniform azimuthal marginal and no tilt component. For the $z\propto\cos2\phi$ profile $G=0$ and the $O(L^3)$ term
equals $+3\beta L^3$, so the cubic law $-2\beta L^2$ governs the late-time decay and
$1/L$ is asymptotically linear with slope $2\beta$.

\smallskip
\emph{Sign and equality set.}
Both channels are nonpositive for $\beta>0$, and the mixed near-equator case is
nonpositive as well for measures in the thin strip with balanced horizontal centroid, by the
same estimate as in the general case above. Hence
$\dot L\le0$ there. Equality forces $z=0$ $\mu_t$-a.e., i.e. $\mu_t$ is supported on the
equator; conversely every equatorial measure has $\dot L=0$. Thus
$\{\dot L=0\}$ is exactly the set of equatorial measures, which is the target set for the invariance argument below.
\end{proof}

\paragraph{Instability at the poles.}\phantomsection\label{calc:poles}
We look for a displacement that grows away from each polar equilibrium. Separating the motion of a cluster's center from the relative motion of its tokens exposes an unstable direction even when both poles are occupied.
For $N\ge3$, $\eps=0$, $\Ds=\diag(0,0,\beta)$ and $V=-\mathrm{Id}$, the polar configurations are equilibria. Linearize at the north pole in tangent coordinates
$X_i=(u_i,\sqrt{1-|u_i|^2})$, $u_i\in\R^2$ small. The heights are
$z_i=1-\tfrac12 |u_i|^2+O(|u|^4)$, so the scores
$X_i\cdot \Ds X_j=\beta z_iz_j=\beta+O(|u|^2)$ are equal to leading order and the
softmax weights are uniform, $a_{ij}=\tfrac1N+O(|u|^2)$. The attention force is then
the cloud centroid,
\[
\sum_ja_{ij}X_j=(\bar u,\,1)+O(|u|^2),
\qquad \bar u:=\frac1N\sum_ju_j.
\]
With $V=-\mathrm{Id}$ the velocity is $\dot X_i=-\Pp{X_i}(\bar u,1)$. Projecting
out the radial part and reading off the horizontal (tangent) component, the two sign
sources---the $-\mathrm{Id}$ and the tangential projection at a near-polar point---combine to give
\[
\dot u_i=u_i-\bar u+O(|u|^2).
\]
The linear map $u\mapsto u-\bar u$ is $+1$ on the $2(N-1)$-dimensional space of
relative displacements $u_i-\bar u$ and $0$ on the $2$-dimensional rigid-translation
mode $\bar u$, with no stable directions; the same computation applies at the south pole.

For an antipodal split, a token near $e_3$ gives weight
$w_+=n_+e^{\beta}/(n_+e^{\beta}+n_-e^{-\beta})$ to the north cluster and $w_-=1-w_+$ to
the south cluster, up to $O(|u|^2)$. Its attention force is
$(w_+\bar u_++w_-\bar u_-,\,w_+-w_-)+O(|u|^2)$, with $\bar u_\pm$ the mean displacements
of the two clusters in their tangent coordinates, so
$\dot u_i=c_+u_i-(w_+\bar u_++w_-\bar u_-)+O(|u|^2)$ with $c_+=w_+-w_-$. A zero-sum
displacement inside the north cluster leaves both means unchanged and therefore grows at
rate $c_+$; the same holds at the south cluster with $c_-$. The larger cluster has
$c>0$ (and at least two tokens when $N\ge3$), so the split has an unstable direction;
the smaller cluster can have $c<0$, and the modes that move the clusters relative to
each other can also be stable, so in general the split is a saddle rather than a source.
One stable direction is explicit: averaging the linearized equations over each cluster gives
$\tfrac{d}{dt}(\bar u_++\bar u_-)=\lambda_{\mathrm{mean}}(\bar u_++\bar u_-)$ with
\[
\lambda_{\mathrm{mean}}=-\Bigl(\frac{n_-e^{-\beta}}{n_+e^{\beta}+n_-e^{-\beta}}+\frac{n_+e^{-\beta}}{n_-e^{\beta}+n_+e^{-\beta}}\Bigr)<0,
\]
which is $-0.036$, $-0.073$ and $-0.144$ for the splits $5/5$, $2/8$ and $1/9$ at $\beta=2$,
matching the negative eigenvalue of the numerical Jacobian; positive eigenvalues are present
in each case. For a heavily unbalanced split the minority cluster can also have $c<0$, so its
internal directions are stable too.

Every polar equilibrium therefore has at least one eigenvalue with positive real part. By the
center-stable manifold theorem, the set of initial data whose trajectories stay near it lies in a
submanifold of positive codimension, and the full stable set is a countable union of preimages of
such sets under the flow, so it has Lebesgue measure zero in $(S^2)^N$. From a.e.\ initial data
the flow does not converge to a polar equilibrium. This does not by itself prove attraction to the equator.

\begin{proposition}[Finite-time stability of the aligned ring]\label{prop:finite-time}
Let $\Ds=\diag(0,0,\beta)$, $V=-\mathrm{Id}$, $\omega=e_3$, $0<\eps\le1$ and $N\ge3$. Write
$Y\in\R^{2N}$ for the deviation of the azimuths and heights of the tokens from the uniform ring
rotating at its rate $\Omega_N(\eps)$, measured in the co-rotating frame. There are $C>0$,
independent of $N$, $\beta$ and $\eps$, and $K>0$, depending on $N$ and $\beta$, such that for every
$\tau>0$: if $|Y(0)|\le\eps^2/(4K\tau e^{2C\tau})$ and $|Y(0)|\le\tfrac12e^{-C\tau}$, then
\[
|Y(t)|\le2\,e^{C\eps^2t}\,|Y(0)|\le2\,e^{C\tau}\,|Y(0)|\qquad\text{for }0\le t\le\tau/\eps^2 .
\]
In addition, a sufficiently small rigid latitude shift of the equally spaced ring
relaxes exponentially for sufficiently small $\eps$.
\end{proposition}

\begin{proof}
To show that a small perturbation stays small for times of order $\eps^{-2}$, we follow it in the frame rotating with the ring. The spectrum bounds the linear growth, and a quadratic remainder estimate controls the accumulated nonlinear error. We then evaluate a rigid latitude shift directly.
The ring is a relative equilibrium (Proposition~\ref{prop:oop-spectrum}), and the field commutes
with rotations about $e_3$, so in the co-rotating frame $\dot Y=JY+R(Y)$ with a constant matrix
$J$ and a smooth remainder with $R(0)=0$, $DR(0)=0$; hence $|R(Y)|\le K|Y|^2$ for $|Y|\le1$, with
$K$ uniform in $\eps\le1$. The reflection $z\mapsto-z$ commutes with the flow, so $J$ is block
diagonal, and its in-plane and out-of-plane blocks are circulant
(Propositions~\ref{prop:oop-spectrum} and~\ref{prop:inplane-spectrum}). Circulant matrices are
normal, so $J$ is normal and $\|e^{Jt}\|=e^{s t}$ for $t\ge0$, where $s$ is the largest real part
of an eigenvalue of $J$. By the two propositions, the out-of-plane eigenvalues have real part at
most $I_2(\kappa)/I_0(\kappa)\le\kappa^2/8$; the in-plane ones are $0$ for $m=0$, negative for $m=1$,
imaginary for even $m$, and $O(\kappa^2)$ for odd $m\ge3$, uniformly in $m$, since every Fourier
coefficient entering \eqref{eq:inplane-eigen} is then a sum of $\kappa\,c_n$ with $n\ge1$ or of $c_n$
with $n\ge2$, and $|c_n|=I_n(\kappa)$. At finite $N$ every $c_n$ is replaced by its alias sum $\sum_jc_{n+jN}$. Out of the plane the correction to mode $m$ is of order
$(\kappa/2)^{N-\max(|m|,1)}/(N-\max(|m|,1))!$ (Proposition~\ref{prop:oop-spectrum}), which
over the discrete modes $|m|\le\lfloor N/2\rfloor$ is $O(\kappa^{\max(\lceil N/2\rceil,2)})\le C\kappa^2$ for $N\ge3$. In the plane, an alias can change the parity of an index only for odd $N$, and for $N\ge3$ every alias that contributes a real part to a mode $m\notin\{0,\pm1\}$ has index of absolute value at least $2$, or at least $1$ with a factor $\kappa$, so these real parts are $O(\kappa^2)$ uniformly in $m$ and $N$; $\mu_{\pm1}$ stays near $-\tfrac12$. Hence $0\le s\le C\kappa^2=C\eps^2$.

Let $a=|Y(0)|$, $T=\tau/\eps^2$, and let $t_1\le T$ be the largest time with $|Y|\le2e^{C\tau}a$ on
$[0,t_1]$; this bound is at most $1$. Variation of constants on $[0,t_1]$ gives
\[
|Y(t)|\le e^{st}a+\int_0^te^{s(t-r)}K|Y(r)|^2dr
\le e^{C\tau}a\Big(1+\frac{\tau}{\eps^2}\,4K e^{2C\tau}a\Big)\le 2e^{C\tau}a ,
\]
with strict inequality in the last step unless $a$ equals its bound; by continuity $t_1=T$. Repeating
the estimate with $e^{st}\le e^{C\eps^2t}$ kept inside gives the first inequality. The phase mode
(eigenvalue $0$) is a rotation of the ring, itself a relative equilibrium, so the bound does not
claim that the phase returns.

\emph{Rigid latitude shifts.}
For a rigid latitude shift, equal spacing is preserved and the height follows a scalar equation.
Let the vertices be equally spaced at common height $z$. Rotation about $e_3$ permutes the vertices, so they retain equal heights and equal angular spacing. Their symmetric scores are all $\beta z^2$ and cancel in the softmax. Write $\phi_i$ for their azimuths and $q=\eps(1-z^2)$. The remaining weights are proportional to $e^{q\sin(\phi_i-\phi_j)}$. Since $X_i\cdot X_j=z^2+(1-z^2)\cos(\phi_i-\phi_j)$, the height equation reduces to
\[
\dot z=-z(1-z^2)\bigl(1-C_N(q)\bigr),
\qquad C_N(q)=\sum_j a_{ij}\cos(\phi_i-\phi_j),
\]
The cosine has average zero at $q=0$. By continuity, $1-C_N(q)$ is bounded below by a positive constant for small $\eps$, uniformly in $z$ near zero for fixed $N$. The common height therefore decays exponentially.
Here $C_N$ is evaluated with the weights at coupling $q$ (see \eqref{eq:CN}).
\end{proof}

Numerically, the finite-difference Jacobian at $N\in\{12,60,200\}$ and $\eps\in\{0.1,0.3,0.6,1\}$ is
normal to $10^{-9}$, and its largest real part is $\mu_3$, between $0.14\,\eps^2$ and $0.19\,\eps^2$
(so $C=3/16$ suffices for $\eps\le1$), independently of $N$. For small $N$ aliasing changes the constant but not the order: the largest real part is $0$, $0.25\,\eps^2$, $0.19\,\eps^2$ and $0.37\,\eps^2$ for $N=3,4,5,6$ at $\eps\le0.3$.

\paragraph{Latitude shifts and height ripples.}\phantomsection\label{rem:L-scope}
The height function $L$ controls latitude motion, but not equally for every
pattern. A rigid latitude shift (all heights equal) is restored at an $O(1)$ rate.
A zero-sum height ripple (some tokens raised, others lowered, $\langle z\rangle=0$) is
restored at $\eps=0$ only through the cubic law $\dot L=-2\beta L^2$ of
Lemma~\ref{lem:Ldot}, with no linear term, so an $O(\eps^2)$ effect can overturn it.
The out-of-plane $m=2$ mode of Proposition~\ref{prop:oop-spectrum} is such a ripple,
and it grows; $L$ registers this growth ($L=a^2/2$ for $z_i=a\cos2\phi_i$).
The finite-time bound should therefore be read as ``$\mathcal{M}_0$ is stable
in latitude on time scales of order $1/\eps^2$,'' made precise by
Proposition~\ref{prop:finite-time}, not as asymptotic stability. At small $\eps$ the two time scales separate cleanly: latitude relaxes
at $O(1)$ rate while the buckle grows at $O(\eps^2)$, so for $t\ll 1/\eps^2$ sufficiently small disturbances remain close to the rotating ring under the hypotheses of the finite-time bound; the
buckling dominates only at larger $\eps$ or over the horizon $t\gtrsim 8/\eps^2$.
Beyond this horizon, the linear growth $2\lambda_2L$ and the cubic restoring term
give $\dot L\approx2\lambda_2L-2\beta L^2$, which would level off at
$L\approx\lambda_2/\beta$. In simulations ($N=60$--$1000$, $\eps=0.1$--$0.3$, up to
$t=5000$) a zero-sum ripple does first level off near this value, independently of
$N$, but only for a while: $L$ keeps creeping upward (to $1.2$--$1.9$ times
$\lambda_2/\beta$ by $t=5000$), and from a slightly perturbed ring (random
displacements of size $10^{-6}$) the in-plane $m=3$ mode of
Proposition~\ref{prop:inplane-spectrum} takes over (by $t\approx2500$ at $\eps=0.2$
and $t\approx1500$ at $\eps=0.3$) and the tokens gather into the rotating triangle
of Observation~\ref{prop:triangle-selection}.

\paragraph{Tilted rings.}
How can a tilted ring form if every great circle is invariant? Invariance determines the plane once all tokens lie in it. To understand the observed tilt, we must also consider the motion before the tokens become coplanar.
The chain-rule identity in Lemma~\ref{lem:Ldot} applies to the squared height $L_\nu$ about any fixed normal $\nu$. Proposition~\ref{prop:planar-invariance} gives the stronger geometric fact for a formed ring: if all tokens are in $\nu^\perp$, their velocities stay in that plane for every $\eps$. In particular, tilting $\omega$ cannot turn an exactly equatorial initial configuration out of the equator.

For a cloud still spread over the sphere, the calculation in Theorem~\ref{thm:obstruction} suggests a mechanism for acquiring tilt. A rotational component about $\omega$ turns a normal initially along $e_3$ toward $\omega\times e_3$. This gives a first-order explanation of the tilt measured during formation (see the \hyperref[rem:tilt]{tilt measurements}). Once a plane forms, invariance fixes its normal. This is a leading-order description of the geometry, not a nonlinear stability estimate on times $t\ll\eps^{-2}$. Establishing a formation law from general initial data would require control of the approach to the plane.

\paragraph{Tilt in the simulations.}\phantomsection\label{rem:tilt}
The direction and size of the tilt are not proved; we measure them. With the skewed $A$, $N=400$ and three random starts, the normal moves toward $\omega\times e_3$ in every run, and the tilt grows approximately linearly in $\eps$ (tilt$/\eps$ between $108$ and $134$ degrees for $\eps\le0.04$). At $\eps=0.1$ it is $8.3$--$10.5^\circ$ from a random start but only about $1.8^\circ$ from a start near the ring, and the settled heights $e_3\cdot X_i$ correlate with $e_3\cdot(\omega\times X_i)$ at $0.8$--$0.9$ from random starts. In the mean-field runs the height function $L_{\nu_\eps}$ decreases monotonically (worst per-step rise $\le O(\eps^2)$), and the measured rotation rate about $\omega$ persists at a stable rate $\dot\theta/\eps\to c$.

\paragraph{Mean-field dynamics and limits of the stability estimate.}\phantomsection\label{calc:mf-stability}
For the mean-field description, we first need a unique flow of measures. To establish it, we verify that the velocity is Lipschitz both in a token's position and in the distribution of the other tokens. These two bounds let us apply the characteristic-flow stability theorem.
The kernel $e^{x\cdot Dy}$ is smooth on the compact $\Sph\times\Sph$ and bounded below by $e^{-\|D\|}>0$, so the softmax denominator $\int e^{x\cdot Dy}\,d\mu(y)\ge e^{-\|D\|}$ never vanishes. The numerator $\int e^{x\cdot Dy}\,Vy\,d\mu(y)$ and the denominator are smooth and bounded in $x$, with $x$-derivatives controlled by $\|D\|$; both are $W_1$-Lipschitz in $\mu$ because $y\mapsto e^{x\cdot Dy}Vy$ and $y\mapsto e^{x\cdot Dy}$ are Lipschitz test functions (Kantorovich duality). Since the denominator is bounded below and $\Pp{x}$ is smooth, the quotient---hence $\Vf[\mu]$---inherits these bounds: it is bounded, Lipschitz in $x$ uniformly in $\mu$, and $W_1$-Lipschitz in $\mu$, with constants depending on $\|D\|$ and $\|V\|$. These are exactly the hypotheses of the Dobrushin/Neunzert stability theory for Vlasov-type continuity equations, which yields existence, uniqueness, and $W_1$-stability of the measure solution as the pushforward of the Cauchy--Lipschitz characteristic flow. Since $W_1$ metrizes narrow convergence on the compact $\Sph$ (as do $W_2$ and $W_{m,2}$), $t\mapsto\mu_t$ is narrowly continuous.

At $\eps=0$, we use height dissipation to locate the limit points of trajectories that remain in the region of Lemma~\ref{lem:Ldot}. We then evaluate the first-order height velocity on the equator to see what the perturbative calculation adds.
The preceding Lipschitz estimate gives a continuous semiflow of measures. On a trajectory that stays in the thin strip, has no tilt component, and satisfies the horizontal-centroid bound of Lemma~\ref{lem:Ldot}, $L[\mu]$ decreases at $\eps=0$. Its derivative can vanish only on measures supported on the equator. The space of probability measures on the sphere is narrowly compact, and the equatorial measures form an invariant set. LaSalle's principle therefore places all limit points of such a trajectory in that set.

For $\eps>0$, consider first a measure supported on the equator. Its attention average is horizontal there, as is the tangent projection of that average. Thus the height velocity vanishes on its support. A uniform equatorial distribution carries the tangential drift of Proposition~\ref{prop:drift}. Away from the equator, nonuniform azimuthal density can contribute an $O(\eps L)$ term to $\dot L$. The on-equator calculation gives the leading-order motion, while control of a whole neighborhood on the $\eps^{-2}$ time scale would require an estimate of that term. Proposition~\ref{prop:finite-time} supplies a nonlinear estimate for the aligned finite-particle system.

To examine motion near a tilted plane, we measure height from that plane. This gives an exact identity for the height derivative and a leading-order comparison with the aligned calculation.
Set $L_\nu[\mu]=\int_\Sph(\nu\cdot x)^2\,d\mu$ for a fixed unit normal $\nu$. Testing the continuity equation against $(\nu\cdot x)^2$ gives the chain-rule identity of Lemma~\ref{lem:Ldot} with all height components taken along $\nu$. In particular, mass initially in $\nu^\perp$ remains there because the projected attention average is tangent to the same plane.

For a formed ring with $\nu=\nu_\eps=e_3+O(\eps)$, its rotation takes place in $\nu_\eps^\perp$. The comparison with the aligned calculation gives a leading-order description of motion on the plane, not a persistence bound in a whole neighborhood. Changing the height coordinate leaves $\Ds$ fixed. A quantitative stability estimate about the tilted plane would therefore also have to bound the off-plane terms for that $\Ds$.

\begin{proof}[Proof of Theorem~\ref{thm:limitcycle}]
We establish rotation by evaluating the field on the ring itself. We then control
nearby finite-particle trajectories in the rotating frame and distinguish this
quantitative estimate from the leading-order discussion for measures and tilted planes.

On the uniform equator the symmetric scores vanish. The second moment of the ring
projects the first-order field onto the unit tangent, with coefficient
$(\omega\cdot e_3)/2$ at every vertex, as in the proof of
Proposition~\ref{prop:drift}. The exact phase equation in
Proposition~\ref{prop:phase-model} gives a constant angular velocity on an equally
spaced ring. Thus (i) follows.

For (ii), Proposition~\ref{prop:finite-time} gives both exponential relaxation
of a rigid latitude shift and the nonlinear estimate in the co-rotating frame.
In particular, choosing the initial threshold to satisfy the two inequalities
in that proposition gives the claimed $c_\tau\eps^2$ neighborhood. The spectra
in Appendix~\ref{app:spectrum} describe the slower linear instabilities; the
finite-time estimate makes no claim of asymptotic attraction.

For (iii), the uniform equatorial measure has constant tangential velocity
by rotation invariance of the equatorial phase kernel. It is therefore a
stationary measure with a nonzero current when $\omega\cdot e_3\ne0$ and
$\eps\ne0$. The height calculation and the discussion of tilted planes and
measures above describe the corresponding leading-order geometry; they do not
supply a quantitative neighborhood estimate at the level of measures.
\end{proof}

\paragraph{What remains open.} A possible route to a global proof that the flow reaches the rotating triangle of Observation~\ref{prop:triangle-selection} is to find a quantity that decreases along the whole flow. The height function $L$ does so only near $\mathcal{M}_0$: far from the ring, the $V=-\mathrm{Id}$ flow first spreads a concentrated cloud away from the poles (see the polar calculation above), which can raise $L$. None of the simple candidates we tested, namely $L$, the symmetric energy $\mathcal{E}_0$, the polarization $|\!\int_\Sph x\,d\mu|^2$ and their convex combinations, decreases along every trajectory.

\subsection{The ring as a phase model}\label{app:phase-model}
\begin{proof}[Proof of Proposition~\ref{prop:phase-model}]
To obtain a closed equation for the phases, we evaluate the attention scores on the equator and project each velocity onto the tangent to the circle.
The equator is invariant by Proposition~\ref{prop:planar-invariance}. For equatorial tokens
$X_i\cdot\Ds X_j=0$ and, with $Ax=\omega\times x$,
$X_i\cdot AX_j=\omega\cdot(X_j\times X_i)=(\omega\cdot e_3)\sin(\phi_i-\phi_j)$, so the weights are
$a_{ij}=e^{\kappa\sin\phi_{ij}}/\sum_ke^{\kappa\sin\phi_{ik}}$, and only $\omega\cdot e_3$ enters. The
azimuthal component of $\dot X_i=-\Pp{X_i}\sum_ja_{ij}X_j$ along $(-\sin\phi_i,\cos\phi_i,0)$ is
$-\sum_ja_{ij}\sin(\phi_j-\phi_i)=\sum_ja_{ij}\sin\phi_{ij}$. At $\kappa=0$ this is the Kuramoto
model with the sign of the coupling reversed, $\dot\phi_i=\tfrac1N\sum_j\sin(\phi_i-\phi_j)$, which
pushes phases apart; for $\kappa\neq0$ the weight of $j$ in the equation of $i$ is
$e^{\kappa\sin\phi_{ij}}$ and that of $i$ in the equation of $j$ is $e^{-\kappa\sin\phi_{ij}}$, so the
coupling is not reciprocal. The expansion of the kernel follows from
$e^{\kappa\sin\psi}=1+\kappa\sin\psi+O(\kappa^2)$ and $\sin^2\psi=\tfrac12(1-\cos2\psi)$. In the
mean-field limit the phase density $\rho_t$ on the circle solves
$\partial_t\rho+\partial_\phi(\rho\,v)=0$ with
$v(\phi)=\int e^{\kappa\sin(\phi-\psi)}\sin(\phi-\psi)\,\rho(\psi)\,d\psi\big/\!\int e^{\kappa\sin(\phi-\psi)}\rho(\psi)\,d\psi$.
\end{proof}
The in-plane spectrum of Proposition~\ref{prop:inplane-spectrum} and the in-plane blocks of
Propositions~\ref{prop:kstab} and~\ref{prop:unequal} are linearizations of this phase model.

\subsection{Spectrum of the rotating ring}\label{app:spectrum}
These statements are deferred from Section~\ref{sec:beyond}.

\begin{proposition}[Out-of-plane spectrum at the rotating ring]\label{prop:oop-spectrum}
Let $\Ds=\operatorname{diag}(0,0,\beta)$, $V=-\mathrm{Id}$, and let $A$ be
antisymmetric with dual axis $\omega$ ($Ax=\omega\times x$); write
$\kappa:=\eps\,(\omega\cdot e_3)$. The uniform equatorial ring is an exact
rotating relative equilibrium of \eqref{eq:particle-ode} for every $\eps$, and in
the co-rotating frame the out-of-plane (latitude) block of its Jacobian is the
circulant matrix $J^{\mathrm{oop}}_{ij}=-a_{ij}+C_N(\kappa)\,\delta_{ij}$, with $a_{ij}$ and
$C_N$ defined by
\begin{equation}\label{eq:CN}
 C_N(\kappa)=\sum_j a_{ij}\cos\psi_{ij},\qquad
 a_{ij}=\frac{e^{\kappa\sin\psi_{ij}}}{\sum_k e^{\kappa\sin\psi_{ik}}},
 \qquad \psi_{ij}=2\pi(i-j)/N.
\end{equation}
The coefficient is independent of $i$ and is
$O((\kappa/2)^{N-1}/(N-1)!)$, with $C_\infty(\kappa)=0$ in the mean-field limit. Its
eigenvalues, indexed by azimuthal wavenumber $m\in\Z$, $|m|\le\lfloor N/2\rfloor$, are
\begin{equation}\label{eq:oop-eigen}
\lambda_m(\eps)\;=\;-\,(-\mathrm{i})^{m}\,\frac{I_m(\kappa)}{I_0(\kappa)}
\;+\;O\!\Big(\tfrac{(\kappa/2)^{N-\max(|m|,1)}}{(N-\max(|m|,1))!}\Big),
\end{equation}
exact in the mean-field limit, where $I_m$ is the modified Bessel function of the
first kind. The spectrum is independent of $\beta$. In the mean-field limit, for $\kappa\neq0$
\[
\operatorname{Re}\lambda_m=
\begin{cases}
-\,I_m(\kappa)/I_0(\kappa)<0, & m\equiv 0 \ (\mathrm{mod}\ 4),\\
0, & m \text{ odd},\\
+\,I_m(\kappa)/I_0(\kappa)>0, & m\equiv 2 \ (\mathrm{mod}\ 4).
\end{cases}
\]
\end{proposition}

\begin{proof}
To find which height perturbations grow, we linearize the height equation at the flat ring. Each vertex then sees the same weights up to a cyclic shift, so a discrete Fourier transform gives the growth rate of each mode.

First compute the restoring coefficient $C_N$. Its two first-harmonic contributions cancel, and the higher harmonics that survive sampling on $N$ vertices give the finite-$N$ error.
Write $w(\psi)=e^{\kappa\sin\psi}$ and use the Jacobi--Anger expansion
$e^{\kappa\sin\psi}=\sum_{k\in\Z}I_k(\kappa)\,e^{\mathrm{i}k(\psi-\pi/2)}$, so the
$k$-th Fourier coefficient of $w$ is $c_k=I_k(\kappa)e^{-\mathrm{i}k\pi/2}$. On the
uniform grid the discrete sums obey the aliasing identity
$\sum_j e^{\mathrm{i}L\phi_j}=N\,[\,L\equiv0\ (\mathrm{mod}\ N)\,]$. Writing
$\cos\psi=\tfrac12(e^{\mathrm{i}\psi}+e^{-\mathrm{i}\psi})$ and
$\widehat w_L:=\sum_j w(\psi_j)e^{\mathrm{i}L\psi_j}=N\sum_{m}c_{-L+mN}$, the
numerator of $C_N$ is $\tfrac12(\widehat w_{1}+\widehat w_{-1})$ and the
denominator is $\widehat w_0$. Since $c_{\pm1}=\mp\mathrm{i}\,I_1(\kappa)$ are
purely imaginary and enter $\widehat w_{1}+\widehat w_{-1}$ with opposite signs,
the leading ($m=0$) terms cancel; the first surviving contribution is the alias
$c_{\pm1\mp N}$, of size $I_{N-1}(\kappa)$. Hence
$C_N(\kappa)=O(I_{N-1}(\kappa)/I_0(\kappa))=O((\kappa/2)^{N-1}/(N-1)!)$, which
vanishes as $N\to\infty$.

\emph{Linearized height equation.}
On the flat ring the symmetric scores $X_i\cdot\Ds X_j=\beta z_iz_j$ vanish and the
antisymmetric contribution to the score is $\eps X_i\cdot AX_j=\eps\,\omega_3\sin\psi_{ij}+O(z)$. When
$\omega_\perp=(\omega_1,\omega_2,0)=0$ the correction is $O(z^2)$ (both $\beta z_iz_j$ and the
geometric factors $\sqrt{1-z^2}$ are quadratic), so $a_{ij}=e^{\kappa\sin\psi_{ij}}/Z+O(z^2)$. When
$\omega_\perp\neq0$ the score has the linear term $\eps\,\omega_\perp\cdot(z_i\,e_j\times e_3+z_j\,e_3\times e_i)$,
so $a_{ij}$ has an $O(z)$ part; it drops out of the linearization because it multiplies
$z_j-(X_i\cdot X_j)z_i$, which vanishes at $z=0$, and $\partial\dot z/\partial\phi=0$ at $z=0$
by Proposition~\ref{prop:planar-invariance}. The
normaliser $Z$ is $i$-independent on the uniform ring, so all vertices rotate at a
common rate: the ring is an exact relative equilibrium and, being planar, has
$\dot z_i\equiv0$. Linearising the exact height identity \eqref{eq:Ldot-exact} in
the form $\dot z_i=-\sum_j a_{ij}[z_j-(X_i\cdot X_j)z_i]$ with
$X_i\cdot X_j=\cos\psi_{ij}+O(z^2)$ gives
$\dot z_i=-\sum_j a_{ij}z_j+C_N(\kappa)\,z_i$, where $C_N$ is the coefficient in \eqref{eq:CN}. The matrix $-a_{ij}$ is circulant; its eigenvector
$z_j=e^{\mathrm{i}m\phi_j}$ has eigenvalue $-\tfrac1Z\sum_l
e^{\kappa\sin\psi_l}e^{-\mathrm{i}m\psi_l}$ (since $e^{\mathrm{i}m\phi_j}=e^{\mathrm{i}m\phi_i}e^{-\mathrm{i}m\psi_{ij}}$), which by Jacobi--Anger equals
$-(-\mathrm{i})^m I_m(\kappa)/I_0(\kappa)$ in the mean-field limit and up to the
aliasing correction at finite $N$: the leading alias of the $m$-th coefficient is
$c_{m-\operatorname{sgn}(m)N}$, of size $I_{N-|m|}(\kappa)$, and for $m=0$ it is $I_{N-1}(\kappa)$
as in the restoring-coefficient calculation. The diagonal term $C_N(\kappa)$ contributes a correction of
size $I_{N-1}(\kappa)/I_0(\kappa)$. No step used
$\beta$, which enters at $O(z^2)$, i.e.\ cubic order in the height equation.
\end{proof}

\begin{proposition}[In-plane spectrum at the rotating ring]\label{prop:inplane-spectrum}
Let $\Ds=\operatorname{diag}(0,0,\beta)$, $V=-\mathrm{Id}$, let $A$ have dual axis
$\omega$, and set $\kappa=\eps\,(\omega\cdot e_3)$. Write $g(\psi)=e^{\kappa\sin\psi}$
and $G(\psi)=\sin\psi\,e^{\kappa\sin\psi}$, with $\widehat f(m)$ the $m$-th Fourier
coefficient of $f$. At the uniform rotating ring, the in-plane (azimuthal) block
of the Jacobian is diagonalised by the Fourier modes $u_j=e^{\mathrm{i}m\phi_j}$
with eigenvalues, in the mean-field limit,
\begin{equation}\label{eq:inplane-eigen}
\mu_m(\eps)=\frac{\big[\widehat{G'}(0)-\widehat{G'}(m)\big]-\Omega\big[\widehat{g'}(0)-\widehat{g'}(m)\big]}{\widehat g(0)},
\qquad \Omega=\frac{\widehat G(0)}{\widehat g(0)},
\end{equation}
where, with $c_n=I_n(\kappa)(-\mathrm{i})^n$,
$\widehat g(m)=c_m$,
$\widehat{g'}(m)=\tfrac{\kappa}{2}(c_{m-1}+c_{m+1})$,
$\widehat G(m)=\tfrac{1}{2\mathrm{i}}(c_{m-1}-c_{m+1})$, and
$\widehat{G'}(m)=\tfrac12(c_{m-1}+c_{m+1})+\tfrac{\kappa}{4\mathrm{i}}(c_{m-2}-c_{m+2})$.
At finite $N$ each $c_n$ is replaced by its alias sum $\sum_jc_{n+jN}$. In the mean-field limit, equivalently, in terms of the out-of-plane eigenvalues \eqref{eq:oop-eigen},
\begin{equation}\label{eq:inplane-bessel}
\mu_m(\eps)=-m\,(-\mathrm{i})^{m-1}\,\frac{d}{d\kappa}\Big(\frac{I_m(\kappa)}{I_0(\kappa)}\Big)=\mathrm{i}m\,\frac{d\lambda_m}{d\kappa}.
\end{equation}
The spectrum is independent of $\beta$. In the mean-field limit, for every $\kappa\neq0$, $\mu_m$ is purely
imaginary for even $m$ (an oscillation, with no growth or decay) and real for odd
$m$. Among the odd modes, the rigid translation $m=1$ has $\mu_1=-\tfrac12+O(\kappa^2)$
(stable), $\mu_m=O(\kappa^{m-1})$ for odd $m\ge5$, and the mode $m=3$ has
\begin{equation}\label{eq:mu3}
\mu_3(\eps)=\tfrac{3}{16}\,\kappa^{2}+O(\kappa^{4})>0.
\end{equation}
\end{proposition}

\begin{proof}
To find how a perturbation changes the spacing between tokens, we differentiate the phase equation on the ring, including its softmax denominator. Fourier modes diagonalize the resulting equation and identify the growing three-fold mode at small $\kappa$ in the mean-field limit.
On the flat ring the tangential velocity is $\dot\phi_i=\sum_j a_{ij}\sin\psi_{ij}
=[\sum_jG(\psi_{ij})]/[\sum_jg(\psi_{ij})]$ with $\psi_{ij}=\phi_i-\phi_j$.
Perturbing $\phi_i\mapsto\phi_i+u_i$ gives $\psi_{ij}\mapsto\psi_{ij}+(u_i-u_j)$;
linearising the quotient and using that $\sum_jG(\psi_{ij})$ and $\sum_jg(\psi_{ij})$
are $i$-independent on the uniform ring yields
$\dot u_i=\big[\sum_jG'(\psi_{ij})(u_i-u_j)-\Omega\sum_jg'(\psi_{ij})(u_i-u_j)\big]/\widehat g(0)$.
Both sums are convolutions, so $u_j=e^{\mathrm{i}m\phi_j}$ is an eigenvector with
eigenvalue \eqref{eq:inplane-eigen}. The Jacobi--Anger expansion gives
$\widehat g(m)=c_m$; the stated formulas for $\widehat{g'},\widehat G,\widehat{G'}$
follow by writing $\cos\psi$, $\sin\psi$, and $\cos\psi\sin\psi=\tfrac12\sin2\psi$
in exponentials and shifting indices, using $G'=\cos\psi(1+\kappa\sin\psi)g$.
Using $\widehat{g'}(m)=\mathrm{i}m\,c_m$, $\widehat{G'}(m)=\mathrm{i}m\,\widehat G(m)$ and
$\tfrac12(I_{m-1}+I_{m+1})=I_m'$, \eqref{eq:inplane-eigen} simplifies to
\eqref{eq:inplane-bessel}. Since $I_m(\kappa)/I_0(\kappa)=(\kappa/2)^m/m!+O(\kappa^{m+2})$, this gives
$\mu_1=-\tfrac12+O(\kappa^2)$, $\mu_3=\tfrac{3}{16}\kappa^2+O(\kappa^4)$ and $\mu_m=O(\kappa^{m-1})$. For the parity statement, note
that $c_{-n}=(-1)^nc_n$, with $c_n$ real for even $n$ and imaginary for odd $n$.
Hence $\widehat g(0)=I_0(\kappa)$ and $\Omega=I_1(\kappa)/I_0(\kappa)$ are real, and
$\widehat{g'}(0)=\widehat{G'}(0)=0$. For even $m$, $\widehat{g'}(m)$ and $\widehat{G'}(m)$
are imaginary, so $\mu_m$ is imaginary; for odd $m$ both are real, so $\mu_m$ is real.
No step involves $\beta$.
\end{proof}
% =====================================================================
For Corollary~\ref{cor:no-threshold}, take $m=2$ in the transverse spectrum. In the mean-field limit $\lambda_2=I_2(\kappa)/I_0(\kappa)>0$ for $\kappa\ne0$, with leading term $\kappa^2/8$. For Corollary~\ref{cor:m3-fastest}, the leading in-plane growth rate is $\mu_3=3\kappa^2/16+O(\kappa^4)$. Their ratio tends to $3/2$. The other growing continuum modes enter at higher order, while the even in-plane modes have zero real part. This comparison concerns small $|\kappa|$ in the mean-field limit. The discrete eigenvalues include the alias sums above.

\section{Further Proofs and Experimental Details}\label{app:extra}
% =====================================================================
This appendix contains the remaining proofs for Section~\ref{sec:main} and the details of the experiments in Sections~\ref{sec:value} and~\ref{sec:experiments}.

\subsection{A gradient-flow baseline: isotropic attention}\label{app:iso}
\begin{proof}[Proof of Proposition~\ref{prop:iso-rot}]
To show that tokens move while the uniform distribution stays stationary, we use rotational symmetry twice. It determines the direction of the weighted mean and shows that the resulting speed is constant along each rotation orbit.
With $b=D^\top x=\beta x-\eps Ax$, the field is $\Vf_\eps[\sigma](x)=-\Pp{x}m(b)$, where
$m(b)=\int e^{b\cdot y}y\,d\sigma(y)/\int e^{b\cdot y}d\sigma(y)$. By rotation invariance of
$\sigma$, $m(b)=\rho_n(|b|)\,b/|b|$, the mean of the von Mises--Fisher distribution.
Since $x\cdot Ax=0$, $|b|^2=\beta^2+\eps^2|Ax|^2=r_\eps(x)^2$ and $\Pp{x}b=-\eps Ax$, which
gives the formula. The field $Ax$ generates the rotations $e^{tA}$, so it is a
Killing field and divergence-free. The prefactor depends on $x$ only through
$|Ax|$, which is constant along each orbit $e^{tA}x$ because $e^{tA}$ is orthogonal and
commutes with $A$; its derivative along $Ax$ therefore vanishes, and the whole field is
divergence-free. As $\sigma$ has constant density,
$\operatorname{div}(\Vf_\eps[\sigma]\,\sigma)=0$. On $S^2$, $Ax=\omega\times x$ has length
$|\omega|$ times the distance to the axis, so the angular rate is
$\eps|\omega|\rho_3(r_\eps)/r_\eps$, and $r_\eps=\beta+O(\eps^2)$. As $\beta\to0$,
$\rho_n(r)/r\to1/n$, recovering the witness of Theorem~\ref{thm:obstruction}.
\end{proof}
\begin{proof}[Proof of Corollary~\ref{cor:any-eps}]
To exclude a gradient representation for every $\eps\ne0$, we apply the closed-orbit argument to the exact velocity.
On the great circle $\gamma$ of Theorem~\ref{thm:obstruction}, $|Ax|=\theta$ is constant, so $\Vf_\eps[\sigma]=\eps\,\tfrac{\rho_n(r_\eps)}{r_\eps}Ax$ is a nonzero constant multiple of the unit tangent ($\rho_n>0$). The circulation argument of Theorem~\ref{thm:obstruction} (Appendix~\ref{app:obstruction}) then applies to $\Vf_\eps[\sigma]$ itself, with no expansion in $\eps$.
\end{proof}

\begin{figure}[t]
    \centering
    \includegraphics[width=\textwidth]{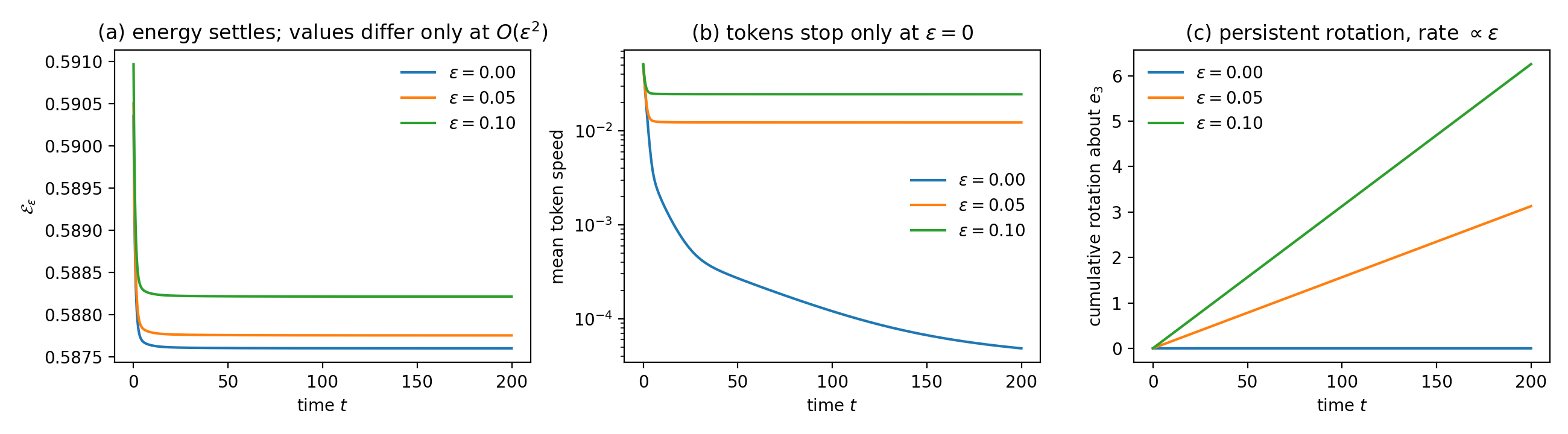}
    \caption{Isotropic attention ($\Ds=\mathrm{Id}$, $V=-\mathrm{Id}$, sparse $A$, $N=300$), where the unperturbed flow is an exact gradient flow. \textbf{(a)} The energy decreases and settles; the settled values differ only at $O(\eps^2)$. \textbf{(b)} The tokens stop only at $\eps=0$. \textbf{(c)} For $\eps>0$ the configuration keeps rotating about $e_3$ at a rate proportional to $\eps$.}
    \label{fig:isotropic}
\end{figure}

For $\Ds=\beta\,\mathrm{Id}$ and $V=-\mathrm{Id}$ the unperturbed flow is the exact gradient flow of $\mathcal{E}_0$ (Section~\ref{sec:prelim}), so this is the setting in which the loss of gradient-flow structure can be watched directly. We integrate the true flow for $N=300$ tokens ($\beta=1$, sparse $A$, step $0.05$, $4000$ steps, one random start) for $\eps\in\{0,0.05,0.1\}$ (Figure~\ref{fig:isotropic}). \textbf{(a)} The energy $\mathcal{E}_\eps$ decreases at every step in all three runs and settles; the settled values differ from the $\eps=0$ value by $1.5\times10^{-4}$ and $6.1\times10^{-4}$, a ratio of $4.07$, in line with the $O(\eps^2)$ dependence of Theorem~\ref{thm:energy-even}. \textbf{(b)} At $\eps=0$ the tokens come to rest (mean speed $4.8\times10^{-5}$ at $t=200$), while for $\eps>0$ the mean speed stays at $1.2\times10^{-2}$ and $2.5\times10^{-2}$. \textbf{(c)} The configuration rotates about $\omega=e_3$ at mean rates $0.01565$ and $0.03129$, matching the mean rates $0.01565$ and $0.03129$ predicted by Proposition~\ref{prop:iso-rot} (the script \texttt{verification/isotropic\_rotation\_check.py} evaluates the formula). The energy barely registers the antisymmetric part, while the motion never stops.

\subsection{Proof of Proposition~\ref{prop:VD}}\label{app:VD}
\begin{proof}
The softmax denominator is the natural candidate for finding a potential. Its logarithmic derivative gives the matched velocity field directly.
Since $\nabla_{\Sph,x}e^{x\cdot Dy}=e^{x\cdot Dy}\,\Pp{x}(Dy)$, the attention field with $V=-D$ is $-\nabla_\Sph m^D_\mu/m^D_\mu$, and a gradient has zero circulation. On the uniform equatorial ring, rotations about $e_3$ commute with $D$, so the tangential speed is the same at every point of the ring; zero circulation forces it to vanish. For equatorial $y$, $Dy=\eps\,e_3\times y$ is horizontal, so there is no vertical component either.
\end{proof}

\subsection{Proof of Proposition~\ref{prop:kgon}}\label{app:kgon}
\begin{proof}
Cyclic symmetry reduces the motion of the entire polygon to the velocity at one vertex. We compute that velocity to determine the common rotation rate, including the stationary antipodal case.
The $k$ vertices are equivalent under the cyclic rotation $R_{2\pi/k}$ about
$e_3$, which commutes with $\Ds$ (diagonal) and with $A$ (dual axis $e_3$), hence
with the whole vector field. Therefore the velocity at each vertex is the image
under $R_{2\pi/k}$ of the velocity at its neighbour: all vertices have equal
speed and make equal angle with their local frame, so the induced motion is a
single rigid rotation about $e_3$---a relative equilibrium. Being planar
(equatorial), the configuration has zero out-of-plane velocity
(Proposition~\ref{prop:planar-invariance}), so it remains on the equator. For
$k=2$ the masses are antipodal, $x_1=-x_0$, so the antisymmetric score
$x_0\cdot Ax_1=-x_0\cdot Ax_0=0$ and the symmetric scores are equal; the weights are
$\tfrac12,\tfrac12$, the attended average $\tfrac12(x_0+x_1)$ is the origin, and the
velocity vanishes, so $\Omega_2=0$. For $k\ge3$ the
tangential force is nonzero and equal at every vertex, giving rigid rotation.
The rate follows by evaluating the tangential velocity at the vertex $x_0=e_1$:
on the equator $x\cdot\Ds y=0$ and $x_0\cdot Ax_r=-\sin\theta_r$, so the
attention weights are $w_r=e^{-\eps\sin\theta_r}/\sum_s e^{-\eps\sin\theta_s}$ and,
with $V=-\mathrm{Id}$, the velocity component along $e_2$ is
$-\sum_r w_r\sin\theta_r$, which is the formula for $\Omega_k$. It is odd in
$\eps$, and $\sum_r\sin^2\theta_r=k/2$ for $k\ge3$ gives
$\Omega_k=\tfrac{\eps}{2}+O(\eps^3)$; for $k=2$ every $\sin\theta_r$ vanishes.
\end{proof}

\subsection{Proof of Proposition~\ref{prop:kstab}}\label{app:kstab}
\begin{proof}
A displacement can move a whole cluster or split its tokens apart. To test stability we calculate the growth rates of both kinds of displacement, first resolving them into phase and height components.
Write $\kappa=\eps$, $\theta_r=2\pi r/k$, $g(\psi)=e^{\kappa\sin\psi}$, $G(\psi)=\sin\psi\,g(\psi)$,
$Z=\sum_rg(-\theta_r)$ and $p_r=g(-\theta_r)/Z$, so that $\Omega_k=-\sum_rp_r\sin\theta_r$
(Proposition~\ref{prop:kgon}). Put token $i$ at azimuth $\phi_i$ and height $z_i$.
For two equatorial tokens $X_i\cdot\Ds X_j=0$ and $X_i\cdot AX_j=\sin(\phi_i-\phi_j)$,
and a height enters the scores only at second order. The reflection $z\mapsto-z$
commutes with the flow, since it preserves $\Ds$ and commutes with $A$, so the
linearization splits into an in-plane block (azimuths) and an out-of-plane block
(heights). A token of cluster $c$ sees cluster $c+r$ at relative angle
$\psi=-\theta_r$, with total weight $p_r$.

\emph{In-plane block.} On the equator, $\dot\phi_i=\sum_jG(\psi_{ij})/\sum_jg(\psi_{ij})$ with
$\psi_{ij}=\phi_i-\phi_j$, as in Proposition~\ref{prop:inplane-spectrum}. At the cluster
state $\sum_jg(\psi_{ij})=(N/k)Z$ for every $i$, so with $\phi_i=\theta_{c(i)}+\Omega_kt+u_i$,
\[
\dot u_i=\frac{k}{NZ}\sum_jH(\psi_{ij})(u_i-u_j),\qquad H=G'-\Omega_kg'.
\]
A perturbation supported in one cluster with zero sum there is an eigenvector with
eigenvalue $\mu_{\mathrm{in}}=\sum_rH(-\theta_r)/Z$, of multiplicity $N-k$. A
perturbation constant on clusters, $u_c=e^{\mathrm{i}q\theta_c}$, gives
$\mu_q=\sum_rH(-\theta_r)(1-e^{\mathrm{i}q\theta_r})/Z$, with $\mu_0=0$ the rotation phase.
(As in Appendix~\ref{app:spectrum}, $\mu$ denotes in-plane and $\lambda$ out-of-plane
eigenvalues; $q$ indexes Fourier modes over the $k$ clusters.)

\emph{Out-of-plane block.} To first order in the heights the weights $a_{ij}$ are
unchanged, and the $e_3$-component of $-\Pp{X_i}\sum_ja_{ij}X_j$ gives
\[
\dot z_i=-\sum_ja_{ij}z_j+\bar c\,z_i,\qquad \bar c=\sum_ja_{ij}\cos\psi_{ij}=\sum_rp_r\cos\theta_r .
\]
A zero-sum perturbation inside one cluster has eigenvalue $\bar c$ (multiplicity
$N-k$); heights constant on clusters, $z_c=e^{\mathrm{i}q\theta_c}$, give
$\lambda_q=\bar c-\sum_rp_re^{\mathrm{i}q\theta_r}$. In particular $\lambda_0=\bar c-1$ and
$\lambda_{\pm1}=\mp\mathrm{i}\sum_rp_r\sin\theta_r=\pm\mathrm{i}\Omega_k$, the tilt of the plane.
The two blocks together give all $2N$ eigenvalues.

\emph{(i) $k=3$.} Let $s=\tfrac{\sqrt3}{2}$, $C=\cosh(\kappa s)$ and $S=\sinh(\kappa s)$. Then
$Z=1+2C$, $\Omega_3=2sS/Z$ and $\bar c=(1-C)/Z<0$, so $\lambda_0<0$ and $\lambda_{\pm1}=\pm\mathrm{i}\Omega_3$.
Using $G'(\psi)=\cos\psi(1+\kappa\sin\psi)g(\psi)$ and $g'(\psi)=\kappa\cos\psi\,g(\psi)$,
\[
\mu_{\mathrm{in}}=\frac{1-C-\kappa sS+\Omega_3\kappa(C-1)}{Z}<\frac{1-C}{Z}<0,
\]
because $\Omega_3\kappa(C-1)=2\kappa sS(C-1)/Z<\kappa sS$. For $q=1,2$ the pair
$\mu_{1,2}$ is complex conjugate with
\[
\operatorname{Re}\mu_{1,2}=\frac32\cdot\frac{H(-\theta_1)+H(-\theta_2)}{Z}
=-\frac32\cdot\frac{C+\kappa sS/Z}{Z}<0 .
\]
\emph{(ii) $k\ge4$.} $\operatorname{Re}\lambda_2=\sum_rp_r(\cos\theta_r-\cos2\theta_r)$. Expand
$e^{-\kappa\sin\theta_r}$ in $\kappa$. The zeroth-order sum vanishes, and every odd order
vanishes under $r\mapsto k-r$. At second order, $\sum_r\sin^2\theta_r\cos\theta_r
=\tfrac14\sum_r(\cos\theta_r-\cos3\theta_r)=0$ for $k\ne3$, and
$\sum_r\sin^2\theta_r\cos2\theta_r=-\tfrac14\sum_r(1+\cos4\theta_r)$, which is $-k/4$
for $k\ge5$ and $-k/2$ for $k=4$. Since $Z=k+O(\kappa^2)$,
$\operatorname{Re}\lambda_2=\tfrac{\kappa^2}{2k}\cdot\tfrac k4+O(\kappa^4)=\tfrac{\kappa^2}{8}+O(\kappa^4)$,
or $\tfrac{\kappa^2}{4}+O(\kappa^4)$ for $k=4$.

\emph{(iii) $k=2$.} Here $\sin\theta_r=0$, so $p_0=p_1=\tfrac12$ for every $\kappa$ and
$\Omega_2=0$. Then $H(0)=1$ and $H(-\pi)=-1$, so $\mu_{\mathrm{in}}=0$,
$\mu_1=-1$, $\bar c=0$, $\lambda_0=-1$ and $\lambda_1=0$.
\end{proof}
Numerically, the Jacobian of \eqref{eq:particle-ode} computed by finite differences
at $N\in\{60,120\}$, $k\in\{2,\dots,6\}$ and $\eps\in\{0.1,0.3,0.6,1.0\}$ has exactly
these eigenvalues; for $k=4,5,6$ it has $1$, $2N-6$ and $3$ eigenvalues of positive
real part, and none for $k=3$. To account for the $2N-6$ unstable directions at $k=5$, we count the modes within clusters and the modes that move whole clusters separately. For even $k$ the
reflection $\theta_r\mapsto\pi-\theta_r$ maps the cluster angles to themselves and forces the
internal eigenvalues $\bar c$ and $\mu_{\mathrm{in}}$, each of multiplicity $N-k$, to vanish
identically. For $k=5$ the fifth harmonic aliases, and both are strictly positive at fourth order,
$\bar c=\tfrac{1}{384}\kappa^4+O(\kappa^6)$ and $\mu_{\mathrm{in}}=\tfrac{5}{384}\kappa^4+O(\kappa^6)$,
which gives $2(N-5)$ unstable internal modes; the remaining $4$ are the inter-cluster modes
$\lambda_{\pm2}$ and $\mu_{\pm2}$. The script is
\texttt{verification/cluster\_stability\_check.py} in the supplementary code.

\subsection{Unequal clusters and local attraction}\label{app:unequal}
\begin{proof}[Proof of Proposition~\ref{prop:unequal}]
We first determine how a nearby mass split can maintain a common angular speed. We then compute the rates at which perturbations inside each cluster grow or decay and expand those rates near the equal triangle.
\emph{Existence.} The conditions that $k$ clusters turn at a common rate are $k-1$ equations in
the $k-1$ relative angles. At equal masses their Jacobian is the in-plane cluster-level block of
Proposition~\ref{prop:kstab} with the phase removed, which is nonsingular ($\operatorname{Re}\mu_{1,2}<0$
for $k=3$), so by the implicit function theorem rigidly rotating states exist for all nearby
masses; numerically, Newton's method finds them for every split we tried.

\emph{(i).} Let token $i$ belong to cluster $r$, put $\phi_i=\theta_r+\Omega t+u_i$ and use the
notation of the proof of Proposition~\ref{prop:kstab}. Since $\sum_jg(\psi_{ij})=NZ_r$ and the
rate is $\Omega$ for every cluster, linearizing $\dot\phi_i=\sum_jG(\psi_{ij})/\sum_jg(\psi_{ij})$ gives
\[
\dot u_i=\frac{1}{NZ_r}\sum_jH(\psi_{ij})(u_i-u_j),\qquad
H(\psi)=G'(\psi)-\Omega g'(\psi)=\cos\psi\,(1+\kappa\sin\psi-\kappa\Omega)\,g(\psi).
\]
If $u$ is supported in cluster $r$ with zero sum there, then for $i$ in cluster $r$ the sum is
$u_i\sum_sNp_sH(\theta_{rs})-H(0)\sum_{j\in r}u_j=Nu_i\sum_sp_sH(\theta_{rs})$, and for $i$ in another
cluster $q$ it is $-H(\theta_{qr})\sum_{j\in r}u_j=0$; hence $u$ is an eigenvector with eigenvalue
$\mu_r$. Out of the plane, $\omega=e_3$ makes the weights unchanged at first order in the heights,
and $\dot z_i=-\sum_ja_{ij}z_j+c_rz_i$ with $c_r=\sum_ja_{ij}X_i\cdot X_j$ as stated; a zero-sum $z$
inside cluster $r$ has $\sum_ja_{ij}z_j=0$ for every $i$, since all tokens of a cluster carry the
same weight, so its eigenvalue is $c_r$. Perturbations constant on clusters span the remaining
$2k$ directions, on which the linearization acts on cluster azimuths $U_r$ and cluster heights $h_r$ by the $k\times k$ matrices
$U_r\mapsto\sum_sp_sH(\theta_{rs})(U_r-U_s)/Z_r$ and $h_r\mapsto c_rh_r-\sum_sp_sg_{rs}h_s/Z_r$. The
first annihilates $U\equiv1$, the rotation phase. For a tilt, $z_i=w\cdot X_i$ with $w$ horizontal,
$-\sum_ja_{ij}w\cdot X_j+c_rw\cdot X_i=w\cdot\dot X_i$ because the horizontal part of
$\sum_ja_{ij}X_j$ is $c_rX_i-\dot X_i$; so tilts move rigidly with the rotating configuration,
which gives the eigenvalues $\pm\mathrm{i}\Omega$ in the rotating frame.

\emph{(ii).} To see how a mass imbalance changes the internal rates, set $p_s(t)=1/3+t\delta_s$, with $\sum_s\delta_s=0$. At $t=0$ write $\alpha_{rs}=2\pi(r-s)/3$, $h_r=\dot\theta_r(0)$, and $Z=\tfrac13\sum_s g(\alpha_{rs})$. Fix the arbitrary rotation phase by taking $\sum_r h_r=0$. Differentiating the common-speed equation $\sum_s p_s[G(\theta_{rs})-\Omega g(\theta_{rs})]=0$ gives
\[
 Z\dot\Omega=\sum_s\delta_s[G(\alpha_{rs})-\Omega g(\alpha_{rs})]
       +\tfrac13\sum_s H(\alpha_{rs})(h_r-h_s).
\]
These equations determine the relative angle changes. For example, differentiating the height eigenvalue at equal masses gives, with $\bar c=c_r(0)$,
\[
\begin{aligned}
Z\dot c_r={}&\sum_s\delta_s g(\alpha_{rs})(\cos\alpha_{rs}-\bar c)\\
 &+\tfrac13\sum_s
 \big[g'(\alpha_{rs})(\cos\alpha_{rs}-\bar c)-g(\alpha_{rs})\sin\alpha_{rs}\big](h_r-h_s).
\end{aligned}
\]
Substitution gives the first variation of $c_r$ in the direction $\delta$. The same differentiation applies to the phase eigenvalue $\mu_r$ in part~(i). Since every equal-rate state at $\kappa=0$ has
centroid $0$, $c_r=X_r\cdot\sum_sp_sX_s$ vanishes there, so $c_r$ carries a factor $\kappa$; the
equal-cluster values $\bar c=-\kappa^2/8+O(\kappa^4)$ and $\mu_{\mathrm{in}}=-3\kappa^2/8+O(\kappa^4)$ come
from Proposition~\ref{prop:kstab}, and the first-order terms in $\delta$ were obtained symbolically
and checked by finite differences: moving mass $d$ from one cluster to the next changes
$(c_0,c_1,c_2)$ by $\kappa d\,(-2.48,-2.71,5.19)$ at $\kappa=0.02$, against
$\tfrac{3\sqrt3}{2}\kappa d\,(-1,-1,2)=\kappa d\,(-2.60,-2.60,5.20)$. The other cluster-level eigenvalues
stay near $-\tfrac12\pm\mathrm{i}\Omega$ and $-1$ for small $|\delta|$, so the sign of $\max_rc_r$
decides stability.
\end{proof}
Table~\ref{tab:switch} compares the leading-order switch point
$\kappa_*=12\sqrt3\max_r(\delta_{r+1}-\delta_{r-1})$ with the exact one from (i), found by bisection
on the full finite-difference Jacobian; in every case the switch is decided by the internal
eigenvalues $c_r$. At these $\kappa$ the higher-order terms are not small, so the leading-order
condition places the switch only roughly, and (i) should be used instead. Both agree with the
long runs of Appendix~\ref{app:sweep}. The scripts are
\texttt{verification/unequal\_triangle\_formula.py},
\texttt{verification/triangle\_imbalance\_symbolic.py} and
\texttt{verification/unequal\_switch\_points.py}.
\begin{table}[h]
\centering\small
\caption{Value of $\kappa=\eps$ above which an unequal rotating triangle is linearly stable.}\label{tab:switch}
\begin{tabular}{lcccccc}
\toprule
Split & $21/20/19$ & $19/20/21$ & $22/20/18$ & $21/20/20$ & $21/21/19$ & $22/20/19$ \\
\midrule
Leading order $\kappa_*$ & $0.35$ & $0.69$ & $0.69$ & $0.34$ & $0.68$ & $0.68$ \\
Exact, from (i) & $0.49$ & $0.50$ & $0.86$ & $0.25$ & $0.61$ & $0.63$ \\
\bottomrule
\end{tabular}
\end{table}

\begin{proof}[Proof of Proposition~\ref{prop:local-attr}]
To prove local attraction while allowing a tilt, we construct a family of periodic triangles, one on each nearby great circle. We then use the decay rates transverse to this family to show that each nearby trajectory approaches a single member.
Let $\mathcal G$ be the set of configurations whose tokens all lie on one great circle. Near the
triangle, $\mathcal G$ is a smooth manifold of dimension $N+2$, parametrized by the unit normal
$\nu$ of the circle (near $e_3$) and the $N$ positions on it, and it is invariant by
Proposition~\ref{prop:planar-invariance}. On each circle $\gamma_\nu$ the flow is a smooth system
depending smoothly on $\nu$. For $\nu=e_3$ the triangle is a periodic orbit whose nontrivial
Floquet exponents within $\gamma_{e_3}$ are the in-plane eigenvalues $\mu_{\mathrm{in}}$ and $\mu_{1,2}$
of Proposition~\ref{prop:kstab}, all with negative real part: it is hyperbolic and attracting
within the circle. By persistence of hyperbolic periodic orbits, each nearby circle $\gamma_\nu$
carries a unique nearby attracting periodic orbit $P_\nu$, depending smoothly on $\nu$, and the
union $\mathcal M=\bigcup_\nu P_\nu$ over a small closed disc of normals is a compact invariant
manifold of dimension $3$ (two tilt directions and the phase), on which each orbit stays on its
own circle. Its tangent directions carry the eigenvalues $0$ and $\pm\mathrm{i}\Omega_3$; its normal
directions are the in-plane ones above and, transverse to $\mathcal G$, the out-of-plane
eigenvalues $\lambda_0=\bar c-1$ and $\bar c$ (multiplicity $N-3$), all negative. So $\mathcal M$ is
normally attracting, and by Fenichel's theorem every solution starting close enough to it
converges exponentially, at a rate close to the weakest normal rate $|\bar c|$, to a single orbit of
$\mathcal M$, i.e.\ to a periodic three-cluster state on one fixed great circle.
\end{proof}
In simulations ($N=60$, $\eps\in\{0.3,0.6,1\}$), triangles tilted by $0.05$ rad and perturbed by noise of size $0.03$
return to $20/20/20$; the tilt settles within a few hundred time units and then stays fixed to four digits, and their distance from the best-fitting
plane decays at rate $0.010$ at $\eps=0.3$, against $|\bar c|=0.011$ (script
\texttt{verification/tilted\_triangle\_attraction.py}).

\subsection{Persistence of motion in the ring setting}\label{app:persistence}
\begin{figure}[h]
    \centering
    \includegraphics[width=0.8\textwidth]{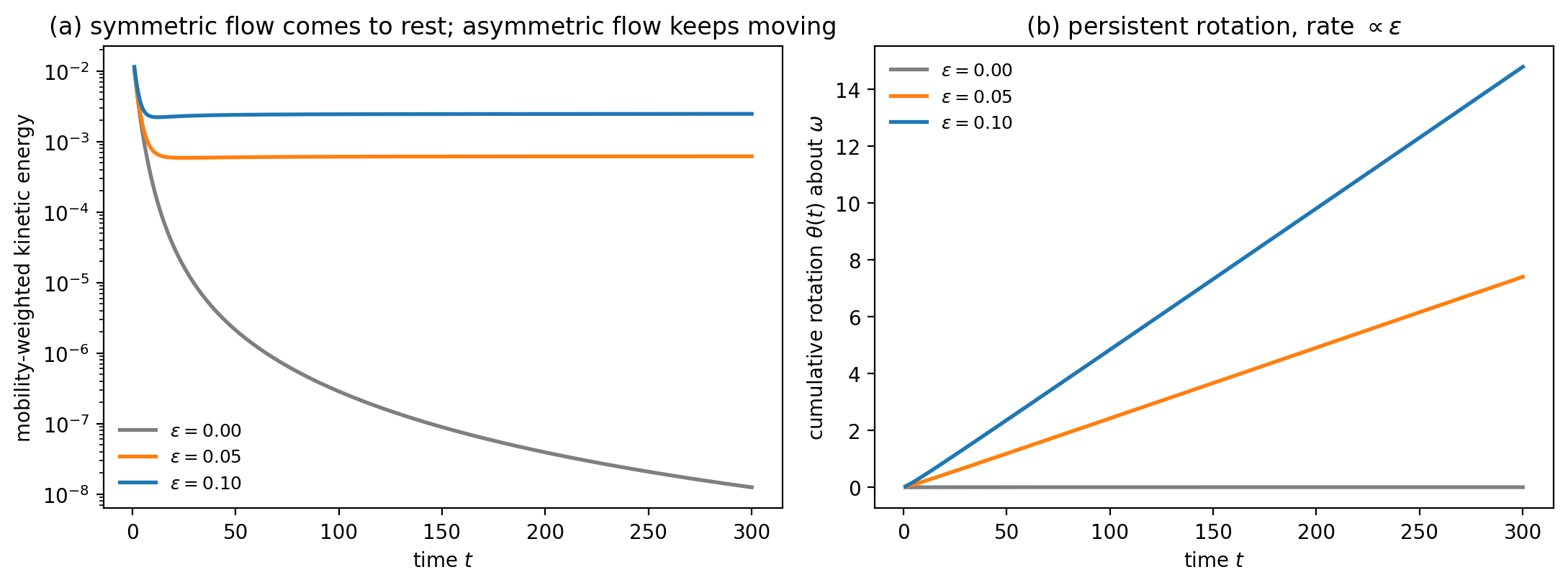}
    \caption{The two scalar signatures of the non-equilibrium steady state versus time, for the true self-attention flow ($\Ds=\diag(0,0,1)$, sparse $A$ with $\omega=e_3$, $N=400$ tokens from a random start). \textbf{(a)} Mobility-weighted kinetic energy $\iint e^{x\cdot Dy}\|\Vf\|^2\,d\mu\,d\mu$: at $\eps=0$ (symmetric) it collapses to zero as the tokens come to rest on a static ring; at $\eps>0$ it plateaus at a nonzero value, scaling like $\eps^2$. \textbf{(b)} Cumulative mean rotation angle about $\omega$: flat at $\eps=0$, growing linearly with slope $\propto\eps$ for $\eps>0$ (the drift $\dot\theta=c\eps$ of Proposition~\ref{prop:drift}).}
    \label{fig:persistence}
\end{figure}

Figure~\ref{fig:persistence} tracks the mobility-weighted kinetic energy $\iint e^{x\cdot Dy}\|\Vf[\mu]\|^2\,d\mu\,d\mu$, which vanishes exactly when the tokens are at rest, and the cumulative rotation about $\omega$. A symmetric rotating ring has its centre of mass at the origin, so the persistence of motion itself, not centre-of-mass drift, is the right diagnostic.

\paragraph{Stationary density and circulating tokens.}\phantomsection\label{rem:flux}
To see how particle motion can preserve a measure, consider the aligned case $\omega=e_3$. The uniform measure $\mu_{\mathrm{ring}}$ on the
equatorial great circle is stationary by symmetry, and $\Vf_\eps[\mu_{\mathrm{ring}}]$
is divergence-free and tangent to the support but nonzero. In the skewed case the
corresponding measure has an $m=2$ density modulation of relative size $O(\eps)$
(\hyperref[calc:V2-geom]{density-modulation calculation}); we support its existence numerically rather
than constructing it here. Such a measure carries nonzero probability
flux---impossible for a gradient flow, whose stationary measures have $\Vf\equiv0$.

\subsection{The out-of-plane buckle in finite-time simulations}\label{app:buckle-window}
\begin{figure}[t]
    \centering
    \includegraphics[width=\linewidth]{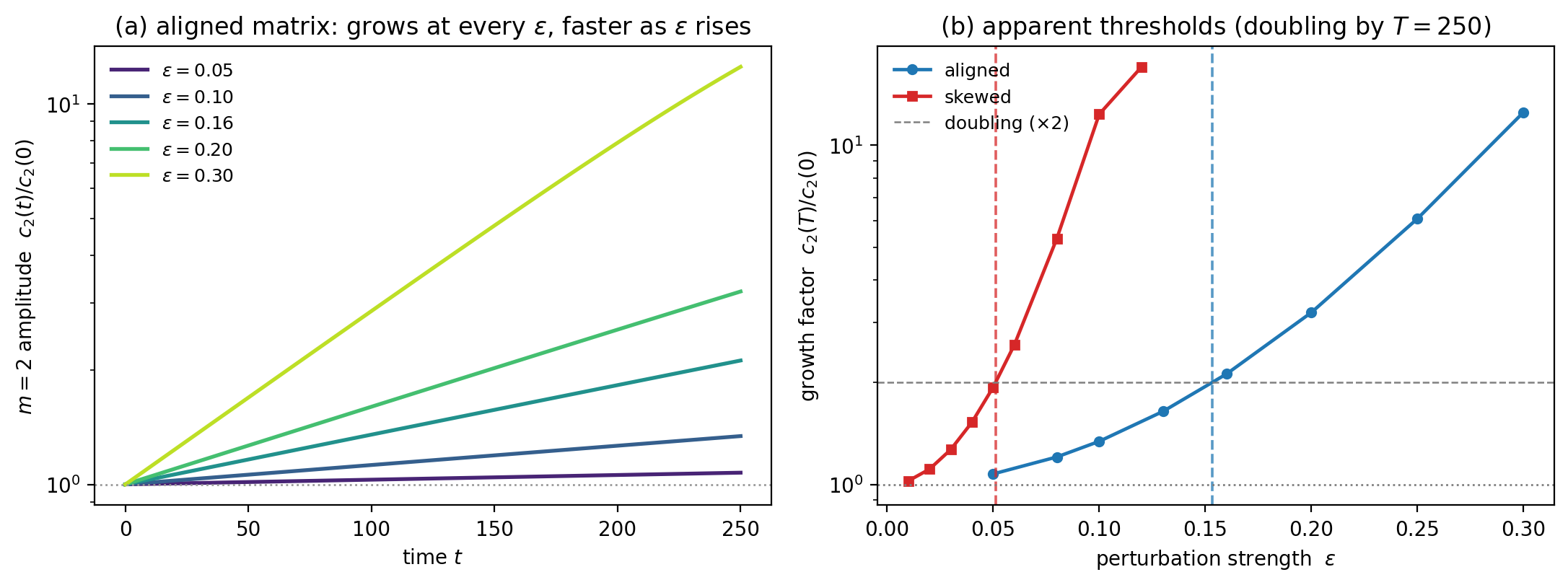}
    \caption{The out-of-plane buckle grows at every nonzero asymmetry (Corollary~\ref{cor:no-threshold}) and is not a forced $O(\eps^2)$ deformation; the apparent threshold seen here is a finite-time artefact (\hyperref[rem:artefact]{doubling-time estimate}). From a tiny $m=2$ out-of-plane seed on the flat ring we track its coherent, rotation-invariant amplitude $c_2(t)$. \textbf{(a)} Aligned matrix: the mode is marginal at small $\eps$ and grows increasingly fast as $\eps$ rises. \textbf{(b)} Growth factor $c_2(T)/c_2(0)$ versus $\eps$; the dashed vertical lines mark the apparent (doubling) thresholds ($\eps_c\approx0.15$ for the aligned matrix, $\eps_c\approx0.05$ for the skewed matrix). The skewed matrix's dual axis has three-times-larger projection $\omega\cdot e_3$ (dual vector $(3,0,3)$ against $(0,0,1)$), so the same coupling $\kappa=\eps(\omega\cdot e_3)$ is reached at three-times-smaller $\eps$---in agreement with the closed-form rate~\eqref{eq:lam2}; the \hyperref[rem:artefact]{doubling-time estimate} gives its dependence on the observation window.}
    \label{fig:buckle}
\end{figure}

\phantomsection\label{rem:artefact}
We estimate the apparent threshold by asking when the seeded $m=2$ mode doubles within the observation window. In the linear regime its amplitude grows as
$c_2(T)/c_2(0)=e^{\lambda_2 T}$. Setting the growth factor equal to two over a window of length $T$ defines an apparent threshold
$\eps_{\mathrm{app}}(T)\approx|\omega\cdot e_3|^{-1}\sqrt{8\ln2/T}$, which slides
to $0$ as $T\to\infty$ and is a property of the observation window, not the
dynamics. For $T=250$ it gives $\eps_{\mathrm{app}}=0.149$ (Figure~\ref{fig:buckle}). The flat ring is thus a long-lived transient:
its transverse growth time $1/\lambda_2\sim8/\kappa^2$ is long at small $\eps$, so
on horizons short compared with $8/\kappa^2$ the tokens form and rotate on a flat ring while the seeded transverse mode grows.

Figure~\ref{fig:buckle} shows this apparent threshold numerically: for the aligned matrix the seeded mode grows at every $\eps$ but only doubles within $T=250$ from $\eps\approx0.15$; for the skewed matrix, whose larger norm reaches the same effective coupling at smaller $\eps$, the apparent threshold is $\eps\approx0.05$. Forward Euler at step $0.05$ under-reads $\lambda_2$ by about $5\%$ (Appendix~\ref{app:growth}), so these apparent thresholds are a few percent high; nothing qualitative changes.

\subsection{Measured growth rates}\label{app:growth}
\begin{figure}[h]
\centering
\includegraphics[width=0.5\linewidth]{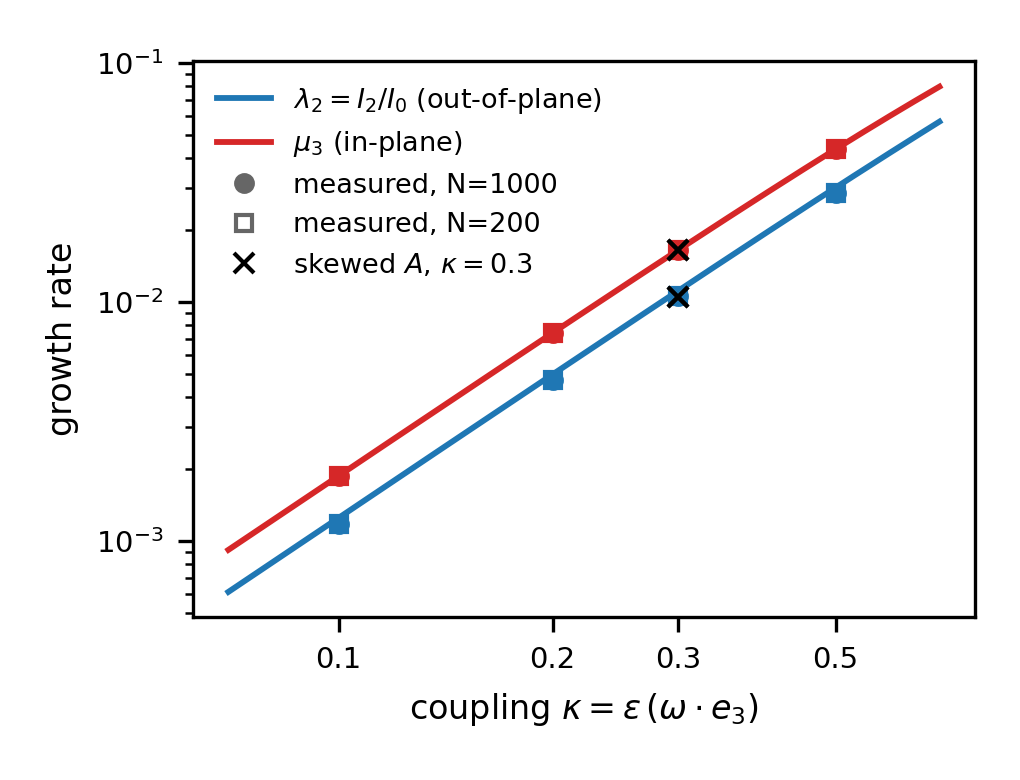}
\caption{Growth rates of the out-of-plane buckle ($\lambda_2$, blue) and the in-plane
three-fold mode ($\mu_3$, red) against $\kappa=\eps(\omega\cdot e_3)$. Lines: the
predictions \eqref{eq:lam2} and \eqref{eq:inplane-eigen}; filled circles and open
squares: measured at $N=1000$ and $N=200$; crosses: skewed $A$ at $\kappa=0.3$. The
$\lambda_2$ points sit $5\%$ low because of the time step (see text).}
\label{fig:growth}
\end{figure}

We test the predicted rates directly. Starting from the uniform equatorial ring
($\Ds=\diag(0,0,1)$, sparse $A$, so $\kappa=\eps$; $N\in\{200,1000\}$), we seed a
single mode with amplitude $10^{-4}$---the out-of-plane mode $z_i\propto\cos2\phi_i$,
or an in-plane displacement $\phi_i\mapsto\phi_i+10^{-4}\cos m\phi_i$ with
$m\in\{2,3,4\}$---and fit the exponential growth of its amplitude while it lies
between $3$ and $100$ times its initial size (Figure~\ref{fig:growth}). For
$\eps\in\{0.1,0.2,0.3,0.5\}$ the measured $\mu_3$ agrees with
\eqref{eq:inplane-eigen} to within $0.1\%$, the even in-plane modes $m=2,4$ do not
grow (their small measured slopes equal the known forward-Euler inflation
$(\operatorname{Im}\mu_m)^2\,dt/2$ of an oscillation), and $m=3$ is the fastest mode at
every $\eps$. The measured $\lambda_2$ is $5\%$ below $I_2(\kappa)/I_0(\kappa)$ at step
$dt=0.05$; at $\eps=0.3$ halving the step halves the gap, and extrapolating to
$dt\to0$ gives $1.1079\times10^{-2}$ against the predicted $1.1084\times10^{-2}$
($0.04\%$). A fourth-order Runge--Kutta step (every stage renormalized onto the sphere)
removes the gap directly: at $dt=0.05$ it gives $\lambda_2=1.1079\times10^{-2}$ ($0.04\%$) and
$\mu_3=1.6410\times10^{-2}$ ($0.002\%$), against $1.1084\times10^{-2}$ and $1.6411\times10^{-2}$
predicted (script \texttt{verification/integrator\_check.py}). The results for $N=200$ and $N=1000$ coincide. The skewed matrix at
$\eps=0.1$, which has the same $\kappa=0.3$, gives the same $\mu_3$ and a $\lambda_2$
within $0.13\%$ of the sparse matrix at $\eps=0.3$, confirming that the rates depend
on $A$ only through $\kappa$. The script is
\texttt{verification/growth\_rate\_check.py} in the supplementary code.

\subsection{Asymmetry of trained query--key matrices}\label{app:qk}
In a trained transformer, head $h$ scores a pair of tokens by $x^\top M_h\,x'$ with $M_h=W_{Q,h}W_{K,h}^\top/\sqrt{d_h}$, where $W_{Q,h},W_{K,h}\in\R^{d\times d_h}$ are the query and key weights of the head; $M_h$ plays the role of $D$. We measure how far $M_h$ is from symmetric by the ratio
\[
r_h=\frac{\|(M_h-M_h^\top)/2\|_F}{\|(M_h+M_h^\top)/2\|_F}
\]
of the sizes of its antisymmetric and symmetric parts: $r_h=0$ for a symmetric matrix, and $r\approx1$ for a random one of the same shape, whose two parts are equally large. Table~\ref{tab:qk} reports $r_h$ over all heads of two older models, GPT-2 small (\texttt{gpt2}, $124$M parameters; \citealp{radford2019language}) and BERT-base (\texttt{bert-base-uncased}; \citealp{devlin2019bert}), and two recent ones of the same encoder/decoder pair, ModernBERT-base \citep{warner2025smarter} and SmolLM2-360M \citep{allal2025smollm2}. Biases are ignored. Including the gain of the layer normalization before attention barely changes the medians (GPT-2 $0.987$, BERT $0.867$, ModernBERT $0.922$, SmolLM2 $0.980$). The recent models use rotary position embeddings, which insert a position-dependent rotation between query and key; we report $r_h$ for two tokens at the same position, where the rotation is the identity. In SmolLM2 ($d=960$) each layer has $15$ query heads sharing $5$ key heads, and each query head is paired with its shared key head.

\begin{table}[h]
\centering\small
\caption{Ratio $r_h$ of the Frobenius norms of the antisymmetric and symmetric parts of $M_h=W_{Q,h}W_{K,h}^\top/\sqrt{d_h}$.}\label{tab:qk}
\begin{tabular}{llcccc}
\toprule
Model & Type & Heads & Median & Middle half & Range \\
\midrule
GPT-2 small & decoder & 144 & 0.962 & 0.916--0.987 & 0.290--1.119 \\
BERT-base & encoder & 144 & 0.870 & 0.809--0.922 & 0.391--1.282 \\
SmolLM2-360M & decoder & 480 & 0.979 & 0.945--0.997 & 0.403--1.328 \\
ModernBERT-base & encoder & 264 & 0.922 & 0.710--0.984 & 0.218--1.088 \\
Random (same shape) & -- & -- & 0.999 & -- & 0.993--1.005 \\
\bottomrule
\end{tabular}
\end{table}

In every model the antisymmetric part is comparable in size to the symmetric part. The decoder is the more asymmetric of each pair ($85\%$ of GPT-2's heads lie above BERT's median, and $82\%$ of SmolLM2's above ModernBERT's), which points in the same direction as the encoder--decoder difference reported by \citet{saponati2025underlying}, but the gap is small. The widest spread is in ModernBERT, whose layers with global attention (every third layer) are clearly more symmetric (average of their layer medians $0.65$) than its layers with local attention over a $128$-token window ($0.97$). Trained weights are thus far from the small-$\eps$ setting of our analysis, which is used to isolate the mechanism rather than to model trained weights (Section~\ref{sec:intro}). The script is \texttt{verification/qk\_asymmetry\_check.py} in the supplementary code.

\paragraph{Sign of the value--output map.} In the same models, head $h$ moves a token by $W_{O,h}^\top W_{V,h}^\top$ applied to the average it attends to (row-vector convention $x\mapsto xW_{V,h}W_{O,h}$), which plays the role of $V$. Its nonzero eigenvalues are those of the $d_h\times d_h$ matrix $W_{O,h}W_{V,h}$. Eigenvalues with positive real part pull a token toward what it attends to, as $V=+\mathrm{Id}$ does; negative ones push it away, as $V=-\mathrm{Id}$ does. We summarize each head by the score $s_h=\operatorname{tr}(W_{O,h}W_{V,h})/\sum_i|\lambda_i|\in[-1,1]$ \citep{elhage2021mathematical}, which is $+1$ for a pure pull and $-1$ for a pure push; $|s_h|=1$ requires real nonzero eigenvalues of one sign, and complex pairs give $|s_h|<1$ (Table~\ref{tab:ov}).
\begin{table}[h]
\centering\small
\caption{Sign of the value--output map. Push: $s_h<0$; strong push/pull: $s_h<-0.2$ / $s_h>0.2$; last column: push fraction with the gain of the preceding norm folded in. Random: Gaussian $W_V,W_O$ with $d=768$, $d_h=64$ (500 draws).}\label{tab:ov}
\begin{tabular}{lcccccc}
\toprule
Model & Heads & Push & Strong push & Strong pull & Median $s_h$ & Push (gain) \\
\midrule
GPT-2 small & 144 & $33\%$ & $30\%$ & $60\%$ & $+0.49$ & $32\%$ \\
BERT-base & 144 & $42\%$ & $34\%$ & $47\%$ & $+0.13$ & $42\%$ \\
ModernBERT-base & 264 & $43\%$ & $37\%$ & $50\%$ & $+0.20$ & $43\%$ \\
SmolLM2-360M & 480 & $40\%$ & $30\%$ & $54\%$ & $+0.32$ & $39\%$ \\
Random (same shape) & -- & $51\%$ & $0\%$ & $0\%$ & $0.00$ & -- \\
\bottomrule
\end{tabular}
\end{table}

In every model most heads pull, but a third or more push, and $30$--$37\%$ push strongly. Trained heads are also strongly polarized: $52$--$72\%$ have $|s_h|>0.5$, whereas no random head exceeds $|s_h|=0.08$. Pushing heads are most common in the early layers ($83\%$ and $75\%$ of the heads in layers 1--2 of GPT-2, about $70\%$ in layers 0--3 of SmolLM2). The score describes each head's map on the residual stream alone; it ignores biases, the MLPs, the unembedding, and how heads combine within a layer. It also describes a tendency, not the dynamics: $86\%$ of the heads in GPT-2 and BERT have eigenvalues of both signs, $96\%$ have at least one pulling direction, and Appendix~\ref{app:trained} shows that a single pulling direction decides the long-time behavior. The script is \texttt{verification/ov\_sign\_check.py}.

\subsection{Trained heads as dynamical systems}\label{app:trained}
We run the flow \eqref{eq:particle-ode} with the weights of every head of GPT-2 small and BERT-base ($288$ heads). For head $h$ we take $D_h=d\,G\,W_{Q,h}W_{K,h}^\top G/\sqrt{d_h}$, with $G$ the diagonal gain of the layer norm before attention and $d=768$, so that $u^\top D_hu'$ is the head's attention score between two normalized token states $u,u'$ (unit vectors); and $V_h=(W_{V,h}W_{O,h})^\top$ with the same gain folded in, rescaled to spectral norm $1$, which only changes the unit of time. Biases are dropped and there is no causal mask. The starting configurations are $N=64$ consecutive tokens of two English passages: their hidden states at the input of the head's layer, centered and normalized (for BERT, with the bias and gain of the preceding layer norm removed). We compare $D_h$ with its symmetric part, and with its symmetric part plus a random antisymmetric matrix of the same Frobenius norm.

\paragraph{How much of the motion.} At the real token states, the share $\|v-v_s\|/\|v\|$ of the velocity $v$ that is removed by symmetrizing $D_h$ has median $0.50$ (middle half $0.34$--$0.62$) in BERT and $0.47$ ($0.33$--$0.63$) in GPT-2; it is $0.21$ and $0.27$ with the random antisymmetric part. The antisymmetric part turns each token's velocity by $26^\circ$ and $24^\circ$ (medians) and moves $34\%$ and $39\%$ of the attention weight to different tokens. It is largest in the middle layers (median share $0.55$--$0.65$ in layers $3$--$7$).

\paragraph{Over a realistic depth.} We iterate the layer map $u_i\leftarrow(u_i+h_iv_i)/|u_i+h_iv_i|$ of a single head, where $h_i=\sqrt d\,\|\tilde V_h\|_2/|x_i-c_i|$ is the head's real relative update of token $i$, with $\tilde V_h$ the value--output map before the rescaling to unit norm, $x_i$ the token's hidden state and $c_i$ the mean of $x_i$ (GPT-2) or the layer-norm bias (BERT); $h_i$ is computed once and held fixed over the $12$ or $48$ iterated layers, and one layer moves a token by about $7^\circ$. After $12$ layers a token has moved by $79^\circ$ (BERT) and $76^\circ$ (GPT-2), its two copies with $D_h$ and with the symmetric part are $19^\circ$ apart (about a third of its displacement), and its nearest neighbour differs for $34\%$ and $30\%$ of the tokens; with the random antisymmetric part the gap is $8^\circ$ and $10^\circ$ and the nearest neighbour differs for $20\%$ and $22\%$. After $48$ layers the tokens have nearly collapsed (mean pairwise cosine $0.98$--$1.00$), so the neighbour differences vanish. A single repeated head clusters faster than a full network, so these numbers show that the antisymmetric part matters within a realistic depth, not what GPT-2 itself does; Appendix~\ref{app:fullnet} tests the full network.

\paragraph{Long-time behavior.} We integrate \eqref{eq:particle-ode} to $T=1000$ (projected Heun with step-size control, local error $10^{-6}$), with $D_h$ or its symmetric part, and with $V_h$, its symmetric part, or its pushing part (the negative eigenspace of its symmetric part). A run counts as still moving if the median speed over $t\in[800,1000]$ exceeds $10^{-4}$; initial speeds are $0.01$--$0.36$. Clusters are counted greedily: a token joins the first cluster whose representative is within $0.1$ rad, and otherwise starts a new one. The pushing part of $V_h$ keeps the negative eigenvalues, with their eigenvectors, of the symmetric part $\tfrac12(V_h+V_h^\top)$. Table~\ref{tab:trained} gives the results. Of the $288$ heads, $276$ have an eigenvalue of $V_h$ with positive real part; throughout, a ``pulling direction'' means such an eigenvalue and ``push-only'' means none. For a nonsymmetric $V_h$ this is a spectral classification, not a statement that $x^\top V_hx\le0$ for every $x$, and its link to collapse is empirical. With their own weights these collapse the tokens onto the top eigenvector of $V_h$ (median alignment $1.00$), with or without the antisymmetric part; where the collapsed cluster still moves, we observe that it is carried by complex eigenvalues of $V_h$, equally in both cases, consistent with the numerical observation in \citet[Sec.~7]{altafini2026multistability} that a complex principal eigenvalue of $V$ can lead to a limit cycle. The other $12$ heads ($9$ in GPT-2, layers $1$--$9$; $3$ in BERT, layers $3$--$4$; all with $s_h\le-0.94$) have no pulling direction. With their own weights the tokens never collapse, and with the true $D_h$ their median speed stays level ($1.4\times10^{-3}$ at $t=500$, $1.6\times10^{-3}$ at $t=1000$), while with the symmetric part it keeps decaying ($3.9\times10^{-4}$ and $1.9\times10^{-4}$). Keeping only the pushing part of every head gives the same picture on all $288$ heads. GPT-2 was run twice, with identical results. The scripts are \texttt{verification/antisym\_share.py}, \texttt{verification/antisym\_depth.py} and \texttt{verification/trained\_head\_flow.py}.
\begin{table}[h]
\centering\small
\caption{Trained heads of GPT-2 and BERT run as the flow \eqref{eq:particle-ode}, two passages each. Entries are for the true $D_h$ / its symmetric part. Last column: median over runs of the ratio of late speeds, true $D_h$ over symmetric part.}\label{tab:trained}
\begin{tabular}{lcccccc}
\toprule
Value matrix & Heads & One cluster & Clusters (median) & Still moving & Speed ratio \\
\midrule
Own $V_h$, heads with a pulling direction & 276 & $92\%$ / $91\%$ & 1 / 1 & $44\%$ / $44\%$ & $1.00$ \\
Own $V_h$, heads that only push & 12 & $0\%$ / $0\%$ & 56 / 64 & $92\%$ / $62\%$ & $9.3$ \\
Pushing part of $V_h$, all heads & 288 & $0\%$ / $0\%$ & 6 / 22 & $65\%$ / $54\%$ & $1.9$ \\
Symmetric part of $V_h$, all heads & 288 & $98\%$ / $97\%$ & 1 / 1 & $2\%$ / $2\%$ & $1.00$ \\
\bottomrule
\end{tabular}
\end{table}

\subsection{The full GPT-2 network}\label{app:fullnet}
The single-head flow leaves out the other heads, the MLPs, the biases, the positions and the causal mask. To test the antisymmetric part with all of these in place, we run GPT-2's own forward pass (it matches the Hugging Face implementation to $10^{-7}$) on $10$ English passages of prose, news, dialogue, code and instructions. In head $h$ the score between tokens $i$ and $j$ is $s_{ij}=q_i\cdot k_j/\sqrt{d_h}$ with $q_i=x_iW_Q+b_Q$, $k_j=x_jW_K+b_K$ and $x_i$ the normalized input of the layer, and its bilinear part is $x_iMx_j^\top/\sqrt{d_h}$ with $M=W_QW_K^\top=M_s+M_a$. In the chosen heads we subtract $x_iM_ax_j^\top/\sqrt{d_h}$ from every score, so that only the antisymmetric bilinear part changes; every other weight, bias, MLP and the mask are kept. As a control, as in Appendix~\ref{app:trained}, we compare the symmetric part plus a random antisymmetric matrix $R$ with $\|R\|_F=\|M_a\|_F$ against the symmetric part alone. We record the angle between a token's hidden states in the two networks, the fraction of tokens whose nearest neighbour (cosine, centred states) changes, and the next-token loss (Table~\ref{tab:fullnet}).

\begin{table}[h]
\centering\small
\caption{Removing the antisymmetric part inside the full network (averages over $10$ passages; ranges over passages in parentheses). Angle and NN: after the last layer. Control: random antisymmetric part of the same norm.}\label{tab:fullnet}
\begin{tabular}{lccccc}
\toprule
Antisymmetric part removed in & $\Delta$loss (nats) & Angle & NN changed & Top-1 same & Control $\Delta$loss \\
\midrule
all $144$ heads, GPT-2 & $+1.73$ ($1.11$--$2.24$) & $19^\circ$ & $76\%$ & $34\%$ & $+0.26$ ($0.14$--$0.36$) \\
all $384$ heads, GPT-2 medium & $+2.30$ ($1.85$--$2.61$) & $22^\circ$ & $80\%$ & $27\%$ & $+0.18$ \\
one layer of GPT-2 at a time & $+0.01$ to $+0.06$ & $2$--$4^\circ$ & $9$--$17\%$ & $89$--$93\%$ & $\le+0.03$ \\
the $9$ push-only heads of GPT-2 & $+0.073$ & $3.7^\circ$ & $19\%$ & $87\%$ & $+0.015$ \\
$9$ random other heads ($5$ draws) & $+0.013$ to $+0.041$ & $2$--$3^\circ$ & $12$--$16\%$ & $90$--$92\%$ & $\le+0.012$ \\
\bottomrule
\end{tabular}
\end{table}

GPT-2 relies on the antisymmetric part: without it the geometric mean probability of the correct next token drops $5.6$-fold ($e^{1.73}$), and the top prediction changes for two thirds of the tokens (unmodified loss $3.16$; $2.77$ for GPT-2 medium). It is the learned part that matters, not its size: the effect is about $7$ times that of the control in GPT-2 and $13$ times in GPT-2 medium, and the smallest trained effect over passages ($1.11$) exceeds the largest control ($0.36$). The effects compound through depth: the $12$ single-layer effects sum to $0.35$, a fifth of the all-layer effect, and the median angle between the two networks' hidden states grows from $6^\circ$ after layer $0$ to $25^\circ$ after layer $4$ and $36^\circ$ after layer $8$, ending at $19^\circ$ (control $7^\circ$), while the nearest neighbour differs for $12\%$, $47\%$, $63\%$ and finally $76\%$ of the tokens (control $35\%$). The single-layer effects are largest in the middle layers, as is the single-head velocity share. Finally, the $9$ push-only heads, the heads in which Section~\ref{sec:value} predicts that the antisymmetric part keeps the tokens moving, cost more ($+0.073$ nats, positive in all $10$ passages) than any of the five draws of $9$ random other heads ($0.028$ on average) and more than any whole layer of $12$ heads. The script is \texttt{verification/full\_gpt2\_antisym.py}.

\subsection{Causal masking}\label{app:mask}
GPT-2 is a decoder, so its heads act under a causal mask that the mean-field model \eqref{eq:continuity} does not have. We therefore also ran the single-head experiments of Appendix~\ref{app:trained} for GPT-2 with the mask, $a_{ij}=0$ for $j>i$ (Table~\ref{tab:mask}).

\begin{table}[h]
\centering\small
\caption{Single heads of GPT-2 with and without the causal mask (GPT-2 only; Table~\ref{tab:trained} pools GPT-2 and BERT, hence its $92\%$ and $9.3\times$).}\label{tab:mask}
\begin{tabular}{lcc}
\toprule
 & No mask & Causal mask \\
\midrule
Velocity share of the antisymmetric part (random control) & $0.47$ ($0.27$) & $0.43$ ($0.29$) \\
Nearest neighbour changed after $12$ layers, trained / random & $30\%$ / $22\%$ & $45\%$ / $34\%$ \\
Heads with a pulling direction ending in one cluster & $96\%$ & $89\%$ \\
Push-only heads: late speed with / without the antisymmetric part & $11.6\times$ & $1.0\times$ \\
\bottomrule
\end{tabular}
\end{table}

The instantaneous effect, the effect over $12$ layers and the collapse of the pulling heads \citep{karagodin2024clustering} survive the mask, and the full-network experiment of Appendix~\ref{app:fullnet} already includes it. What does not survive is the sustained rotation of the push-only heads: their tokens still do not collapse, but they slowly come to rest. This agrees with the theory, since the rotating states need two-way interaction and the mask turns it into a one-way chain; our long-time results therefore describe unmasked (encoder) attention. The scripts are those of Appendix~\ref{app:trained} with the mask switched on.

\subsection{Recent models and training checkpoints}\label{app:modern}
We repeated the measurements of Appendix~\ref{app:qk} on seven recent open models, Qwen2.5 ($0.5$B, $1.5$B, $7$B; \citealp{hui2024qwen2}), Qwen3 ($0.6$B, $1.7$B, $8$B; \citealp{yang2025qwen3}) and OLMo-2 1B \citep{olmo20242}, $3{,}760$ heads in all (Table~\ref{tab:modern}). The gains of the norm before attention are folded in, each query head is paired with the key head it shares, and rotary embeddings are handled as in Appendix~\ref{app:qk}; measuring $r_h$ between tokens $8$ positions apart gives the same values. Qwen3 and OLMo-2 normalize queries and keys before the dot product, so their scores are bilinear only up to these normalizations, whose gains we fold in. Across these models the median ratio $r_h$ is $0.94$--$0.98$, $90$--$94\%$ of the heads have a pulling direction, and $6$--$10\%$ only push, close to the $96\%$ and $4\%$ of GPT-2 and BERT.

\begin{table}[h]
\centering\small
\caption{Asymmetry and push/pull structure of recent models. Push: $s_h<0$; strong push/pull: $s_h<-0.2$ / $s_h>0.2$.}\label{tab:modern}
\setlength{\tabcolsep}{4pt}\begin{tabular}{lcccccc}
\toprule
Model & Heads & Median $r_h$ [middle half] & Strong push & Strong pull & Pulling direction & Push-only heads \\
\midrule
Qwen2.5-0.5B & 336 & $0.97$ [$0.91$--$0.99$] & $32\%$ & $50\%$ & $92\%$ & 27 \\
Qwen2.5-1.5B & 336 & $0.97$ [$0.89$--$0.99$] & $31\%$ & $50\%$ & $92\%$ & 28 \\
Qwen2.5-7B & 784 & $0.98$ [$0.94$--$1.00$] & $39\%$ & $48\%$ & $90\%$ & 75 \\
Qwen3-0.6B & 448 & $0.94$ [$0.83$--$0.98$] & $31\%$ & $50\%$ & $94\%$ & 28 \\
Qwen3-1.7B & 448 & $0.95$ [$0.86$--$0.98$] & $31\%$ & $52\%$ & $94\%$ & 29 \\
Qwen3-8B & 1152 & $0.97$ [$0.93$--$0.99$] & $40\%$ & $46\%$ & $91\%$ & 105 \\
OLMo-2-1B & 256 & $0.97$ [$0.91$--$0.99$] & $36\%$ & $52\%$ & $92\%$ & 21 \\
\bottomrule
\end{tabular}
\end{table}

OLMo-2 publishes checkpoints from its pretraining run, so we can watch the structure form. At initialization $r_h=1.00$, the value of a random matrix, and there is no push/pull structure (no strongly pushing or pulling heads). At $755$B, $1.6$T, $2.4$T, $3.2$T and $4.0$T training tokens the median $r_h$ is $0.95$, $37$--$43\%$ of the heads push strongly, $46$--$54\%$ pull strongly, and $16$--$21$ heads only push. Training thus keeps the asymmetry and creates the push/pull structure. The script is \texttt{verification/modern\_heads.py}.

\subsection{Training with a symmetric interaction matrix}\label{app:scratch}
To compare a model that may use the antisymmetric part with one that cannot, we trained two $6$-layer GPTs ($d=384$, $6$ heads, context $256$) on TinyStories \citep{eldan2023tinystories}, identical in data, initialization and hyperparameters ($6000$ AdamW steps, batch $32$, learning rate $10^{-3}$ with warm-up and cosine decay) except for the score: $q_i\cdot k_j$ (free) or $\tfrac12(q_i\cdot k_j+k_i\cdot q_j)$, which is exactly the symmetric part of $D$; three seeds each (Table~\ref{tab:scratch}).

\begin{table}[h]
\centering\small
\caption{Free versus symmetric interaction matrices, trained from scratch on TinyStories (three seeds; mean $\pm$ standard deviation or range). Cosine: mean pairwise cosine between token states after layer $1$ / $2$.}\label{tab:scratch}
\begin{tabular}{lcccc}
\toprule
Score & Validation loss & Loss, antisymmetric part removed & Median $r_h$ & Cosine after layer $1$ / $2$ \\
\midrule
Free, $q_i\cdot k_j$ & $1.644\pm0.002$ & $2.34$ ($2.28$--$2.39$) & $0.94$--$0.95$ & $0.29$ / $0.22$ \\
Symmetric & $1.664\pm0.002$ & -- & $0$ & $0.35$ / $0.25$ \\
\bottomrule
\end{tabular}
\end{table}

Without the antisymmetric part the tokens cluster more, as the theory predicts: in each seed the mean pairwise cosine between token states is higher at every layer, and the effective rank of the token states is lower in $17$ of the $18$ layer--seed pairs. Allowing the antisymmetric part gives a small but consistent gain in loss, better in every seed, and the trained free models rely on it: removing it after training changes the nearest neighbour of $37$--$50\%$ of the tokens, moves the token states by $18$--$34^\circ$, and raises the loss from $1.644$ to $2.34$. Training keeps the asymmetry at the level of pretrained models, and the push/pull statistics of the two models are similar. The script is \texttt{verification/train\_sym\_vs\_free.py}.

\subsection{Simulations with other value matrices}\label{app:value-sims}
We integrate the true flow with $\Ds=\diag(0,0,1)$ (``axis'') or $\Ds=\mathrm{Id}$ (``iso''), sparse $A$, $\eps\in\{0.1,0.3,0.6\}$, $N=200$ tokens from five random starts, step $0.05$, to $T=400$, and record the mean speed and the mean spin rate about $e_3$, both averaged over the last $50$ time units, and the final state (Table~\ref{tab:value-sims}, medians over seeds).
Under $V=-\mathrm{Id}$ the spin is $\eps/2$ on the ring, $\Omega_3$ once the triangle has formed ($0.2872$ at $\eps=0.6$), and in the isotropic case the rate of Proposition~\ref{prop:iso-rot}: its small-$\eps$ form $\eps\rho_3(1)$ gives $0.0313$, $0.0939$, $0.188$, and its exact average over $\sigma$ gives $0.0313$, $0.0936$, $0.185$, matching Table~\ref{tab:value-sims}. Under $V=-D$ the tokens come to rest; the residual spin is at least $150$ times smaller than under $V=-\mathrm{Id}$. Started from the uniform equatorial ring with $10^{-3}$ noise, $V=-\mathrm{Id}$ spins at the same rates, while under $V=-D$ the ring stays still at $\eps=0.1$ (speed $4\times10^{-5}$) and breaks into about seven static clusters at $\eps=0.3$ and $0.6$, as Proposition~\ref{prop:VD} requires. The isotropic $V=+D$ case shows that a matched value matrix can still move a single cluster, at velocity $\eps Az$. The script is \texttt{verification/value\_matrix\_sweep.py}.

\begin{table}[t]
\centering\small
\caption{Long-time behavior under different value matrices.}\label{tab:value-sims}
\begin{tabular}{llccl}
\toprule
$\Ds$ & $V$ & Spin, $\eps=0.1$ / $0.3$ / $0.6$ & Speed ($\eps=0.3$) & Final state \\
\midrule
axis & $-\mathrm{Id}$ & $0.0498$ / $0.148$ / $0.287$ & $1.5\times10^{-1}$ & rotating ring / coarsening / triangle \\
axis & $+\mathrm{Id}$ & $0$ / $0$ / $0$ & $10^{-15}$ & one cluster, at rest \\
axis & $-D$ & $-3\times10^{-4}$ / $-1\times10^{-4}$ / ${<}10^{-4}$ & $1.5\times10^{-4}$ & a few clusters, at rest \\
axis & $+D$ & $0$ / $0$ / $0$ & ${<}10^{-90}$ & two clusters at $\pm e_3$, at rest \\
iso & $-\mathrm{Id}$ & $0.0313$ / $0.0936$ / $0.185$ & $7.4\times10^{-2}$ & spread out, rotating \\
iso & $+\mathrm{Id}$ & $0$ / $0$ / $0$ & $10^{-15}$ & one cluster, at rest \\
iso & $-D$ & ${<}10^{-4}$ / ${<}10^{-4}$ / $-0.006$ & $6.3\times10^{-5}$ & spread out, at rest (settling at $\eps=0.6$) \\
iso & $+D$ & $0.100$ / $0.300$ / $0.600$ & $2.9\times10^{-1}$ & one cluster, drifting at rate $\eps$ \\
\bottomrule
\end{tabular}
\end{table}

\paragraph{Partial and mixed value matrices.} A trained head acts on a $64$-dimensional subspace of a $768$-dimensional space, not in every direction, and some of its eigenvalues have each sign. We therefore separate the push within the plane of the ring from the action along the axis, $V=\diag(-1,-1,c)$. To see which motions depend on $c$, we evaluate the velocity on the equator and linearize its vertical component. Since $V$ maps the equatorial plane to itself, the argument of Proposition~\ref{prop:planar-invariance} keeps the equator invariant, and on the equator $V$ acts as $-\mathrm{Id}$: the uniform ring rotates at the same rate $\Omega_N(\eps)$ for every $c$, and its in-plane spectrum, including $\mu_3$, does not depend on $c$. Out of the plane, $\dot z_i=c\sum_ja_{ij}z_j+C_N(\kappa)z_i$ (with $C_N$ as in \eqref{eq:CN}), so in the mean-field limit ($C_\infty=0$) the out-of-plane block is $-c$ times the one for $V=-\mathrm{Id}$: a rigid lift of the ring relaxes at rate $|c|$ when $c<0$, is neutral when $c=0$, and grows at rate $c$ when $c>0$. (A finite-difference Jacobian at $N=60$, $\eps\in\{0.3,0.6\}$, $c\in\{-1,-\tfrac12,0,\tfrac12,1\}$ reproduces this exactly.) Simulations with the settings of Table~\ref{tab:value-sims} agree. For $c\in\{-1,-\tfrac12,-0.1\}$ the tokens spin at $\eps/2$ on the ring and at $\Omega_3$ once the triangle forms, as for $V=-\mathrm{Id}$. For $c\in\{0.1,0.5,1\}$ every run collapses to clusters at the poles and stops. For $c=0$ the ring is held only by the slow nonlinear effect of the antisymmetric part: from a ring start the spin is $\eps/2$ and the triangle forms at $\eps=0.6$, and from random starts the tokens reach the rotating triangle at $\eps=0.3$ and $0.6$ by $T=4000$ but are still spread over the sphere at $\eps=0.1$. On $S^4$, with the setting of Appendix~\ref{app:highdim}, pushing only within the ring's plane ($V=-\diag(1,1,0,0,0)$, rank $2$ of $5$) behaves like $c=0$, and pushing within the plane while pulling in the other three directions collapses every run to one cluster. The rotation therefore needs repulsion only within the plane in which the tokens settle, but no attraction out of it. The script is \texttt{verification/lowrank\_value\_check.py}.

\subsection{Higher dimensions}\label{app:highdim}
\begin{figure}[h]
\centering
\includegraphics[width=\textwidth]{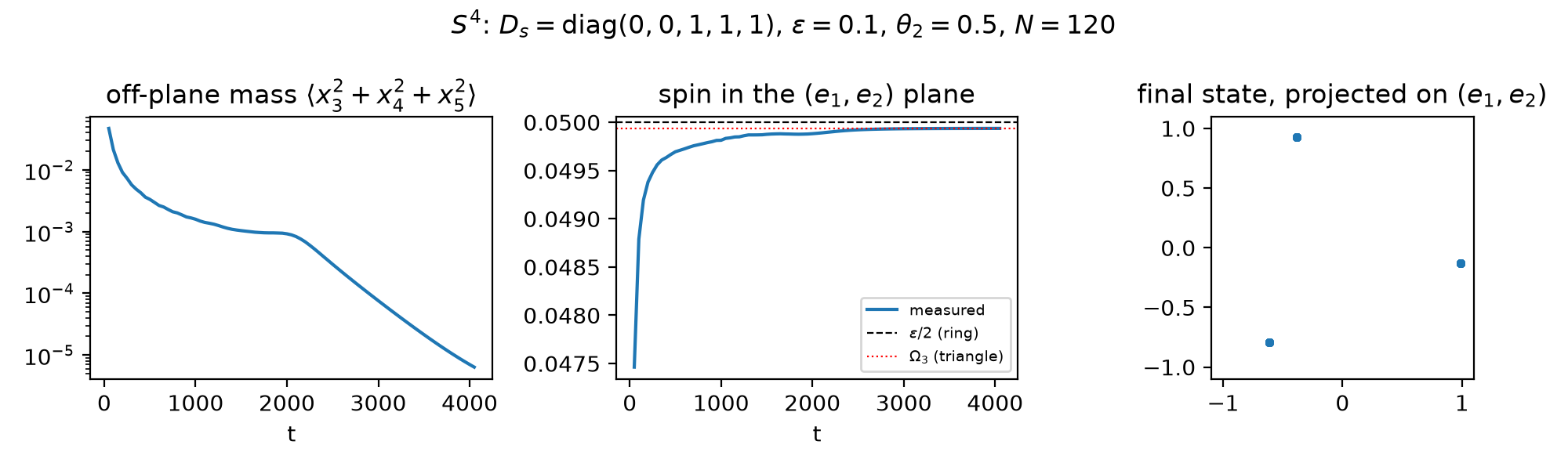}
\caption{The rotating ring and triangle on $S^4$ ($\Ds=\diag(0,0,1,1,1)$, $\eps=0.1$, $A$ rotating the $(e_1,e_2)$ plane at rate $1$ and the $(e_3,e_4)$ plane at rate $0.5$, $N=120$). \textbf{Left:} the mass outside the resting plane drains, with a plateau while the ring breaks up into the triangle. \textbf{Middle:} the spin in the $(e_1,e_2)$ plane starts lower (about $0.0475$) while the tokens are still off the plane, and settles at $\eps/2$ on the ring and then at $\Omega_3$ on the triangle. \textbf{Right:} the final state, three tight clusters.}\label{fig:highdim}
\end{figure}

We repeat the ring experiment on $S^4$ ($n=5$). With $\Ds=\diag(0,0,1,1,1)$ the zero eigenspace of $\Ds$ is the $(e_1,e_2)$ plane, so the resting set is again a ring, and we let $A$ rotate the $(e_1,e_2)$ plane at rate $1$ and the $(e_3,e_4)$ plane at rate $\theta_2\in\{0,0.5,2\}$; $\eps\in\{0.1,0.3,0.6\}$, $N=120$, three random starts each. The $S^2$ theory predicts a ring in the $(e_1,e_2)$ plane spinning at $\eps/2$, then a triangle spinning at $\Omega_3$, independently of $\theta_2$. This is what happens (Figure~\ref{fig:highdim}). At $\eps=0.1$ the ring spins at $0.0499$ ($\eps/2=0.05$) for every $\theta_2$. In all $27$ runs the tokens end in three dominant clusters in the $(e_1,e_2)$ plane spinning at $\Omega_3$ to within $0.5\%$ ($0.0499$, $0.1481$ and $0.2860$--$0.2869$ against $0.0499$, $0.1483$ and $0.2872$); in $21$ of them all tokens had joined tight clusters by the end of the horizon. We also give the tokens more room: with $\Ds=\diag(0,0,0,0,1)$ the resting set is a three-sphere, and $A$ rotates two planes at rates $1$ and $\theta_2\in\{0.5,1,2\}$ ($\eps=0.3$, three starts each). In all $9$ runs the tokens still end as three rotating clusters on a single great circle: the second-moment matrix $\int xx^\top d\mu$ has eigenvalues close to $0.5,0.5,0,0,0$. The script is \texttt{verification/highdim\_check.py}.

\subsection{The triangle sweep}\label{app:sweep}
We swept $\eps\in\{0.1,0.3,0.6,1.0\}$, $N\in\{30,60,61,90,100,150\}$ and $\beta\in\{0.5,1,2\}$ with ten random starts each ($720$ runs), together with $60$ runs ($N=60$, $\beta=1$, $\eps\in\{0.3,0.6\}$) started in a small cap, near a pole, or near the ring. Every run ended in three dominant clusters, each holding at least $10\%$ of the tokens. In $754$ runs every token had joined a tight cluster (within $0.02$ rad); in the other $26$, one or two tokens were still between clusters at the end of the horizon. The median time to three tight clusters was $4200$, $800$, $300$ and $200$ for $\eps=0.1,0.3,0.6,1.0$, consistent with the $1/\eps^2$ time scale. The clusters are often slightly unequal: $21/20/20$ is the most common split at $N=61$, and about half the runs at $N=60$ end at $21/20/19$ rather than $20/20/20$, a case covered by Proposition~\ref{prop:unequal} rather than Propositions~\ref{prop:kgon} and~\ref{prop:kstab}. Simulations started from a slightly perturbed rotating ring show the sequence ring $\to$ three-fold bunching $\to$ triangle directly (\hyperref[rem:L-scope]{height and ripple estimates}). The script is \texttt{verification/triangle\_sweep\_large.py}.

The sweep stops at the first time three tight clusters appear, so it records the first arrival. To test the long-time state we ran $80$ further simulations ($N\in\{60,61\}$, $\beta=1$, $\eps\in\{0.1,0.3,0.6,1.0\}$, five random starts each, horizon at least $8000$ and $81000$ at $\eps=0.1$), each once as is and once with a random kick of size $10^{-8}$ every $10$ time units, so that the tokens of a cluster never become numerically identical and instabilities inside a cluster can grow. All $80$ runs keep three dominant clusters to the end. For $N=60$ they end at $20/20/20$ for $\eps\le0.3$, apart from one run at $\eps=0.3$ that breaks up and re-forms, and at $20/20/20$ or slightly unequal splits such as $21/20/19$ for $\eps\ge0.6$, with no break-ups. For $N=61$ they settle at $21/20/20$, $21/21/19$ or $22/20/19$ for $\eps\ge0.3$; at $\eps=0.1$ the clusters break up and re-form up to $9$ times per run and, with kicks, are tight only $9\%$ of the second half of the run. The dependence on the split agrees with the \hyperref[rem:unequal]{stability measurements below}. The script is \texttt{verification/triangle\_longtime.py}.

\phantomsection\label{rem:unequal}
Propositions~\ref{prop:kgon} and~\ref{prop:kstab} assume equal clusters. Unequal rotating triangles also exist: for every split and every $\eps$ we tried, solving for the two angles at which three unequal clusters turn at a common rate (Newton's method from the equilateral triangle) gives a configuration that rotates rigidly, at a rate slightly below $\Omega_3$. Their stability, computed from the finite-difference Jacobian in the rotating frame, depends on $\eps$. At $N=60$, $21/20/19$ is linearly stable for $\eps\in\{0.6,1.0\}$ (largest real part, apart from the rotation phase and the tilt, $-0.009$ and $-0.064$) and unstable for $\eps\in\{0.1,0.3\}$ ($+0.004$ and $+0.007$), and $22/20/18$ is stable only at $\eps=1$. At $N=61$, $21/20/20$ is stable for $\eps\ge0.3$, and every split we tried is unstable at $\eps=0.1$. The unstable modes spread a single cluster. Proposition~\ref{prop:unequal} explains this: a cluster is held together by the twist, at rate $\bar c\approx-\eps^2/8$, and pulled apart in proportion to $\eps$ times the imbalance between its two neighbours, so a fixed imbalance wins at small $\eps$; its formula reproduces every eigenvalue above, and Table~\ref{tab:switch} gives the switch points. This matches the long runs above: stable unequal triangles persist, and where no split is stable ($N=61$, $\eps=0.1$) the three groups keep breaking up and re-forming. The script is \texttt{verification/unequal\_triangle\_check.py}.

\subsection{Simulation settings}\label{app:settings}
Code for all experiments is available at \url{https://github.com/MuyiLin1/gptmath}. Spin rates (Table~\ref{tab:validation}, Appendices~\ref{app:iso} and~\ref{app:value-sims}) are measured as the angular momentum about $e_3$ over the moment of inertia, $\sum_i(x_iv_{i,2}-y_iv_{i,1})/\sum_i(x_i^2+y_i^2)$ with $X_i=(x_i,y_i,z_i)$ and $v_i=\dot X_i$, accumulated in time; the mean rate is the slope of the accumulated angle over the second half of the run. The predicted isotropic rate is the average of the rate of Proposition~\ref{prop:iso-rot} over $\sigma$, $\tfrac12\int_{-1}^1\eps\,\rho_3(r_\eps)/r_\eps\,dz$ with $r_\eps=\sqrt{\beta^2+\eps^2(1-z^2)}$ (sparse $A$). Unless stated otherwise, simulations integrate the true (full-exponential) flow \eqref{eq:particle-ode} with $V=-\mathrm{Id}$ by projected forward Euler (a tangential step followed by renormalization onto the sphere), on laptop CPUs (Apple M4 Pro and M4 Max). The integrator check repeats the growth-rate fits ($\eps=0.3$, $N=200$) and the formation of the triangle ($\eps=0.6$, $N=60$, ten seeds) with forward Euler at steps $0.05$ and $0.025$ and with RK4 at step $0.05$; the median formation times are $245$, $265$ and $280$, and every run reaches the triangle (script \texttt{verification/integrator\_check.py}).
\begin{table}[h]
\centering\small
\caption{Simulation settings for every figure.}\label{tab:settings}
\setlength{\tabcolsep}{4pt}\begin{tabularx}{\textwidth}{@{}>{\raggedright\arraybackslash}p{4.1cm}>{\raggedright\arraybackslash}p{1.9cm}>{\raggedright\arraybackslash}p{4.1cm}>{\raggedright\arraybackslash}X@{}}
\toprule
Figure & Tokens $N$ & Step, steps (horizon) & Other settings \\
\midrule
Rotating rings (Fig.~\ref{fig:limitcycles}) & 400 & 0.1, 4000 ($T=400$) & $\eps=0.1$ sparse, $0.04$ skewed; seed 42 \\
Persistence (Fig.~\ref{fig:persistence}) & 400 & 0.05, 6000 ($T=300$) & sparse, $\eps\in\{0,0.05,0.1\}$; seed 42 \\
Triangle (Fig.~\ref{fig:triangle}) & 60 & 0.05, 800 and 6000 & sparse, $\eps=0.6$; seed 0 \\
Height decay (Fig.~\ref{fig:heightDecay}) & 48, 192, 768 & 0.02, 600 / 30000 ($T=12$ / $600$) & panels (a) / (b); $\eps=0$, $\beta=1$; uniform ring lifted by $0.12$ / rippled by $0.1\cos2\phi$, then renormalized \\
Buckle (Fig.~\ref{fig:buckle}) & 1000 & 0.05, 5000 ($T=250$) & seed amplitude $5\times10^{-3}$; uniform ring \\
Isotropic (Fig.~\ref{fig:isotropic}) & 300 & 0.05, 4000 ($T=200$) & $\Ds=\mathrm{Id}$, $\eps\in\{0,0.05,0.1\}$; seed 0 \\
Growth rates (Fig.~\ref{fig:growth}) & 200, 1000 & 0.05 (also 0.025) & seed amplitude $10^{-4}$; uniform ring \\
Value matrices (Table~\ref{tab:value-sims}) & 200 & 0.05, 8000 ($T=400$) & $\eps\in\{0.1,0.3,0.6\}$; seeds 0--4; random and ring starts \\
Triangle sweep (Obs.~\ref{prop:triangle-selection}) & 30--150 & 0.05, $T=\max(3000,\,2250(0.3/\eps)^2)$ & 780 runs; seeds 0--9; stop at 3 tight clusters \\
Integrator check & 200, 60 & Euler 0.05, 0.025; RK4 0.05 & $\eps=0.3$ rates; $\eps=0.6$ triangle, seeds 0--9 \\
Higher dimensions (Fig.~\ref{fig:highdim}) & 120 & 0.05, $T=6000$ or $3000$ & $n=5$; 36 runs; seeds 0--2; stop at 3 tight clusters \\
Partial value matrices (App.~\ref{app:value-sims}) & 200; 120 & 0.05, $T=400$ (also $4000$) & $V=\diag(-1,-1,c)$; $S^4$; seeds 0--4 / 0--2 \\
Long-time triangle (Obs.~\ref{prop:triangle-selection}) & 60, 61 & 0.05, $T\ge8000$ & $\eps\in\{0.1,0.3,0.6,1\}$; seeds 0--4; with and without $10^{-8}$ kicks \\
Trained heads (App.~\ref{app:trained}) & 64 & adaptive Heun, $T=1000$; layer map, 48 layers & GPT-2, BERT; 288 heads; two passages \\
Tilted triangle (App.~\ref{app:unequal}) & 60 & RK4 0.05, $T=3000$ & $\eps\in\{0.3,0.6,1\}$; tilt $0.05$ rad, noise $0.03$ \\
\bottomrule
\end{tabularx}
\end{table}
\end{document}